\documentclass[fleqn,10pt]{wlscirep}

\usepackage[T1]{fontenc}
\usepackage{bm}
\usepackage{amsthm}
\usepackage{mathrsfs}

\usepackage{array}
\usepackage{tabularx}
\usepackage{multirow}
\usepackage{makecell}
\usepackage[table]{xcolor}
\usepackage{longtable}
\usepackage{threeparttable}
\usepackage{etoolbox}

\usepackage{placeins}
\usepackage{adjustbox}
\usepackage{subcaption}
\usepackage{rotating}
\usepackage{pdflscape}
\usepackage{afterpage}
\usepackage[left]{lineno}
\usepackage[title]{appendix}

\usepackage{algorithm}
\usepackage{algorithmicx}
\usepackage{algpseudocode}
\usepackage{listings}

\usepackage{tcolorbox}
\usepackage{soul}
\definecolor{dino}{RGB}{249,231,227}
\definecolor{part}{RGB}{173,216,230}
\definecolor{all}{RGB}{135,206,235}
\definecolor{lightgray}{gray}{0.97}

\usepackage{textcomp}
\usepackage{manyfoot}
\usepackage{pifont}
\usepackage{bbding}
\usepackage{xspace}
\usepackage{xurl}
\usepackage{xr}
\usepackage[table]{xcolor}   
\usepackage{array}
\usepackage{booktabs,multirow,makecell,adjustbox}
\usepackage{arydshln}        
\AtBeginEnvironment{table}{\small}
\AtBeginEnvironment{table*}{\small}
\providecommand{\LTfontsize}{\small}   
\AtBeginEnvironment{longtable}{\LTfontsize}
\newlength{\MainFigMaxWidth}
\newcommand{\MainFigure}[1]{\begin{figure}[p]\centering
    \makebox[\textwidth][c]{\includegraphics[width=\MainFigMaxWidth,height=\dimexpr\textheight-0.5pt\relax,keepaspectratio]{#1}}\end{figure}}
\newcommand{\MainFigCaptionSetup}{\captionsetup{font=footnotesize,skip=0pt,hypcap=false}}

\newif\ifincludeextendeddata
\includeextendeddatatrue

\newif\ifpublicmeta
\publicmetafalse
\newcommand{\modelname}{CARE}

\newcommand{\corrmark}{\noexpand\textnormal{\noexpand\Envelope}}
\newcommand{\equalmark}{\noexpand\textnormal{\noexpand\textdagger}}   

\renewcommand\Affilfont{\normalfont\mdseries\itshape\fontsize{10}{12.0}\selectfont}

\title{A generalizable vision-language CT foundation model for real-world clinical utility}

\ifpublicmeta
    \author[1,\equalmark]{Jiaxin~Zhuang}
    \author[2,\equalmark]{Tao~Li}
    \author[1]{...}
    \author[1,28,29,30,31,32\corrmark]{Hao~Chen}
\else
    \author[1,\equalmark]{Jiaxin~Zhuang}
    \author[2,\equalmark]{Tao~Li}
    \author[1,\equalmark]{Linshan~Wu}
    \author[1]{Zhengrui~Guo}
    \author[1]{Zelin~Qiu}

    \author[2]{Qiang~Ye}
    \author[2]{Qinmei~Yang}
    \author[2]{Weihong~Huang}
    \author[2]{Zhiruo~Zhang}
    \author[2]{Yang~Zhao}
    \author[3]{Zanmei~Fu}
    \author[4]{Yipan~Li}
    \author[5]{Huifang~Sun}
    \author[6]{Wendian~Zhang}
    \author[7]{Yang~Huang}
    \author[8]{Yanbin~Shi}
    \author[9]{Zhengpeng~Hou}
    \author[10]{Yang~Guo}
    \author[11]{Kanrong~Yang}
    \author[12]{Haimei~Chen}
    \author[13]{Yuankang~Liu}

    \author[1]{Zhixuan~Chen}
    \author[1]{Haibo~Jin}
    \author[1,14]{Xuefeng~Ni}

    \author[15]{Yuntian~Chen}
    \author[16]{Xingming~Zhang}
    \author[17,18]{Xiangpeng~Zou}
    \author[17,18]{Zhiling~Zhang}
    \author[19]{Yingcong~Chen}
    \author[20]{Qiong~Wang}
    \author[20]{Ying~Hu}
    \author[21]{Varut~Vardhanabhuti}
    \author[22]{Keith~Wan-Hang~Chiu}
    \author[23]{Neeraj~Ramesh~Mahboobani}
    \author[24]{Lin~Wu}
    \author[1\corrmark]{Xi~Wang}
    \author[25\corrmark]{Mingxiang~Wu}
    \author[26\corrmark]{Xiaohui~Duan}
    \author[27\corrmark]{Lihai~Zhang}
    \author[2\corrmark]{Yinghua~Zhao}
    \author[1,28,29,30,31,32\corrmark]{Hao~Chen}
\fi

\affil[1]{Department of Computer Science and Engineering, Hong Kong University of Science and Technology, Hong Kong, China}
\affil[2]{Department of Radiology, The Third Affiliated Hospital of Southern Medical University, Guangzhou, China}
\affil[3]{Department of Radiology, Wuhan Central Hospital, Wuhan, China}
\affil[4]{Department of Radiology, Wuhan First Hospital, Wuhan, China}
\affil[5]{Department of Radiology, The First Affiliated Hospital of Zhengzhou University, Zhengzhou, China}
\affil[6]{Department of Radiology, The First People's Hospital of Wuxue, Huanggang, China}
\affil[7]{Department of Radiology, The Second Hospital of Wuhan Iron and Steel (Group) Corp., Wuhan, China}
\affil[8]{Department of Radiology, Puyang People's Hospital, Puyang, China}
\affil[9]{Department of Radiology, The Second Clinical Medical College of China Three Gorges University, Yichang, China}
\affil[10]{Department of Radiology, The Affiliated Hospital of Hubei Provincial Government, Wuhan, China}
\affil[11]{Department of Radiology, The Second People's Hospital of Foshan, Affiliated Foshan Hospital of Guangdong Pharmaceutical University, Foshan, China}
\affil[12]{Department of Radiology, The Third Affiliated Hospital, Sun Yat-sen University, Guangzhou, China}
\affil[13]{Department of Radiology, Tongji Hospital, Tongji Medical College, Huazhong University of Science and Technology, Wuhan, China}
\affil[14]{School of Artificial Intelligence and Robotics, Hunan University, Changsha, China}
\affil[15]{Department of Radiology, West China Hospital, Sichuan University, Chengdu, China}
\affil[16]{Department of Urology, Institute of Urology, Sichuan Clinical Research Center for kidney and urologic diseases, West China Hospital, Sichuan University, Chengdu, China}
\affil[17]{Department of Urology, Sun Yat-sen University Cancer Center, Guangzhou, China}
\affil[18]{State Key Laboratory of Oncology in Southern China, Collaborative Innovation Center for Cancer Medicine, Guangzhou, China}
\affil[19]{AI Thrust, Information Hub, The Hong Kong University of Science and Technology (Guangzhou), Guangzhou, China}
\affil[20]{Shenzhen Institutes of Advanced Technology, Chinese Academy of Sciences, Shenzhen, China}
\affil[21]{Department of Diagnostic Radiology, The University of Hong Kong, Hong Kong SAR, China}
\affil[22]{Department of Diagnostic and Interventional Radiology, Queen Elizabeth Hospital, Hong Kong SAR, China}
\affil[23]{Department of Imaging and Interventional Radiology, Faculty of Medicine, The Chinese University of Hong Kong, Hong Kong, China}
\affil[24]{Department of Radiology, The First Affiliated Hospital, Jiangxi Medical College, Nanchang University, Nanchang, China}
\affil[25]{Department of Radiology, Shenzhen People's Hospital, Shenzhen, China}
\affil[26]{Department of Radiology, Sun Yat-sen Memorial Hospital, Guangzhou, China}
\affil[27]{Department of Orthopaedics, Chinese PLA General Hospital, Beijing, China}
\affil[28]{Department of Chemical and Biological Engineering, Hong Kong University of Science and Technology, Hong Kong, China}
\affil[29]{Division of Life Science, Hong Kong University of Science and Technology, Hong Kong, China}
\affil[30]{HKUST Shenzhen-Hong Kong Collaborative Innovation Research Institute, Futian, Shenzhen, China}
\affil[31]{State Key Laboratory of Nervous System Disorders, The Hong Kong University of Science and Technology, Hong Kong, China}
\affil[32]{SIAT-HKUST Joint Laboratory for Brain Science, The Hong Kong University of Science and Technology, Hong Kong, China}

\newcommand{\leadcontact}{Lead Contact: Hao Chen (jhc@ust.hk)}

\makeatletter
\g@addto@macro\AB@affillist{\\\Affilfont\textsuperscript{\textnormal{\textdagger}}Equal Contribution\\\Affilfont\textsuperscript{\textnormal{\Envelope}}Corresponding Authors}
\makeatother

\newcommand{\pretrainCTVolumesTotal}{965,974}
\newcommand{\pretrainLinkedVolumesTotal}{675,600}
\newcommand{\pretrainReportsTotal}{320,193}

\begin{abstract}

Computed tomography (CT) is important for clinical diagnosis and management, yet artificial intelligence (AI) models for CT are often constrained by limited training scale, narrow anatomical scope and task specificity, and are evaluated predominantly in retrospective settings.
Here we present CARE, a generalizable vision-language CT foundation model developed and evaluated using the largest multi-anatomical CT dataset to date, comprising over one million volumes from 37 data sources.
We proposed a three-stage pretraining strategy to learn volumetric structure and progressively align CT volumes with radiology reports from global to fine-grained levels, spanning diverse anatomical regions and radiological abnormalities.
We benchmarked CARE on more than 52,000 CT volumes across over 100 retrospective evaluation settings from 26 internal and 32 external cohorts, covering tasks such as abnormality classification, tumor staging and invasion subtyping, lesion segmentation, and report generation.
CARE achieved the highest performance in 104 of 106 retrospective evaluation settings, ranking first in 53 of 54 external settings and outperforming the state-of-the-art CT foundation model Merlin by an average of 18.7 percentage points.
In a multicenter prospective study of over 3,800 patients, CARE maintained strong discrimination across abnormality classification in head, chest and abdomen CT, with mean cohort-level macro AUC values of 0.911, 0.935 and 0.912, respectively.
CARE also supported three-tier risk-based worklist prioritization in a real-world triage simulation, with 67.7\% of positive cases captured in the first 20\% of the queue, versus 17.3\% under chronological ordering.
In a registered randomized crossover trial involving 12 board-certified radiologists and 7,440 interpretations, CARE's assistance increased diagnostic accuracy from 78.3\% to 91.5\%, improved inter-reader agreement (Fleiss' $\kappa$, 0.427 to 0.621), and reduced median reading time by 32\%.
Together, these results demonstrated broad generalizability across anatomical regions and tasks, with evidence from prospective validation and randomized evaluation of human-AI collaboration supporting CARE's potential for real-world clinical decision support.
\end{abstract}

\makeatletter
\let\savedabstract\theabstract
\gdef\theabstract{}
\renewcommand{\@maketitle}{{\thispagestyle{empty}\vskip-36pt{\raggedright\sffamily\bfseries\fontsize{22}{26}\selectfont \@title\par}\vskip12pt
  {\raggedright\sffamily \@author\par}\vskip4pt
  {\raggedright\Affilfont \leadcontact\par}}}
\newcommand{\renderabstractpage}{\thispagestyle{empty}\noindent
  {\parbox{\dimexpr\linewidth-2\fboxsep\relax}{\color{color1}\large\sffamily\textbf{ABSTRACT}}}\vskip10pt
  \noindent
  \colorbox{color2}{\parbox{\dimexpr\linewidth-2\fboxsep\relax}{\sffamily\small\savedabstract}}}
\makeatother

\begin{document}

\flushbottom
\maketitle
\clearpage
\renderabstractpage

\section{Introduction}\label{sec:introduction}

Computed tomography (CT) is a widely used imaging modality in clinical practice, providing volumetric characterization of anatomy and diseases across major body regions and supporting abnormality recognition, tumor staging, and treatment planning~\cite{merlin,tangerine,radfm,grape,smithbindman2009radiation,kempter2024trends}.
Its use has expanded substantially, with the estimated global annual number of CT examinations increasing from 220 million in 2006 to approximately 403 million in the latest UNSCEAR assessment~\cite{unscear2022medicalexposure}.
Despite its broad clinical utility, CT interpretation presents substantial challenges.
A single examination may contain hundreds of cross-sectional images spanning complex three-dimensional anatomy, demanding rapid and accurate assessment~\cite{udare2022radiologist,lungnodule}.
This burden is compounded by workforce shortages. For example, in the UK, the radiologist shortfall reached 29\% in 2024 and is projected to reach 39\% by 2029, increasing the risk of missed or delayed diagnosis of time-sensitive conditions \cite{rcrcensus2024,headctcritical,fm-headct}.
These increasing demands underscore the need for robust and scalable solutions to support radiologists in CT interpretation.

\MainFigure{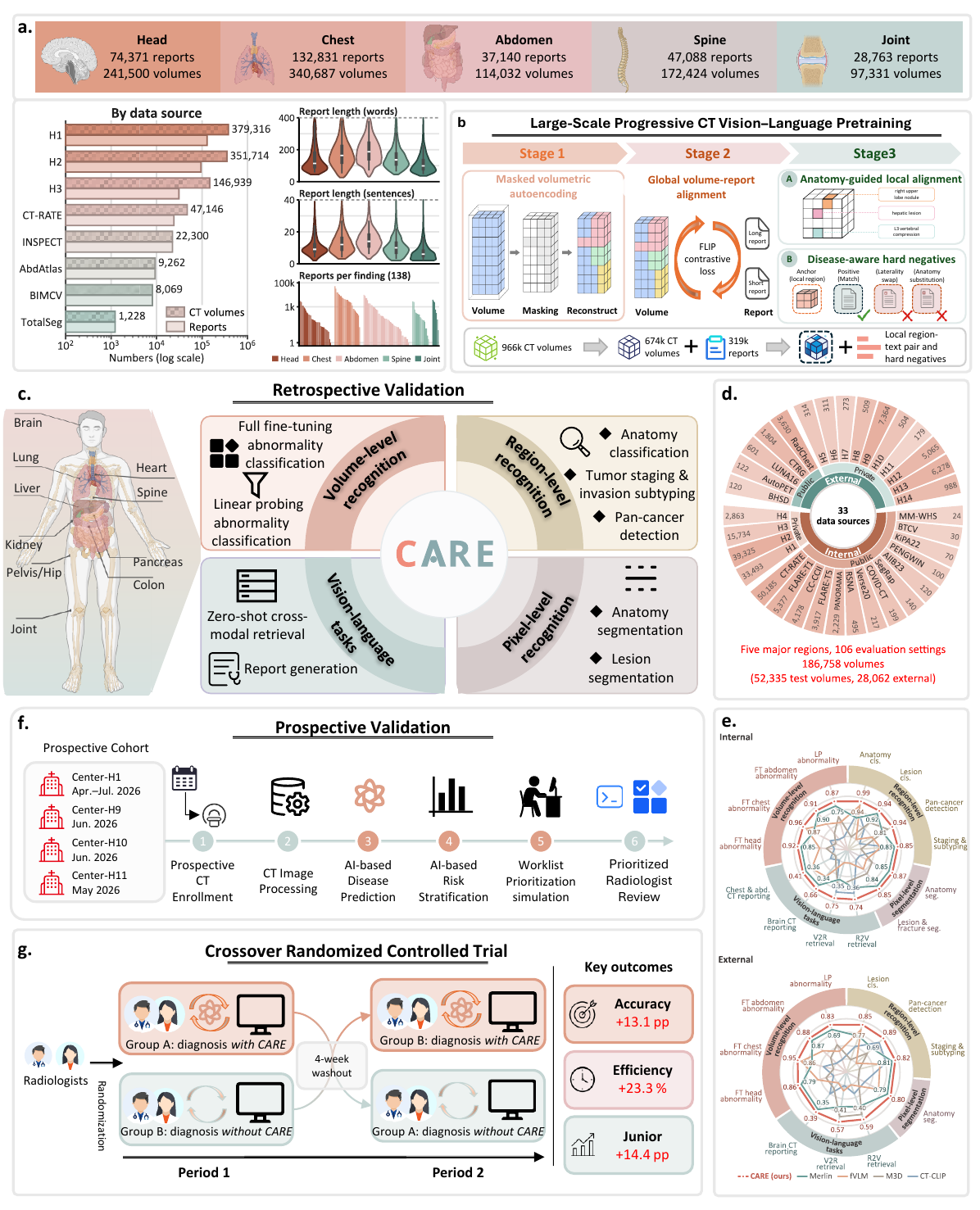}

\begin{figure}[t]
    \MainFigCaptionSetup
    \caption{\textbf{Overview of CARE's development and evaluation.} A large-scale CT dataset comprising over one million volumes was constructed to train and validate CARE, followed by prospective evaluation and a crossover randomized controlled trial (RCT).
        \textbf{a,} Pretraining corpus composition across five major regions from eight data sources. Bars show CT volume counts and counts of radiology reports or anatomy-based textual annotations by cohort;
        inset plots summarize report length and the frequencies of abnormal radiological findings.
        \textbf{b,} Three-stage progressive pretraining: masked volumetric autoencoding (Stage~1), global volume-to-report contrastive alignment (Stage~2), and fine-grained discrimination through anatomy-guided local alignment and disease-aware hard-negative mining (Stage~3).
        \textbf{c,} Retrospective benchmarking across head, chest, abdomen, spine and joint CT, organized into volume-level recognition, region-level recognition, pixel-level recognition and vision--language tasks, with representative tasks shown across anatomical regions.
        \textbf{d,} Distribution of retrospective data sources and evaluation settings across tasks and anatomical regions.
        \textbf{e,} Performance comparison of CARE with four CT foundation models~\cite{ctclip,m3d,fvlm,merlin} across internal and external evaluation settings using task-specific performance metrics.
        \textbf{f,} Workflow for prospective clinical validation.
        \textbf{g,} Design of the crossover RCT comparing CARE-assisted and unassisted radiologist interpretation, with key outcomes in diagnostic accuracy, reading efficiency and junior-reader accuracy. pp denotes percentage points.
    }
    \label{fig:overview0}
\end{figure}

Recent advances in AI have begun to revolutionize the landscape of CT interpretation, with deep learning models showing potential to improve diagnostic accuracy and efficiency by automating and augmenting diagnostic assessment~\cite{headctcritical,ardila2019lungct,panda2023,grape,iaorta,eagle,xiong2025renalmass,blds}.
However, the application of AI to comprehensive CT interpretation has not yet been well established.
Prior studies largely focused on specific diseases, and were generally constrained by small, homogeneous datasets that fail to capture the full spectrum of anatomical diversity and data heterogeneity encountered in routine practice \cite{medicalfmreview,imagingx}.
Overall, the development of a generalizable AI model with evidence of real-world clinical utility for CT interpretation remains challenging.

The emergence of foundation models has opened new opportunities for the clinical translation of AI in CT interpretation \cite{m3d,radfm,merlin,fvlm,hlip,glmae,mim,fm-headct,braingpt}.
Pretrained on large and diverse datasets, these models have shown promising performance across a range of diagnostic tasks.
However, existing CT foundation models remain constrained by limited anatomical, abnormality and task coverage.
CT-CLIP was developed primarily for chest CT~\cite{ctclip}, whereas Merlin focused on abdominal CT~\cite{merlin}.
fVLM expanded anatomical coverage across the chest and abdomen to 15 anatomical structures, but was primarily assessed on abnormality classification~\cite{fvlm}, while M3D extended 3D vision--language modeling to a wide range of tasks but lacked systematic evaluation across major anatomical regions and a broad spectrum of radiological findings~\cite{m3d}.
Although these studies demonstrate strong performance within their respective settings, evidence for broad generalization across major anatomical regions, diverse radiological findings, and multiple interpretation tasks remains limited.
Moreover, previous models have been evaluated predominantly retrospectively, with prospective validation in real-world settings and human--AI evaluation still scarce, limiting their clinical utility in routine practice \cite{merlin,ctclip,m3d,fvlm,touchstone}.

These challenges highlight the importance of developing a generalizable CT foundation model with rigorous validation across diverse clinical settings.
In this study, we introduce CARE, a generalizable \textbf{C}T found\textbf{a}tion model with la\textbf{r}ge-scale pr\textbf{e}training.
To develop CARE, we first curated the largest multi-anatomical CT dataset to date, comprising over one million CT volumes from 14 medical centers and 23 public datasets, including over 960,000 volumes used for pretraining.
Then, we introduced a three-stage pretraining strategy to progressively align large-scale CT volumes with the radiology reports from global to fine-grained levels, aiming to establish generalizable representations across different anatomical regions and diverse radiological findings.
CARE's performance was systematically evaluated on 26 internal and 32 external cohorts across a broad range of clinical tasks, spanning volume-level, region-level, pixel-level recognition, and vision--language tasks.
Across the 106 evaluation settings, CARE exceeded the strongest baseline, Merlin, by an average of 18.7 percentage points on the task-specific primary metrics, with gains of 19.2 and 18.2 percentage points in internal and external settings, respectively.
To assess its real-world utility, we further evaluated CARE in a multicenter prospective study of over 3,800 patients, demonstrating that CARE retained robust diagnostic performance across head, chest and abdomen CT and supported three-tier worklist prioritization under prespecified safety criteria in a simulated workflow at Center-H1.
In a registered RCT (ClinicalTrials.gov ID: NCT07555002), we showed that CARE's assistance improved diagnostic accuracy, increased inter-reader agreement, and reduced reading time for 12 board-certified radiologists.
Overall, through rigorous retrospective and prospective analyses, we demonstrate the practical value and broad applicability of CARE, supporting its potential integration into real-world clinical practice.

\section{Results}\label{sec:results}

\subsection*{Cohort composition and study design}

Developing a CT foundation model for broad clinical applications necessitates a comprehensive understanding of the anatomical, clinical and acquisition heterogeneity inherent in routine CT practice.
To address this, we curated 1,034,613 CT volumes from 14 medical centers and 23 public data sources, spanning head, chest, abdomen, spine and joints, covering diverse clinical conditions and imaging acquisition, as detailed in the Methods (Fig.~\ref{fig:overview0}a,d; Extended Data Figs.~\ref{fig:ed_pipeline} and~\ref{fig:ed_geographic_distribution}; Extended Data Tables~\ref{tab:ed_pretraining_data_sources} and~\ref{tab:ed_retrospective_downstream_source_mapping}).

For pretraining, we used 965,974 series-level CT volumes from three medical centers and five public datasets, of which 675,600 had corresponding radiology reports or anatomy-based textual annotations (320,193 reports and textual annotations in total; Figs.~\ref{fig:overview0}a,b; Extended Data Table~\ref{tab:ed_pretraining_data_sources}).
To systematically assess transferability and generalizability, we evaluated CARE across 106 retrospective evaluation settings (52 internal and 54 external) in four categories: volume-level recognition, region-level recognition, pixel-level recognition, and vision--language tasks (Fig.~\ref{fig:overview0}c--e; Extended Data Fig.~\ref{fig:ed_retrospective_head_to_head}; Extended Data Tables~\ref{tab:ed_evaluation_scope} and~\ref{tab:ed_companion_pertask_delta}).
We also performed an exploratory radiologist evaluation of CARE-assisted report drafting, in which four radiologists drafted reports under conventional and CARE-assisted conditions, followed by blinded pairwise preference assessment by three additional senior radiologists (Fig.~\ref{fig:figure4}g--i; Extended Data Tables~\ref{tab:ed_tab_rct_rg_quality}--\ref{tab:ed_tab_rct_rg_blind_paired_preference_assessment}).

To further bridge retrospective benchmarking and clinical translation, we conducted a prospective observational study involving 3,840 patients across four medical centers: the Third Affiliated Hospital of Southern Medical University (Center-H1; n=3,189), Zhujiang Hospital, Southern Medical University (Center-H9; n=176), the First People's Hospital of Wuxue (Center-H10; n=382), and Wuhan First Hospital (Center-H11; n=93; Figs.~\ref{fig:overview0}f and~\ref{fig:figure5}a).
Patients were included according to prespecified eligibility criteria (Extended Data Fig.~\ref{fig:ed_prospective_cases}).
CARE was evaluated across 17 diagnostic tasks in head, chest and abdomen CT, and three target-versus-normal subsets from Center-H1, comprising 1,016 patients, were used in a triage simulation to assess AI-based risk stratification and three-tier worklist prioritization (Fig.~\ref{fig:figure5}a,e--h; Extended Data Tables~\ref{tab:ed_prospective_patient_characteristics} and~\ref{tab:ed_triage_operating_points}).

To directly assess the effect of AI assistance on radiologist decision-making, we conducted a registered crossover RCT (ClinicalTrials.gov ID: NCT07555002) involving 12 board-certified radiologists and 310 cases involving head, chest and abdomen (Figs.~\ref{fig:overview0}g and~\ref{fig:figure6}a; Extended Data Fig.~\ref{fig:ed_reader_study_design}; Extended Data Tables~\ref{tab:ed_reader_participants} and~\ref{tab:ed_reader_case_characteristics}).
Each radiologist interpreted the same case set with and without AI assistance in two periods separated by a 4-week washout, enabling paired within-reader comparisons of diagnostic accuracy and reading time, as well as assessment of inter-reader agreement across radiologists (Extended Data Fig.~\ref{fig:ed_reader_study_design}).

\MainFigure{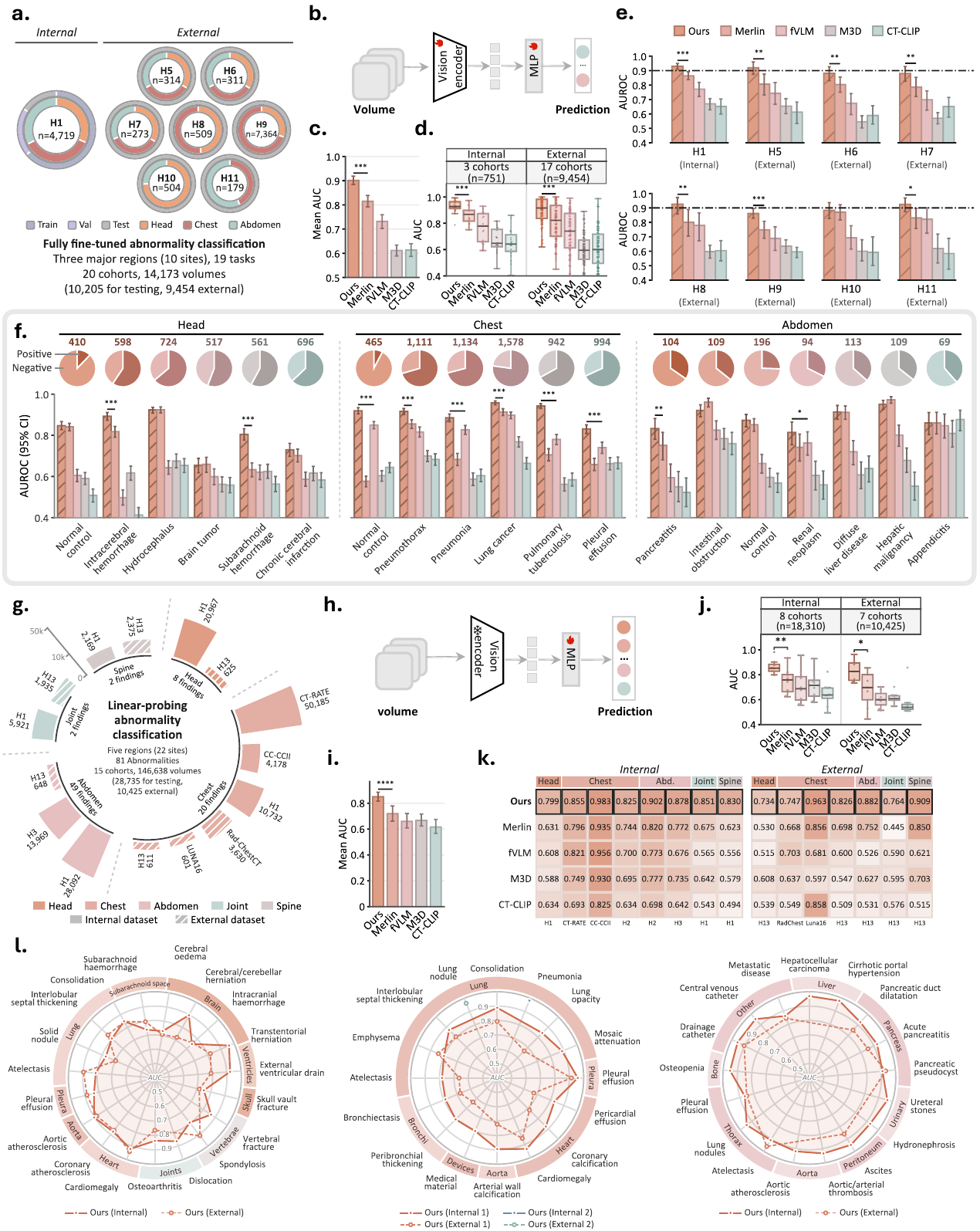}

\begin{figure}[t]
    \MainFigCaptionSetup
    \caption{
        \textbf{Volume-level recognition with CARE: abnormality classification under full fine-tuning and linear probing settings.}
        \textbf{a,} Cohort overview for abnormality classification under full fine-tuning.
        \textbf{b,} Full fine-tuning framework for abnormality classification.
        \textbf{c,} Mean AUC across cohorts for abnormality classification under full fine-tuning, comparing CARE with four CT foundation model baselines~\cite{ctclip,m3d,fvlm,merlin}.
                    Error bars denote 95\% confidence intervals (CIs).
        \textbf{d,} Distribution of cohort-level AUC values in internal and external evaluations.
                    Boxes show medians and interquartile ranges (IQRs);
                    whiskers extend to the most extreme values within 1.5$\times$IQR of the quartiles.
                    Outliers beyond the whiskers are shown as individual points.
        \textbf{e,} Center-level AUC across the internal center and seven external centers.
        \textbf{f,} Per-task performance pooled across internal and external head, chest and abdomen cohorts.
                    Pie charts show positive and negative class composition.
                    Numbers above the pie charts indicate the number of positive cases.
        \textbf{g,} Cohort overview and abnormality coverage for linear probing classification.
        \textbf{h,} Linear probing framework for abnormality classification.
        \textbf{i,} Mean AUC values across cohorts for abnormality classification under linear probing.
        \textbf{j,} Distribution of cohort-level AUC values in internal and external evaluations.
        \textbf{k,} Macro AUC heatmap comparing CARE with four CT foundation-model baselines~\cite{ctclip,m3d,fvlm,merlin} across all cohorts;
        black outlines indicate the best-performing model in each evaluation setting, with ties marked in all tied cells.
        \textbf{l,} Finding-level performance of CARE in internal and external cohorts spanning head, chest, abdomen, spine, and joint CT.
        Asterisks indicate comparisons between CARE and the strongest baseline (*$P$<0.05, **$P$<0.01, ***$P$<0.001).
    }
    \label{fig:figure2}
\end{figure}

\subsection{Volume-level recognition}
\label{sec:figure2}
Accurate classification of clinically relevant abnormalities is a fundamental component of CT interpretation, providing diagnostic information that informs subsequent clinical assessment and management~\cite{titano2018cranialct,macmahon2017fleischner}.
To rigorously evaluate CARE, we validated it on abnormality classification under full fine-tuning and linear probing settings~\cite{merlin,fvlm,ctclip} (Fig.~\ref{fig:figure2}a,g; Extended Data Tables~\ref{tab:ed_fig2_tab_disease_cohort_composition} and~\ref{tab:ed_fig2_LN_cohort_composition}).
Full fine-tuning evaluated 19 diagnostic tasks across head, chest and abdomen CT, adapting both the encoder and a task-specific head to each task (Fig.~\ref{fig:figure2}b).
Linear probing trained only a lightweight head on frozen features, testing how readily a broader spectrum of abnormalities could be separated without altering the encoder (Fig.~\ref{fig:figure2}h).
Building on this frozen-feature setting, we further expanded the evaluation from 19 to 81 abnormality classification tasks across 22 anatomical sites within five major anatomical regions (head, chest, abdomen, spine and joints), assessing the transferability of CARE representations (Fig.~\ref{fig:figure2}g; Extended Data Table~\ref{tab:ed_fig2_LN_cohort_composition}).

\paragraph{Abnormality classification under full fine-tuning across 19 tasks.}
Accurate abnormality classification is essential for clinically reliable CT interpretation and patient management~\cite{merlin,ctclip}.
We therefore evaluated CARE across 19 classification tasks covering abnormalities in head, chest and abdomen CT, comprising 20 cohorts and 14,173 CT volumes, including 9,454 external test volumes from 17 cohorts across seven independent medical centers (Fig.~\ref{fig:figure2}a; Extended Data Table~\ref{tab:ed_fig2_tab_disease_cohort_composition}).
For each task, the pretrained CARE visual encoder was adapted with a task-specific classification head (Fig.~\ref{fig:figure2}b).
Across all cohorts, CARE achieved the highest mean AUC among the five evaluated foundation models~\cite{ctclip,m3d,fvlm,merlin}, significantly outperforming the second-best model Merlin~\cite{merlin} by 8.8~pp ($P<0.001$; Fig.~\ref{fig:figure2}c; Extended Data Table~\ref{tab:ed_finetune_center_region}).
CARE maintained the highest AUC distribution in both internal and external cohorts (Fig.~\ref{fig:figure2}d; Extended Data Table~\ref{tab:ed_finetune_center_region}).
Across the seven external centers, CARE achieved mean AUC values ranging from 0.862 to 0.926, compared with 0.749 to 0.871 for the strongest baseline, with significant improvements at six of seven centers ($P<0.05$; Fig.~\ref{fig:figure2}e; Extended Data Table~\ref{tab:ed_fig2_finetune_center}).
Across anatomical regions in the pooled internal and external evaluation, CARE retained the strongest mean performance in head, chest and abdomen CT, achieving mean AUC values of 0.809, 0.909 and 0.881, respectively, compared with 0.763, 0.819 and 0.864 for the strongest baselines (Fig.~\ref{fig:figure2}f; Extended Data Table~\ref{tab:ed_fig2_finetune_disease}).
At the individual-task level, CARE achieved particularly high discrimination for hydrocephalus with an AUC of 0.924 (95\% CI, 0.908--0.936), pulmonary tuberculosis with an AUC of 0.943 (95\% CI, 0.931--0.954) and diffuse liver disease with an AUC of 0.914 (95\% CI, 0.878--0.945), while showing its largest improvements over the strongest baselines among disease tasks for subarachnoid hemorrhage, pulmonary tuberculosis and pleural effusion (17.2, 16.3 and 9.1 percentage points, respectively; all $P<0.001$; Fig.~\ref{fig:figure2}f; Extended Data Table~\ref{tab:ed_fig2_finetune_disease}).
Cohort- and task-specific AUC, sensitivity and specificity for CARE are provided in Extended Data Tables~\ref{tab:ed_disease_cls_cohort_head}--\ref{tab:ed_disease_cls_cohort_abdomen}.

\paragraph{Linear probing abnormality classification expanded to 81 tasks.}
To test whether CARE representations could scale to a broader spectrum of abnormalities with minimal task-specific adaptation, we next evaluated linear probing across 81 abnormalities spanning head, chest, abdomen, spine and joint CT, using 28,735 test CT volumes from 15 cohorts, including 10,425 volumes from seven external cohorts (Fig.~\ref{fig:figure2}g; Extended Data Table~\ref{tab:ed_fig2_LN_cohort_composition}).
CARE achieved the highest mean AUC of 0.850 across the 15 linear probing cohorts among the five evaluated foundation models, with significant improvements over the strongest baseline in 13 of 15 cohorts (all $P<0.05$; Fig.~\ref{fig:figure2}i; Extended Data Table~\ref{tab:ed_fig2_tab_fig2_LN_cohort}).
It also maintained the highest AUC distribution in both internal and external cohorts, with mean AUC values of 0.865 and 0.832, respectively (Fig.~\ref{fig:figure2}j; Extended Data Table~\ref{tab:ed_fig2_tab_fig2_LN_cohort}).
Across anatomical regions, CARE achieved mean AUC values of 0.887 on abdomen CT, 0.869 on spine CT and 0.808 on joint CT, exceeding the strongest baselines by 10.6, 13.3 and 18.9 percentage points, respectively (Fig.~\ref{fig:figure2}k; Extended Data Table~\ref{tab:ed_fig2_tab_fig2_LN_cohort}).
Finding-level analysis further demonstrated that CARE recognized a broad spectrum of abnormalities across head, chest, abdomen, spine and joint CT (Fig.~\ref{fig:figure2}l; Extended Data Tables~\ref{tab:ed_abnormality_internal} and \ref{tab:ed_abnormality_external}).
CARE achieved strong discrimination for clinically important abnormalities, including transtentorial herniation with an AUC of 0.962 (95\% CI, 0.919--0.992), pleural effusion with an AUC of 0.959 (95\% CI, 0.940--0.976), hepatocellular carcinoma with an AUC of 0.970 (95\% CI, 0.938--0.996), vertebral fracture with an AUC of 0.866 (95\% CI, 0.777--0.942) and joint dislocation with an AUC of 0.866 (95\% CI, 0.797--0.927; Fig.~\ref{fig:figure2}l; Extended Data Table~\ref{tab:ed_abnormality_internal}).
CARE maintained strong performance across external cohorts, with AUC values of 0.942 (95\% CI, 0.870--0.989) for cardiomegaly, 0.915 (95\% CI, 0.902--0.927) for pleural effusion, 0.897 (95\% CI, 0.831--0.949) for atelectasis, 0.932 (95\% CI, 0.912--0.950) for pancreatic pseudocyst and 0.909 (95\% CI, 0.862--0.948) for spondylosis (Fig.~\ref{fig:figure2}l; Extended Data Table~\ref{tab:ed_abnormality_external}).
These results indicate that CARE representations retain broad abnormality separability with only lightweight task-specific adaptation.

Together, these results demonstrate robust abnormality discrimination across anatomical regions, independent centers and heterogeneous acquisition settings.
Linear probing further showed that CARE representations could transfer to a substantially broader range of abnormalities without computationally intensive fine-tuning.

\MainFigure{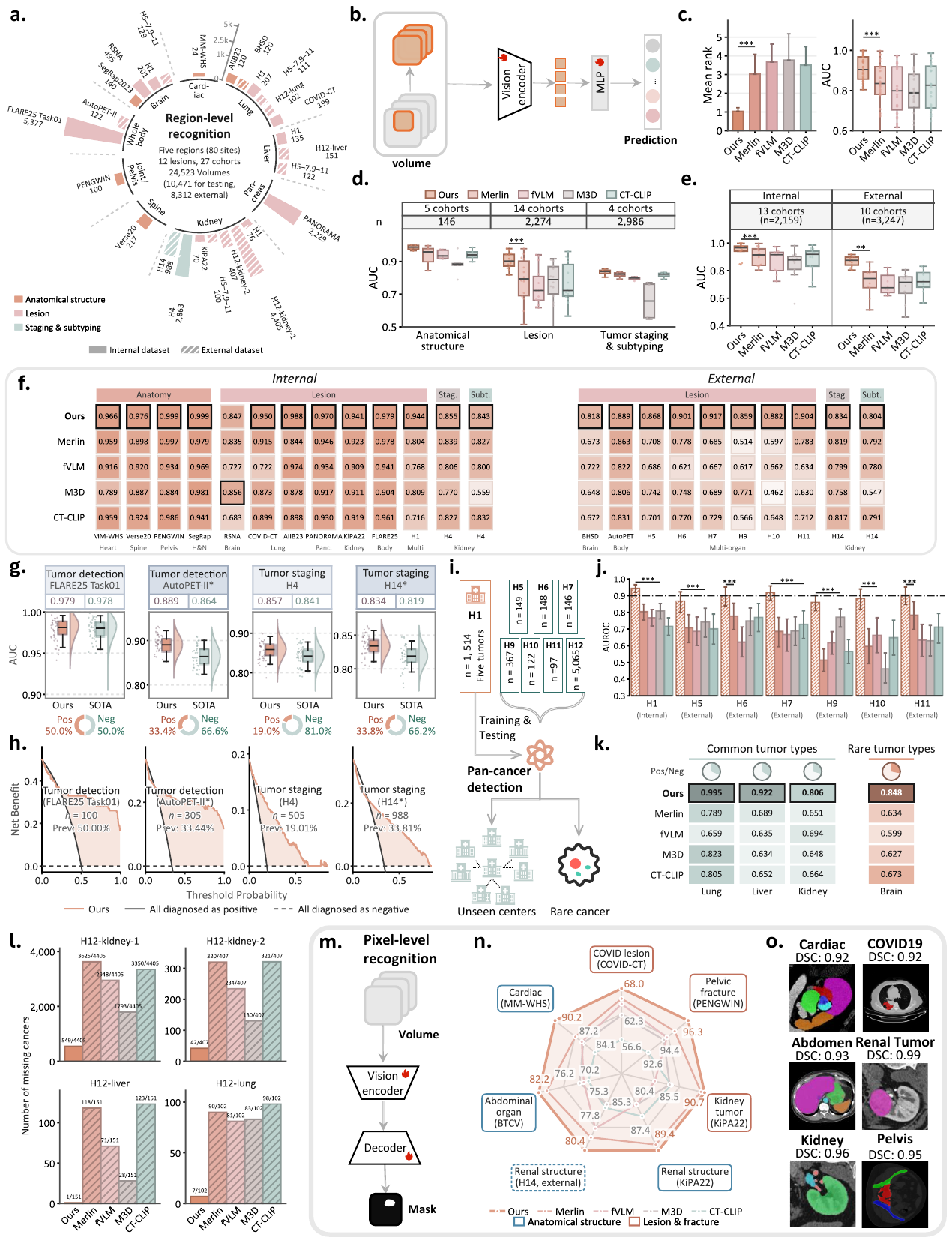}

\begin{figure}[t]

    \MainFigCaptionSetup

    \caption{
    \textbf{Region-level and pixel-level recognition with CARE: anatomical and lesion classification, tumor staging and invasion subtyping, and segmentation.}
    \textbf{a,} Cohort overview for region-level recognition.
    \textbf{b,} Region-level recognition framework.
    \textbf{c,} Mean rank across all 27 region-level recognition cohorts (left) and AUC distribution across 23 cohorts (right).
    \textbf{d,} AUC distributions across anatomical structure, lesion, and tumor staging and invasion subtyping cohorts.
    \textbf{e,} AUC distributions across internal and external cohorts.
    \textbf{f,} Macro AUC heatmap comparing CARE with CT foundation-model baselines~\cite{ctclip,m3d,fvlm,merlin} across the 23 AUC-evaluable cohorts.
    \textbf{g,} Bootstrap AUC distributions for CARE and the strongest baseline across four cohorts.
    \textbf{h,} Decision-curve analyses using the same evaluation units as in panel \textbf{g} with treat-all and treat-none reference strategies.
    \textbf{i,} Multicenter evaluation design for pan-cancer detection across unseen centers and rare cancers.
    \textbf{j,} Pan-cancer detection performance across the internal cohort and six unseen cohorts.
    \textbf{k,} AUC comparison across common and rare tumor types in external cohorts.
    \textbf{l,} Missed cancer-positive volumes across four cohorts under high-specificity operating points.
    \textbf{m,} Pixel-level recognition framework with CARE.
    \textbf{n,} DSC comparison with foundation model baselines~\cite{ctclip,m3d,fvlm,merlin} across seven segmentation evaluation settings spanning anatomical structures and lesions.
    \textbf{o,} Visualizations of segmentation results.
    }

    \label{fig:figure3}

\end{figure}

\subsection{Region-level recognition}
\label{sec:finding_characterisation}

CT interpretation requires assessment at finer spatial scales to identify the anatomical structure involved, distinguish lesions, and evaluate tumor stage and invasion~\cite{macmahon2017fleischner,gore2017liverlesions,herts2018renalmass}.
These capabilities are essential for precision oncology and directly inform subsequent surgical and treatment planning.
To evaluate these capabilities, we assessed CARE at two spatial levels: region-level recognition assessed its ability to classify anatomically localized CT subvolumes for anatomical structure and lesion recognition, and characterize tumor stages or invasion patterns, whereas pixel-level recognition (\textit{i.e.,} segmentation) assessed whether CARE preserved the spatial information required for anatomical and lesion delineation, particularly for tumors.

\paragraph{\textbf{Region-level recognition of anatomical structures, lesions, tumor staging and invasion subtyping across five major regions.}}
We evaluated CARE on 10,471 test CT volumes across 27 cohorts spanning five major anatomical regions, including 8,312 from external datasets (Fig.~\ref{fig:figure3}a; Extended Data Table~\ref{tab:ed_fig3_tab_roi_cohort_composition}).
The evaluation comprised three task categories: anatomical structure classification across 79 anatomical structures, lesion classification across 14 lesion types, and tumor staging and invasion subtyping.
Region-level volumes were extracted using available masks from public datasets or masks generated by TotalSegmentator~\cite{totalsegmentator} when needed.
Each region-level volume was then classified via the pretrained vision encoder followed by a classification head (Fig.~\ref{fig:figure3}b).
Of the 27 cohorts, 23 were eligible for AUC-based evaluation (Fig.~\ref{fig:figure3}c--f), whereas the remaining four positive-only cohorts were evaluated separately in the missed-cancer analysis (Fig.~\ref{fig:figure3}l; Extended Data Table~\ref{tab:ed_fig3_tab_missed_tumors}).
Across these cohorts, CARE achieved the best rank and the highest mean AUC of 0.910 (95\% CI, 0.883--0.937), significantly outperforming the strongest baseline Merlin (0.824, 95\% CI, 0.770--0.878; +8.6~pp, $P<0.001$; Fig.~\ref{fig:figure3}c; Extended Data Table~\ref{tab:ed_fig3_tab_fig3ce}).
CARE had higher mean AUC point estimates across the three task categories: anatomical structure (0.986; 95\% CI, 0.968--1.000; $P=0.063$), lesion (0.905; 95\% CI, 0.877--0.933; $P<0.001$), and tumor staging and invasion subtyping (0.835; 95\% CI, 0.799--0.870; $P=0.125$) (Fig.~\ref{fig:figure3}d; Extended Data Table~\ref{tab:ed_fig3_tab_fig3d}).
Notably, the largest gain was observed in lesion classification, where CARE exceeded Merlin by 11.9~pp (0.905 vs 0.786; $P<0.001$; Fig.~\ref{fig:figure3}d; Extended Data Table~\ref{tab:ed_fig3_tab_fig3d}).
CARE also maintained higher performance across both internal and external evaluations, achieving mean AUC values of 0.943 (95\% CI, 0.909--0.977) across 13 internal cohorts ($n=2,159$) and 0.868 (95\% CI, 0.840--0.895) across 10 external cohorts ($n=3,247$; Fig.~\ref{fig:figure3}e; Extended Data Table~\ref{tab:ed_fig3_tab_fig3ce}).
Across 23 AUC-evaluable cohorts, CARE ranked first or tied for first in 22, with the heatmap showing consistent advantages across anatomical regions, including head, chest, abdomen, spine, and joints (Fig.~\ref{fig:figure3}f; Extended Data Table~\ref{tab:ed_fig3_tab_fig3f_roi_auc}).
Notably, CARE demonstrated strong performance in tumor detection, achieving AUC values of 0.979 (95\% CI, 0.952--0.998) on FLARE25 Task01 and 0.889 (95\% CI, 0.846--0.925) on AutoPET-II, compared with 0.978 and 0.863 for the strongest baselines, respectively. For renal tumor staging, CARE achieved an AUC of 0.834 (95\% CI, 0.806--0.862) on H14, compared with 0.819 for the strongest baseline (Fig.~\ref{fig:figure3}f; Extended Data Table~\ref{tab:ed_fig3_tab_fig3f_roi_auc}).
Decision-curve analysis quantified the net benefit of CARE across decision thresholds, accounting for the relative consequences of false-positive and false-negative predictions~\cite{zheng2026gastrictstage,vickers2006decisioncurve}.
Across the four cohorts evaluated by decision-curve analysis, CARE showed positive net benefit over broad threshold ranges relative to the treat-all and treat-none reference strategies (Fig.~\ref{fig:figure3}h; Extended Data Table~\ref{tab:dca}).
Together, these results show that CARE provides robust representations for fine-grained anatomical structure and lesion classification, tumor staging and invasion subtyping across diverse settings.

A clinically useful foundation model should generalize across the institutions and cancer types represented during downstream development, particularly to unseen centers and rare cancers.
To directly assess this capability, we established a pan-cancer detection setting using the H1 training and validation cohorts ($n=1,164$), and evaluated it on the held-out H1 test cohort ($n=350$) and independent cohorts from six different medical centers ($n=1,029$) that span the same sources of clinical heterogeneity (Fig.~\ref{fig:figure3}i; Extended Data Table~\ref{tab:ed_fig3_tab_roi_cohort_composition}).
On the internal test cohort, CARE achieved an AUC of 0.944 (95\% CI, 0.920--0.966), exceeding the strongest baseline, M3D~\cite{m3d} (AUC, 0.809; 95\% CI, 0.761--0.853), by 13.5~pp (Fig.~\ref{fig:figure3}j; Extended Data Table~\ref{tab:ed_fig3_tab_fig3f_roi_auc}).
Across the six unseen centers, CARE achieved a mean AUC of 0.889, ranking first at all six sites and exceeding the strongest baseline CT-CLIP on average performance by 20.1~pp (Fig.~\ref{fig:figure3}j; Extended Data Table~\ref{tab:ed_fig3_tab_fig3f_roi_auc}).
Across cancer types, including rare cancers, CARE achieved mean AUC values of 0.995 for lung cancer, 0.922 for liver cancers, 0.806 for renal cancers, and 0.848 for glioma, outperforming all four comparison models in mean AUC for each cancer type (Fig.~\ref{fig:figure3}k; Extended Data Table~\ref{tab:ed_fig3_tab_fig3k}).
To further assess cancer detection sensitivity, we selected thresholds to achieve 90\% specificity on the H1 validation set and applied them unchanged to four positive-only H12 cohorts to quantify missed cancer-positive CT volumes.
Across these four cohorts, CARE only missed 11.8\% of cancer-positive volumes, compared with 40.2\% for the second-best model, M3D.
This represents a 70.6\% relative reduction in missed cancer-positive volumes (Fig.~\ref{fig:figure3}l; Extended Data Table~\ref{tab:ed_fig3_tab_missed_tumors}).
Together, these results demonstrate that CARE retains robust discrimination across institutional shifts and cancer types, with favorable sensitivity under the fixed high-specificity operating point.

\paragraph{\textbf{Segmentation of anatomical structures and lesions.}}
Beyond region-level assessment, CT interpretation often requires accurate delineation of anatomical structures and lesions to define their spatial extent and inform surgical planning.
We evaluated CARE across seven segmentation evaluation settings covering anatomical structures, lesions, and fractures, using a UNETR decoder with a LoRA-fine-tuned pretrained vision encoder~\cite{hu2022lora} (Fig.~\ref{fig:figure3}m; Extended Data Table~\ref{tab:seg_datasets}).
CARE achieved the highest Dice similarity coefficient (DSC) in all cohorts, including DSC values of 0.902 (95\% CI, 0.900--0.905) for cardiac structure segmentation, and 0.963 (95\% CI, 0.955--0.970) for pelvic fracture segmentation (Fig.~\ref{fig:figure3}n; Extended Data Table~\ref{tab:ed_fig3_tab_fig3_segmentation}).
This advantage was consistent across cardiac, abdominal, renal, and pelvic targets, with CARE outperforming all four comparison models~\cite{ctclip,m3d,fvlm,merlin}.
For renal tumors, accurate delineation of the kidney and tumor provides the spatial information needed to assess anatomical involvement and tumor extent, which are central to preoperative staging and surgical planning~\cite{yuan2025rccstaging,xiong2025renalmass}.
On renal CT, CARE achieved DSC values of 0.894 (95\% CI, 0.877--0.909) for renal structures and 0.907 (95\% CI, 0.876--0.934) for renal tumors, while retaining a DSC of 0.804 (95\% CI, 0.774--0.831) for renal structures on the external cohort, supporting accurate anatomical delineation and tumor localization across datasets (Extended Data Table~\ref{tab:ed_fig3_tab_fig3_segmentation}).
Visualization further demonstrated accurate delineation of anatomical structures (\textit{e.g.,} cardiac structures, abdominal organs) and lesions (\textit{e.g.,} renal tumors, pulmonary lesions, pelvic fractures; Fig.~\ref{fig:figure3}o).

Together, these rigorous evaluations show that CARE supports CT interpretation at multiple levels, from region-level anatomical and lesion classification, tumor staging and invasion subtyping to pixel-level segmentation of anatomical structures and lesions.

\subsection{Vision--language tasks}

\label{sec:clinical_communication}

Accurate CT interpretation requires not only the recognition of abnormalities and the assignment of a diagnosis, but also the interpretation in their clinical context to assess their relevance for patient care~\cite{seah2025reportgeneration}.
A model capable of retrieving pertinent examinations and generating reliable reports could reduce this interpretation burden and facilitate subsequent diagnostic as well as management decisions~\cite{moor2023gmai,tu2024generalistbiomedicalai,seah2025reportgeneration}.
To assess these capabilities, we evaluated CARE on two tasks: zero-shot cross-modal retrieval and report generation (Fig.~\ref{fig:figure4}a,d).
These tasks evaluate the capacity to correlate imaging studies with their corresponding radiological narratives and compose structured summaries of the imaging content.

\MainFigure{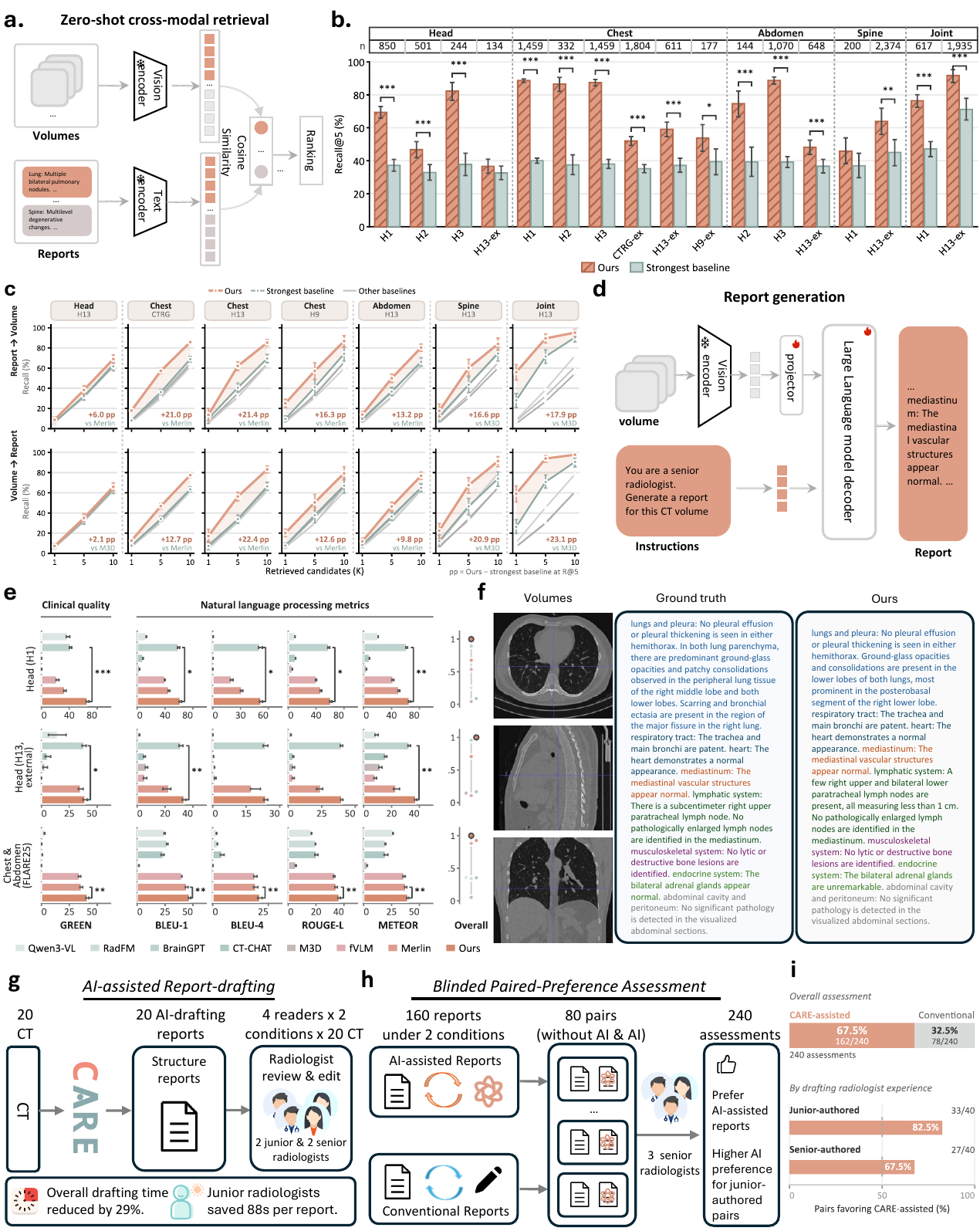}

\begin{figure}[t]

  \MainFigCaptionSetup

  \caption{
      \textbf{Vision--language tasks with CARE: zero-shot cross-modal retrieval and report generation.}
      \textbf{a,} Framework for leveraging CARE for zero-shot cross-modal retrieval.
      \textbf{b,} Per-cohort performance comparison of CARE with the strongest baseline across zero-shot cross-modal retrieval, measured by bidirectional Recall@5.
      \textbf{c,} Bidirectional zero-shot cross-modal retrieval performance on all external cohorts across anatomical regions, measured by Recall@K ($K$=1, 5, 10).
      \textbf{d,} Framework for leveraging CARE for report generation.
      \textbf{e,} Report generation performance across three cohorts using clinical-quality and automated evaluation metrics, including GREEN~\cite{green}, BLEU-1 and BLEU-4~\cite{bleu}, ROUGE-L~\cite{rouge}, and METEOR~\cite{meteor}.
      \textbf{f,} Example of report generation showing the input CT volume, reference report and report generated by CARE.
      \textbf{g,} CARE-assisted report-drafting workflow, in which CARE generated structured draft reports for radiologist review and editing.
      \textbf{h,} Blinded paired-preference assessment by three additional senior radiologists (>10 years of experience), comparing CARE-assisted and conventional reports.
      \textbf{i,} Overall preference results and comparisons between junior- and senior-authored reports.
  }

  \label{fig:figure4}

\end{figure}

\paragraph{\textbf{Zero-shot cross-modal retrieval.}}
Efficient retrieval of similar examinations can support diagnostic interpretation by enabling comparison with reference cases and clinician verification, while also providing a resource for radiology education and training~\cite{3dmir,haubold2023aicopilot}.
Zero-shot cross-modal retrieval evaluates whether a model can match a CT volume with its corresponding radiology report and vice versa, testing whether image--text alignment learned during pretraining generalizes across anatomies and acquisition environments~\cite{merlin,ctclip}.
We evaluated CARE against four CT foundation models~\cite{ctclip,m3d,fvlm,merlin} across 17 cohorts spanning five major anatomical regions, comprising 14,559 volume--report pairs from 10 internal cohorts ($n=6,876$) and seven external cohorts ($n=7,683$; Fig.~\ref{fig:figure4}b; Extended Data Table~\ref{tab:ed_fig4_tab_retr_cohort_composition}).
Volumes and reports were encoded separately, pairwise cosine similarities were then computed between the resulting embeddings, and candidates finally were ranked by similarity in both volume-to-report and report-to-volume directions (Fig.~\ref{fig:figure4}a).
CARE achieved mean bidirectional Recall@5 values of 74.66\% across internal cohorts and 57.92\% across external cohorts, outperforming the corresponding second-best baselines, CT-CLIP and M3D, by 38.89 and 17.29~pp, respectively (Fig.~\ref{fig:figure4}b; Extended Data Table~\ref{tab:ed_retrieval_directional_recall5}).
Across the seven external cohorts, CARE consistently outperformed the strongest baseline at Recall@1, Recall@5 and Recall@10 in both retrieval directions (Fig.~\ref{fig:figure4}c; Extended Data Table~\ref{tab:ed_fig4_retr_external_cohort}).
At Recall@5, particularly large gains were observed on the external H13-chest cohort (+21.4~pp for report-to-volume and +22.4~pp for volume-to-report) and the H13-joint cohort (+17.9 and +23.1~pp, respectively; Fig.~\ref{fig:figure4}c; Extended Data Table~\ref{tab:ed_fig4_retr_external_cohort}).
These results demonstrate that CARE can reliably match CT volumes with their corresponding radiology reports across diverse settings, supporting the potential for reducing manual search burden and facilitating case comparison during interpretation.

\paragraph{\textbf{Report generation.}}
A primary challenge in routine radiology practice is to write accurate and detailed radiology reports, a central yet time-consuming responsibility~\cite{udare2022radiologist,seah2025reportgeneration}.
This motivates evaluating whether CARE can generate clinically structured radiology reports from CT scans, requiring preservation of anatomical context, recognition of abnormalities, and avoidance of unsupported findings~\cite{hamamci2024ct2rep,green}.
We used CARE as the vision encoder and fine-tuned a multimodal projector together with a pretrained Qwen3-VL decoder~\cite{qwen3vl} to generate structured radiology reports.
We benchmarked against Qwen3-VL~\cite{qwen3vl}, a radiology multimodal foundation model~\cite{radfm}, a region-specific report generation model~\cite{braingpt}, and four CT foundation models~\cite{ctclip,m3d,fvlm,merlin} paired with their available or matched language decoders.
To rigorously evaluate the quality of generated reports, we adopted four widely used conventional natural language processing (NLP) metrics, including BLEU-1, BLEU-4~\cite{bleu}, ROUGE-L~\cite{rouge}, and METEOR~\cite{meteor}, together with the clinically grounded GREEN metric~\cite{green} for assessing clinical correctness.
Across the three cohorts, CARE achieved the best overall performance on all five metrics for report generation (Fig.~\ref{fig:figure4}e; Extended Data Tables~\ref{tab:ed_fig4_tab_rg_cohort_composition} and \ref{tab:ed_fig4_tab_fig4_rg_chorts}).
On the two internal cohorts, CARE achieved GREEN scores of 66.1\% (95\% CI, 64.0--68.2\%) on H1-head and 41.2\% (95\% CI, 39.9--42.5\%) on FLARE25, exceeding the strongest baselines by 24.1 and 5.3~pp, respectively ($P<0.001$ and $P=0.002$; Fig.~\ref{fig:figure4}e; Extended Data Table~\ref{tab:ed_fig4_tab_fig4_rg_chorts}).
This advantage was also reflected in NLP metrics such as BLEU-1, with scores of 62.1\% (95\% CI, 60.5--63.6\%) on H1-head and 46.9\% (95\% CI, 45.8--48.1\%) on FLARE25 ($P=0.046$ and $P=0.006$, respectively; Fig.~\ref{fig:figure4}e; Extended Data Table~\ref{tab:ed_fig4_tab_fig4_rg_chorts}).
Performance remained strong on the external cohort.
On the H13-head cohort, CARE achieved a GREEN score of 39.2\% (95\% CI, 37.3--41.2\%), exceeding the strongest baseline by 0.9~pp ($P=0.045$), together with a BLEU-1 score of 33.7\% (95\% CI, 32.5--34.9\%; $P=0.002$; Fig.~\ref{fig:figure4}e; Extended Data Table~\ref{tab:ed_fig4_tab_fig4_rg_chorts}).
Qualitatively, across head, chest and abdominal CT, CARE generated anatomically structured reports that captured key positive and negative findings, including their location and distribution, in agreement with the reference reports.
For example, CARE correctly described bilateral lower-lobe ground-glass opacities and consolidations and preserved relevant negative assessments of pleural effusion, mediastinal and cardiac abnormalities, destructive osseous lesions and adrenal abnormalities (Fig.~\ref{fig:figure4}f).
Together, these results demonstrate that CARE can produce anatomically organized, clinically accurate reports from CT scans, potentially reducing radiologists' heavy reporting workload while preserving final review.
More broadly, these cross-modal capabilities provide complementary access to CT interpretation, reducing radiologists' interpretation burden and supporting subsequent diagnostic and management decisions.

We additionally examined CARE-assisted report drafting in an exploratory crossover reader study involving four radiologists and 20 CT volumes from FLARE25~\cite{flare25} (Fig.~\ref{fig:figure4}g).
Against the reference reports, CARE assistance increased the overall GREEN score from 28.4\% to 68.5\% and ROUGE-L from 32.6\% to 53.2\% (Extended Data Table~\ref{tab:ed_tab_rct_rg_quality}).
Median drafting time decreased from 224 to 158~s overall, with reductions from 253 to 165~s among junior radiologists, and from 193 to 158~s among senior radiologists (Extended Data Table~\ref{tab:ed_tab_rct_rg_time}).
To assess whether the improvements in reference-based metrics were also reflected in senior radiologists' preferences, we further assessed report preference in a blinded evaluation by three additional senior radiologists (Fig.~\ref{fig:figure4}h).
Overall, CARE-assisted reports were preferred in 67.5\% of assessments (162/240; Fig.~\ref{fig:figure4}i; Extended Data Table~\ref{tab:ed_tab_rct_rg_blind_paired_preference_assessment}).
At the report-pair level, CARE-assisted reports were preferred in 82.5\% of junior-authored pairs and 67.5\% of senior-authored pairs (Fig.~\ref{fig:figure4}i; Extended Data Table~\ref{tab:ed_tab_rct_rg_blind_paired_preference_assessment}).
This preference was consistent across levels of evaluator agreement.
CARE-assisted reports were favored in 31 of 40 pairs when all three evaluators agreed, and in 29 of 40 pairs when only two agreed (Extended Data Table~\ref{tab:ed_tab_rct_rg_blind_paired_preference_consensus}).
Together, these findings provide proof-of-concept evidence that CARE-assisted drafting can improve report quality under radiologists' oversight.

\subsection{Prospective validation}
\label{sec:clinical_validation}

Prospective validation for the clinical utility of CT foundation models remains scarce, as prior studies have largely focused on retrospective evaluation, constraining the translation into routine practice~\cite{ctclip,fvlm,m3d,merlin}.
We conducted a registered prospective observational study involving 3,840 patients across four medical centers: Center-H11 (n=93; May 2026), Center-H10 (n=382; June 2026), Center-H9 (n=176; June 2026) and Center-H1 (n=3,189; April--July 2026; Fig.~\ref{fig:figure5}a).
CARE was evaluated without further fine-tuning, with all model parameters fixed before prospective evaluation.
Across the four centers, CARE achieved macro AUC values of 0.928, 0.943, 0.923 and 0.907 at H11, H10, H9 and H1, respectively (Fig.~\ref{fig:figure5}a).
We further examined the Center-H1 cohort, comprising 3,189 patients across head CT (n=300), chest CT (n=2,194) and abdomen CT (n=695), covering 17 clinically relevant diagnostic tasks (Fig.~\ref{fig:figure5}b; Extended Data Fig.~\ref{fig:ed_prospective_cases}; Extended Data Table~\ref{tab:ed_prospective_patient_characteristics}).
CARE maintained strong discrimination at Center-H1 across all three anatomical regions, with macro AUC values of 0.893 (95\% CI, 0.861--0.922) for head, 0.927 (95\% CI, 0.917--0.936) for chest, and 0.902 (95\% CI, 0.884--0.917) for abdomen CT (Fig.~\ref{fig:figure5}c; Extended Data Tables~\ref{tab:ed_head_ct_disease_level}--\ref{tab:ed_abdomen_ct_disease_level}).
Performance was broadly consistent across individual tasks (Fig.~\ref{fig:figure5}c,d; Extended Data Tables~\ref{tab:ed_head_ct_disease_level}--\ref{tab:ed_abdomen_ct_disease_level}).
Differences in AUC between internal and prospective validation are reported in Extended Data Table~\ref{tab:ed_pros_internal_region_level_auc}.

\MainFigure{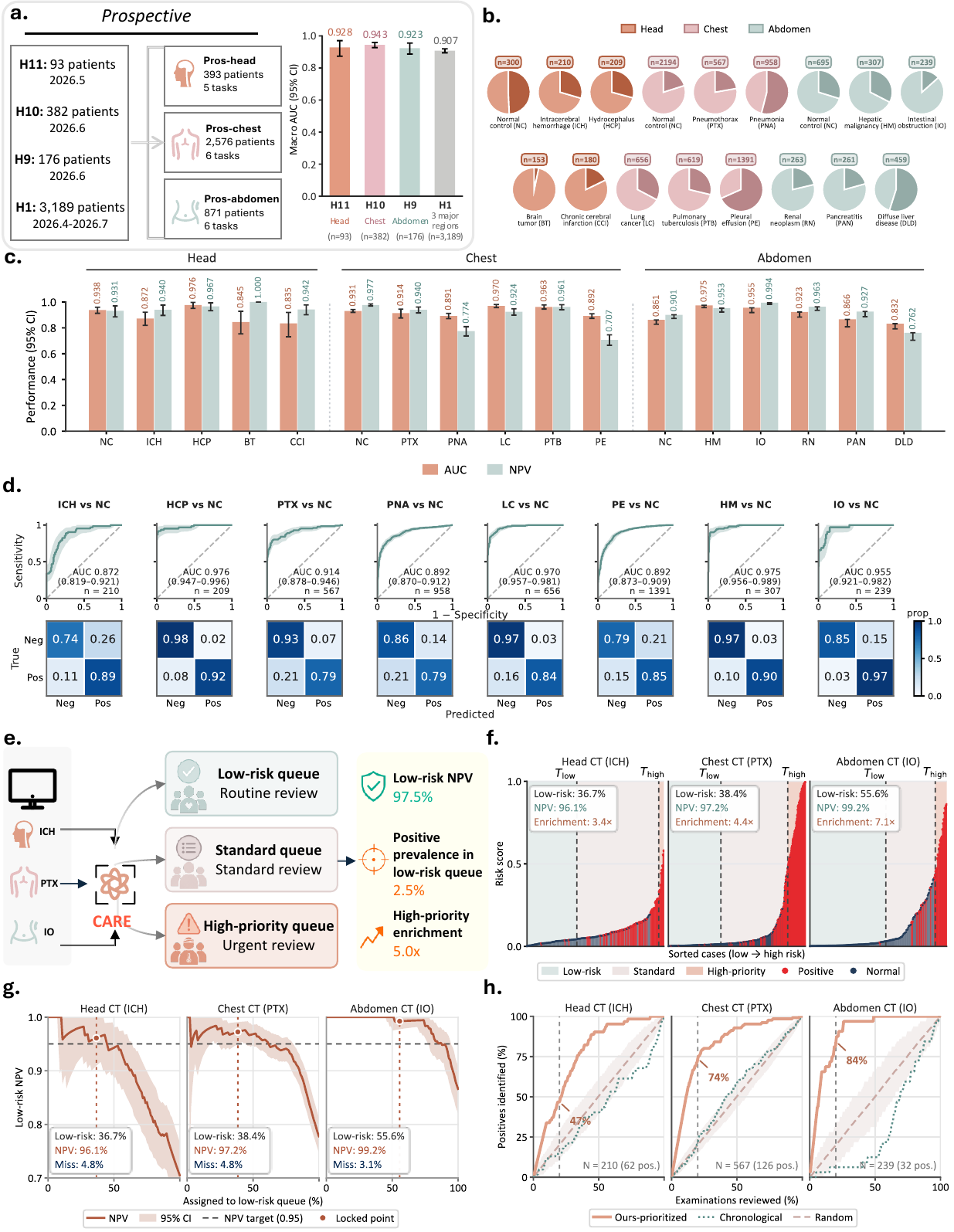}

\begin{figure}[t]
    \MainFigCaptionSetup
    \caption{
        \textbf{Prospective validation with CARE.}
        \textbf{a,} Multicenter prospective validation design and cohort-level performance across four centers.
        \textbf{b,} Diagnostic task composition of the prospective cohort at Center-H1.
        Panels c--h show analyses based exclusively on the Center-H1 cohort.
        \textbf{c,} Task-level AUC and NPV at Center-H1.
        Error bars denote 95\% bootstrap CIs.
        \textbf{d,} ROC curves and confusion matrices for eight diagnostic tasks.
        \textbf{e,}  Three-tier worklist-prioritization workflow for ICH, PTX and IO.
        Two prespecified operating points define the low-risk queue for routine review, the standard queue for cases between the thresholds, and the high-priority queue for urgent review.
        Low-risk NPV and positive prevalence characterize the low-risk queue, whereas enrichment characterizes the high-priority queue.
        \textbf{f,} Worklist-prioritization outcomes across head, chest and abdomen CT.
        Patients are ordered by predicted risk;
        dashed lines mark the locked $T_{\mathrm{low}}$ and $T_{\mathrm{high}}$ thresholds, and shaded regions denote the three review queues.
        \textbf{g,} Low-risk NPV against the proportion of patients assigned to the low-risk queue.
        Shaded bands denote 95\% bootstrap CIs, the horizontal dashed line denotes the prespecified NPV target, and filled points mark the locked operating points.
        \textbf{h,} Cumulative fraction of positive patients identified under CARE-prioritized, chronological and random ordering.
        Vertical dashed lines mark a 20\% review budget.
    }
    \label{fig:figure5}
\end{figure}

\paragraph{CARE supports the workload-aware three-tier worklist prioritization across anatomical regions.}
Routine CT worklists contain patients with different levels of clinical urgency~\cite{sridharan2026aitriage,baruah2026worklist}.
Prompt diagnosis is critical for time-sensitive conditions such as intracranial hemorrhage and pneumothorax~\cite{arbabshirani2018ich,annarumma2019triagecxr}.
Intestinal obstruction also requires timely assessment, particularly when complicated by strangulation or bowel ischemia, which can necessitate urgent intervention~\cite{suzuki2025sbo}.
Lower-acuity patients can instead remain at routine priority, allowing radiologist attention to be directed toward higher-priority cases~\cite{batra2023reprioritization,kim2022braintriage}.
AI-based risk stratification and worklist prioritization have therefore been used to bring patients with urgent or clinically important findings earlier in the reading queue.
However, prior studies predominantly focused on individual findings or anatomically specific workflows, such as intracranial hemorrhage in head CT or acute conditions within a single anatomical region~\cite{arbabshirani2018ich,kim2022braintriage,abdomennet}.
To assess CARE across anatomical regions, we simulated three-tier worklist prioritization in three target-versus-normal subsets of the prospective cohort: intracerebral hemorrhage in head CT ($n=210$), pneumothorax in chest CT ($n=567$), and intestinal obstruction in abdomen CT ($n=239$), comprising 1,016 patients in total (Fig.~\ref{fig:figure5}e; Extended Data Table~\ref{tab:ed_triage_operating_points}).
In this simulated worklist, CARE's predicted probability for each target condition was used as a risk score to rank patients and assign them to three queues based on two prespecified operating points.
High-priority cases were placed first for urgent review, followed by the standard queue for standard review and the low-risk queue for routine review, allowing cases less likely to contain the target condition to be reviewed later.
The operating points were selected in the internal development cohort according to prespecified safety criteria and fixed before prospective evaluation.
The low-risk operating point was chosen to achieve an NPV of at least 95\% while assigning no more than 5\% of target-positive patients to routine review.
The high-priority operating point corresponded to the upper 20\% of development risk scores.
These locked operating points were then applied without recalibration in the prospective cohort, while all cases remained subject to full radiologist review.

\paragraph{CARE brings higher-priority cases earlier in the reading order.}
At the prespecified high-priority threshold, the positive prevalence in the high-priority queue was enriched by a macro-average of 5.0-fold relative to the corresponding prospective cohorts (Fig.~\ref{fig:figure5}e,f; Extended Data Table~\ref{tab:ed_triage_operating_points}).
This enrichment concentrated patients with the target conditions toward the front of the worklist, supporting earlier radiologist review of cases more likely to require timely clinical assessment.
To quantify this effect under a fixed review budget, we examined the first 20\% of the CARE-ranked worklist.
This subset included 149 of 220 patients with target conditions (67.7\%), compared with approximately 38 of 220 (17.3\%) under chronological ordering and approximately 44 (20.0\%) under random ordering (Fig.~\ref{fig:figure5}h; Extended Data Table~\ref{tab:ed_triage_operating_points}).
This corresponded to approximately 111 additional patients with target conditions prioritized compared with chronological ordering, and approximately 105 additional patients compared with random ordering, within the same review budget.
At an annual caseload of 10,000 patients with a comparable case mix, this would translate to approximately 1,093 additional patients with target conditions receiving earlier review.

\paragraph{CARE identifies low-risk cases that can be deprioritized to routine review.}
CARE also assigned a macro-average of 43.6\% of prospective patients to routine review while maintaining a macro NPV of 97.5\% across the regions (Fig.~\ref{fig:figure5}e; Extended Data Table~\ref{tab:ed_triage_operating_points}).
The corresponding macro-average target-positive miss rate was 4.2\% (Extended Data Table~\ref{tab:ed_triage_operating_points}).
This capacity was consistent across head, chest, and abdomen CT, with 36.7\%, 38.4\%, and 55.6\% of patients assigned to routine review, respectively (NPV, 96.1\%, 97.2\%, and 99.2\%; Fig.~\ref{fig:figure5}f,g; Extended Data Table~\ref{tab:ed_triage_operating_points}).
The NPV--queue-size curves showed that high NPV was sustained across a broad range of low-risk proportions in head, chest, and abdomen CT (Fig.~\ref{fig:figure5}g).
Together, CARE identified a substantial low-risk population across head, chest, and abdomen CT under prespecified safety criteria, allowing more cases to remain at routine priority while reserving earlier radiologist attention for higher-priority cases.

Runtime analysis further supported practical integration. On a single NVIDIA GeForce RTX 3090 Ti GPU (24 GB), CARE processed the prospective CT volumes in a median of 6.71 s per volume (head, 5.02 s; chest, 7.79 s; abdomen, 6.68 s; Extended Data Table~\ref{tab:ed_inference_total_runtime}).
Most runtime arose from preprocessing rather than 3D volume encoding or classifier prediction (Extended Data Table~\ref{tab:ed_inference_component_breakdown}).

Together, these results extend CARE's prospective evaluation from diagnostic classification to workload-aware worklist prioritization across multiple anatomical regions.
High-priority cases were brought forward for urgent review, while low-risk cases were assigned to routine review after the standard queue, allowing earlier radiologist attention to be directed toward higher-priority cases.
This approach may help allocate limited radiologist attention more effectively and support more timely assessment while preserving full radiologist review for every patient.

\subsection{Crossover RCT: human--AI interaction evaluation}
\label{sec:reader_studies}

To quantify the effect of AI assistance on radiologist decision-making, we conducted a crossover RCT, a rigorous design for assessing diagnostic interventions~\cite{liu2020consortai,cruzrivera2020spiritai}, with 12~board-certified radiologists (8~junior radiologists with 3 to 5 years of experience and 4~senior radiologists with more than 5 years of experience; see Extended Data Table~\ref{tab:ed_reader_participants} for details).
We evaluated 310~prospective CT cases spanning head ($n = 108$), chest ($n = 102$) and abdomen CT ($n = 100$) from the Third Affiliated Hospital of Southern Medical University (Center-H1; see Extended Data Table~\ref{tab:ed_reader_case_characteristics}; Fig.~\ref{fig:figure6}a; Extended Data Figs.~\ref{fig:ed_rct_cases} and~\ref{fig:ed_reader_study_design}).
Radiologists were randomized to the order in which they received CARE assistance, and case order was randomized within each period.
Each radiologist reviewed the same case sets under CARE-assisted and unassisted conditions, separated by a 4-week washout, generating 7{,}440 total diagnostic observations from 3{,}720 matched case-reader comparisons (Fig.~\ref{fig:figure6}b).
This within-radiologist comparison reduced confounding from case difficulty and differences in radiologist experience.
During the evaluation, CARE served as an AI assistant, providing radiologists with disease-level prediction scores and visual evidence maps through the reader study interface (Extended Data Fig.~\ref{fig:ed_reader_study_interface}), while radiologists retained full responsibility for all final diagnostic decisions~\cite{liu2020consortai,cruzrivera2020spiritai}.

\MainFigure{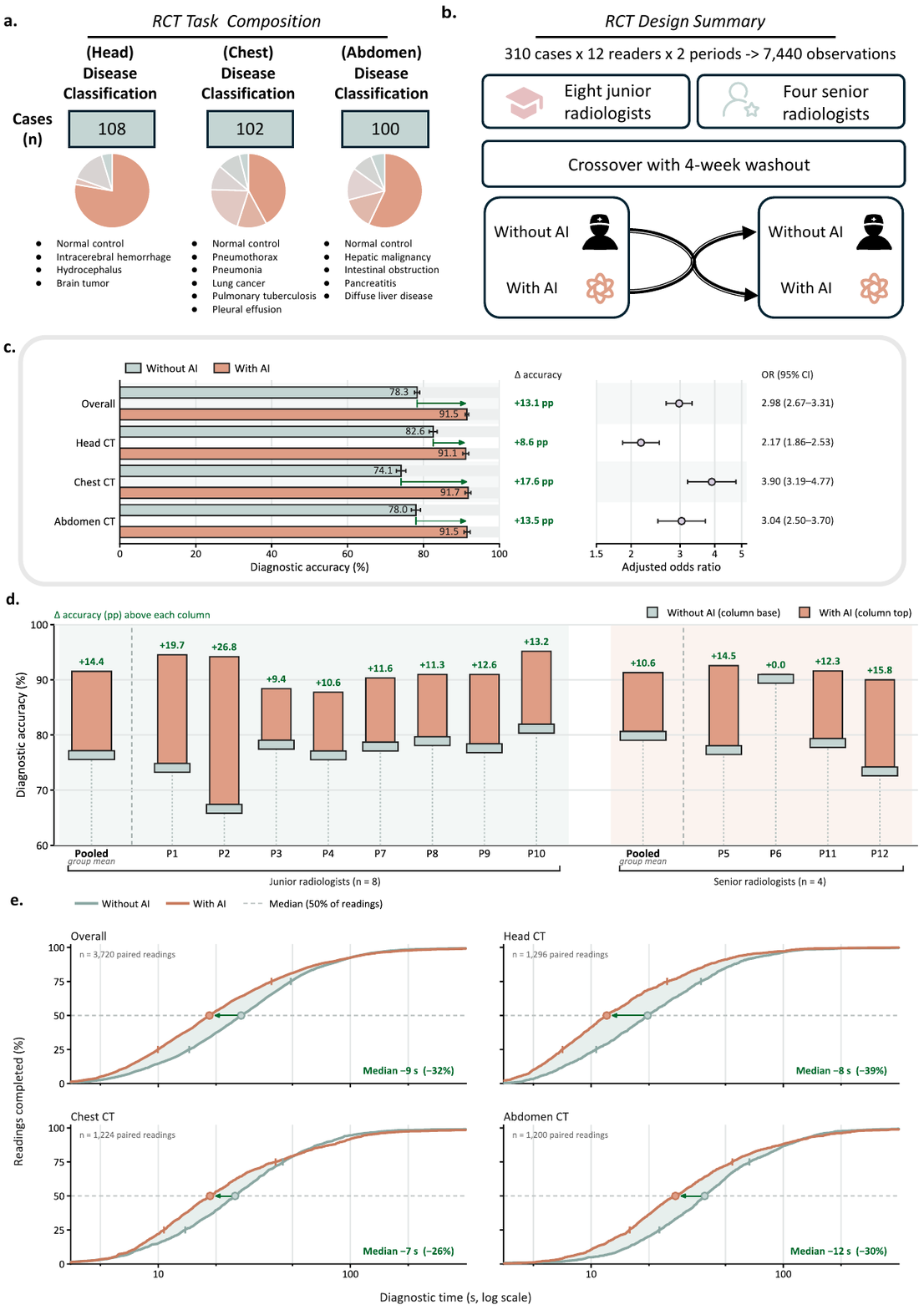}

\begin{figure}[t]
  \MainFigCaptionSetup
\caption{
\textbf{Crossover RCT of CARE-assisted CT interpretation.}
\textbf{a,} RCT task composition.
The diagnostic tasks comprise head CT (108 cases), chest CT (102 cases) and abdomen CT (100 cases), yielding 310 cases in total.
Numbers indicate case counts by anatomical region, pie charts show category composition, and lists identify the disease categories.
\textbf{b,} RCT design. Twelve radiologists (eight junior and four senior) reviewed the
same cases with and without AI assistance in a two-period crossover design
separated by a 4-week washout, yielding 7,440 diagnostic observations.
AI assistance comprised disease-level prediction scores and visual evidence maps.
\textbf{c,} Diagnostic accuracy with and without AI assistance overall and by
anatomical region. Bars show observed accuracy, and green annotations indicate
absolute differences in percentage points.
Forest plots show adjusted odds ratios (ORs) and 95\% CIs from generalized estimating equation (GEE) models~\cite{liang1986gee}.
The overall model adjusted for period, anatomical region and reader experience level, whereas region-specific models adjusted for period and reader experience level.
All models used radiologist--case pair as the clustering unit.
\textbf{d,} Reader-level diagnostic accuracy by experience group and individual
radiologist. Green annotations indicate absolute differences in percentage points.
Dashed lines separate pooled experience-group estimates from individual radiologists.
\textbf{e,} Observation-level diagnostic time distributions with and without AI
assistance overall and by anatomical region. Curves show the empirical cumulative
distribution of diagnostic times on a logarithmic time scale, markers indicate
median diagnostic times, and green annotations show median time changes.
}
\label{fig:figure6}
\end{figure}

\paragraph{CARE assistance improves diagnostic accuracy across anatomical regions and experience levels.}
CARE assistance significantly improved pooled diagnostic accuracy overall and in each anatomical region (91.5\% versus 78.3\%, adjusted odds ratio (OR)~=~2.98, 95\% CI, 2.67--3.31; $P<0.001$; Fig.~\ref{fig:figure6}c; Extended Data Table~\ref{tab:ed_reader_study_primary_accuracy}).
The observed accuracy gain would correspond to roughly 130 additional correct diagnoses for every 1,000 CT interpretations.
Notably, CARE assistance improved overall accuracy for 11 of the 12 participating radiologists, with no decrease in accuracy observed for the other radiologist (Fig.~\ref{fig:figure6}d, Extended Data
Table~\ref{tab:ed_reader_accuracy_change_by_region}).
This pattern indicates benefit across varying expertise levels rather than isolated effects in specific individuals.
Experience-stratified analyses showed that junior radiologists achieved somewhat larger pooled absolute gains than senior radiologists (+14.4 versus +10.6~pp; Fig.~\ref{fig:figure6}d; Extended Data Table~\ref{tab:ed_reader_study_individual_accuracy}), with every reader either improving or maintaining overall accuracy under AI assistance, regardless of experience level.
This consistent benefit across experience levels suggests potential value for training programs and resource-limited settings where subspecialty expertise may be scarce~\cite{yu2024aiassistheterogeneity,topol2019highperformance,rajpurkar2022aihealth}.
The magnitude of CARE benefit varied by anatomical region, with the largest effect observed for diagnostic tasks on chest CT (+17.6~pp; OR~3.90, 95\% CI, 3.19--4.77; $P<0.001$), where baseline radiologist performance was lowest and diagnostic uncertainty highest.
CARE assistance also improved head CT (+8.6~pp; OR~2.17, 95\% CI, 1.86--2.53; $P<0.001$) and abdomen CT
(+13.5~pp; OR~3.04, 95\% CI, 2.50--3.70; $P<0.001$) interpretation, demonstrating consistent benefit across regions (Fig.~\ref{fig:figure6}c; Extended Data Table~\ref{tab:ed_reader_study_primary_accuracy}).

\paragraph{CARE assistance reduces reading time and improves inter-reader agreement.}
Alongside improvement in diagnostic accuracy, AI assistance reduced reading time (Fig.~\ref{fig:figure6}e; Extended Data Table~\ref{tab:ed_reader_study_diagnostic_time}).
Median reading time decreased from 27 to 18~s, corresponding to a 32\% reduction based on unrounded medians.
The adjusted analysis yielded a time ratio of 0.77 (95\% CI, 0.74--0.80; $P<0.001$), corresponding to a 23.3\% reduction and representing time savings that could translate to increased throughput or more time for complex cases in high-volume clinical practice.
Reductions were consistent across all three regions, with median time decreasing on head CT (20 to 12~s), chest CT (25 to 18~s) and abdomen CT (39 to 27~s).
The reductions were statistically significant overall and for head ($P<0.001$) and abdomen CT ($P=0.007$; Extended Data Table~\ref{tab:ed_reader_study_diagnostic_time}).
Overall, CARE assistance improved diagnostic accuracy while reducing diagnostic time.

CARE assistance also improved diagnostic consistency among radiologists (Extended Data Table~\ref{tab:ed_reader_study_inter_rater_agreement}).
Inter-reader agreement, measured by Fleiss'~$\kappa$~\cite{fleiss1971kappa}, increased from 0.427 (95\% CI, 0.399--0.453; moderate agreement) without CARE to 0.621 (95\% CI, 0.589--0.654; substantial agreement) with CARE ($\Delta\kappa = +0.194$, $P<0.001$).
The largest improvement was observed for diagnostic tasks on chest CT, where agreement improved from fair ($\kappa = 0.296$) to moderate ($\kappa = 0.565$; $\Delta\kappa = +0.269$), representing a shift across a full interpretive category and mirroring the largest accuracy gain, which was also observed in this region.
For head and abdomen CT, CARE assistance elevated agreement to $\kappa = 0.662$ and $\kappa = 0.584$, respectively.
This increase in agreement suggests that CARE assistance may reduce inter-reader variability in diagnostic settings where reproducible diagnosis is important.

\paragraph{Diagnostic changes and responses to incorrect AI predictions.}
A critical concern in AI-assisted diagnosis is automation bias, \textit{i.e.,} uncritical acceptance of AI recommendations leading to errors when the model prediction is incorrect~\cite{nagendran2020aiversusclinicians,goddard2012automation,dratsch2023automation,khera2023automation}.
We examined this risk through three complementary analyses.
First, analysis of the 3{,}720~paired crossover observations showed that the predominant pattern was \emph{Correct with AI agreement} (2{,}661 of 3{,}720, 71.5\%), followed by \emph{Incorrect-to-correct} changes (546, 14.7\%; Extended Data Table~\ref{tab:ed_reader_study_ai_impact}).
\emph{Correct-to-incorrect} changes occurred in 57 observations (1.5\%).
Notably, incorrect-to-correct changes were significantly more frequent than correct-to-incorrect changes ($P<0.001$).
Of the \textit{correct-to-incorrect} changes, only 3 observations (0.1\%) were classified as \emph{Incorrect AI followed}.
Second, we examined radiologist behavior when the displayed model prediction was incorrect (Extended Data Table~\ref{tab:ed_reader_study_ai_incorrect_behavior}).
Model predictions were incorrect in 288 of the 3{,}720~AI-assisted observations (7.7\%).
Within this subset, radiologists produced a correct final diagnosis in 255~observations (88.5\%).
The final diagnosis matched the incorrect displayed AI prediction in 11~observations (3.8\%).
A further 22~observations (7.6\%) resulted in an incorrect final diagnosis
that did not match the displayed AI prediction.
Third, model-confidence and case-difficulty subgroup analyses (Extended Data Tables~\ref{tab:ed_reader_study_model_confidence_sensitivity} and~\ref{tab:ed_reader_study_case_difficulty_sensitivity}) showed that AI-associated accuracy gains persisted across confidence strata and were largest in harder cases, indicating that AI benefit was
not confined to easy, high-confidence predictions.
These findings support the overall benefit of AI assistance while identifying incorrect model predictions as an important target for future interface safeguards.

The robustness of these findings was evaluated through multiple sensitivity analyses (Extended Data Table~\ref{tab:ed_reader_study_robustness}).
Testing for carryover effects revealed no significant Condition~$\times$~Period interaction (OR~=~1.06, 95\% CI, 0.76--1.48; $P=0.719$), indicating that AI benefit was consistent across evaluation periods.
To address potential memory effects from reviewing the same cases twice,
we performed a Period~1-only robustness analysis.
This analysis used only the first read of each case, before any radiologist crossed over to the alternate condition.
In Period~1, randomized sequence assignment compared Group~A with AI assistance against Group~B without AI assistance.
The Period~1-only AI effect remained similar to the full crossover estimate (OR~=~2.91, 95\% CI, 2.17--3.90; $P<0.001$), supporting that repeat case exposure did not substantially explain the observed AI-associated accuracy gain.
To address the crossed reader-by-case structure of the design, we re-estimated the primary AI effect with variance clustered jointly by radiologist and by case (two-way cluster-robust).
The OR was unchanged and remained significant (OR~=~2.98, 95\% CI, 2.22--3.97; $P<0.001$).

\subsection{Scaling and pretraining improve generalization}\label{sec:scaling}

Scaling the pretraining corpus increased average performance across volume-level recognition, region-level recognition, pixel-level recognition and vision--language tasks (Extended Data Table~\ref{tab:ed_scaling_data_scale}).
With the pretraining corpus fixed at 47k volumes, ViT-Huge~\cite{vit} achieved slightly higher mean performance than ViT-Base~\cite{vit} across nine tasks (78.2\%; 95\% CI, 76.4--80.1\% vs 77.6\%; 95\% CI, 75.8--79.3\%).
Holding ViT-Huge fixed, scaling pretraining to 676k and 966k volumes increased mean performance to 87.4\% (95\% CI, 85.7--89.0\%) and 90.0\% (95\% CI, 88.7--91.2\%), respectively.
Gains spanned volume-level abnormality classification, region-level anatomy, tumor and lesion classification, and pixel-level anatomy and tumor segmentation.
Vision--language tasks showed the largest gains, with zero-shot cross-modal retrieval increasing from 63.4\% to 94.1\% and from 63.2\% to 89.1\%.
Average performance improved at each pretraining stage (Extended Data Table~\ref{tab:ed_ablation_pretraining_stages}).
Masked volumetric autoencoding increased performance from 68.3\% (95\% CI, 66.4--70.3\%) to 73.5\% (95\% CI, 71.4--75.7\%).
Global volume--report alignment produced the largest single gain, reaching 88.4\% (95\% CI, 86.9--89.9\%) and enabling zero-shot cross-modal retrieval.
Anatomy-guided local alignment with disease-aware hard-negative mining further increased performance to 90.0\% (95\% CI, 88.7--91.2\%), with particularly clear gains in abnormality and lesion classification.

\section{Discussion}

In this study, we developed CARE, a CT vision--language foundation model pretrained using nearly one million CT volumes from the largest multi-anatomical CT dataset to date, spanning multiple anatomical regions (\textit{i.e.,} head, chest, abdomen, spine and joint).
Across 106 retrospective evaluation settings spanning visual and vision--language tasks, CARE demonstrated broad generalization across anatomical regions and tasks.
In a multicenter prospective study of 3,840 patients, CARE maintained strong performance in abnormality classification across head, chest and abdomen CT, while an RCT showed that CARE assistance substantially improved radiologist diagnostic accuracy, efficiency and inter-reader agreement.

Prior CT foundation models have typically been developed or evaluated within more focused anatomical or task settings~\cite{ctclip,m3d,fvlm,merlin}.
CARE was designed to address this broader generalization challenge by progressively integrating volumetric structure with radiological semantics during pretraining.
Pretraining incorporated CT volumes and radiology reports or anatomy-based textual annotations from eight data sources, spanning multiple anatomical regions, a broad spectrum of radiological findings, and diverse acquisition protocols.
The model first learns general 3D structure from CT volumes, then aligns imaging with radiology reports, and finally refines this alignment to capture clinically important anatomical and disease-related information.
This progressive supervision enriches the representation with increasingly specific clinical information, while expanding the pretraining corpus produced substantially larger gains than increasing model capacity alone.
CARE subsequently maintained consistent performance across diverse anatomical regions and task families, including evaluation across 32 external cohorts.
This generalization extended beyond volume-level recognition to region-level recognition, pixel-level recognition, zero-shot cross-modal retrieval, and report generation.
For abnormality classification under full fine-tuning, CARE achieved an AUC above 0.90 in 61 of 103 cohort--task evaluations across external cohorts.
In multicenter pan-cancer detection, CARE maintained discriminative performance at six previously unseen medical centers and rare cancers.

Prospective evaluation provided a more stringent test of CARE by assessing its performance in prospectively enrolled patients without further model adjustment.
The preservation of abnormality classification performance in head, chest and abdomen CT suggests that the model's retrospective performance extended to a prospective clinical population without model retuning.
Beyond diagnostic discrimination, the three-tier worklist prioritization analysis illustrates a potential workflow role for CARE by directing radiologist attention toward patients more likely to contain time-sensitive conditions across multiple anatomical regions.
In the prespecified simulation, CARE assigned a macro-average of 43.6\% of patients to routine priority while maintaining a macro NPV of 97.5\%.
Across regions, 149 of 220 target-positive patients (67.7\%) were identified within the first 20\% of each CARE-ranked worklist.
All patients remained subject to radiologist review, positioning CARE as a prioritization tool rather than a substitute for clinical interpretation.

The RCT further tested whether CARE's performance translated into measurable benefits for radiologists.
CARE assistance increased diagnostic accuracy from 78.3\% to 91.5\%, reduced median reading time from 27 to 18 s, and increased inter-reader agreement from Fleiss' $\kappa$ of 0.427 to 0.621.
Accuracy improved for 11 of 12 radiologists and in each of the three anatomical regions, suggesting that the benefit was not restricted to a small subset of readers or cases.
The interaction analysis provided further insights into how radiologists responded to incorrect AI predictions.
When the displayed prediction was incorrect, radiologists reached the correct final diagnosis in 88.5\% of observations, whereas their final diagnosis matched the incorrect AI prediction in only 3.8\%.
Radiologist performance nevertheless remained associated with model correctness, indicating that model errors can still influence human decision-making.
These findings support an assistive role for CARE while underscoring the importance of independent radiologist judgment.

There are three main limitations in this study.
First, prospective validation was observational, while worklist prioritization was evaluated at a single center in simulation rather than routine clinical practice.
Although CARE was prospectively evaluated on over 3,800 patients without model fine-tuning, prospective interventional studies are needed to assess its impact on clinical workflows and patient outcomes.
Second, the crossover RCT involved 12 radiologists and 310 CT cases at a single center. Despite the randomized design and supporting sensitivity analyses, multicenter reader studies involving radiologists with different training backgrounds and practice settings are needed to assess the generalizability of these benefits.
Lastly, although CARE was evaluated across five anatomical regions and 79 anatomical structures in 106 retrospective evaluation settings, including nearly 29,000 external test CT volumes, these data may not fully capture the spectrum of radiological abnormalities across the whole body or variations in patient populations encountered in routine practice.
Further validation across a wider range of clinical settings is needed to assess CARE's generalizability.
In the future, we plan to expand prospective data collection and multicenter reader studies through our hospital collaborations, while exploring CARE's integration into routine clinical workflows to assess its real-world clinical utility.

\section{Methods} \label{sec:approach}

\subsection{Ethics declarations}
This study was approved by the Human and Artefacts Research Ethics Committee (HAREC) of the Hong Kong University of Science and Technology (approval no. HREP-2025-0627) and by the Clinical Research Ethics Committee of the Third Affiliated Hospital of Southern Medical University.
At the Third Affiliated Hospital of Southern Medical University, the Clinical Research Ethics Committee separately approved the retrospective components (ethics approval no. 2025-ER-084) and the multicenter prospective validation and crossover RCT (ethics approval no. 2025-ER-141).
The study was conducted in accordance with the Declaration of Helsinki.
Written informed consent was obtained from all radiologists participating in the crossover RCT.
The prospective validation study and crossover RCT were registered at ClinicalTrials.gov (registration no. NCT07555002).
The study was reported in accordance with STARD-AI~\cite{sounderajah2025stardai} for the diagnostic-accuracy components, TRIPOD+AI~\cite{collins2024tripodai} for the prediction-model components, and CONSORT-AI~\cite{liu2020consortai} for the crossover RCT.

\subsection{Study data and cohorts}\label{sec:data_sources_partitioning}

\paragraph{Data overview.}
Overall, pretraining and retrospective evaluation involved 1,034,613 CT volumes after removing CT volumes already counted in pretraining from the retrospective source-level total.
The data span head, chest, abdomen, spine and joint CT, encompassing diverse anatomical structures and clinical conditions.
All CT volumes and associated reports from clinical centers were de-identified before analysis.
Per-source volume counts and study use are provided in Extended Data Tables~\ref{tab:ed_pretraining_data_sources} and \ref{tab:ed_retrospective_downstream_source_mapping}, links to the public datasets are provided in Extended Data Table~\ref{tab:ed_data_links}, and the pretraining distribution and anatomical coverage are shown in Fig.~\ref{fig:overview0}a.

\paragraph{Cohort and evaluation definitions.}
Extended Data Table~\ref{tab:ed_pretraining_data_sources} lists sources used for CT vision--language pretraining, and Extended Data Table~\ref{tab:ed_retrospective_downstream_source_mapping} lists sources used for downstream evaluation.
Extended Data Table~\ref{tab:ed_evaluation_scope} summarizes the task-level evaluation scope across retrospective, prospective, and reader-study settings.
In this article, \emph{Data Source} denotes an anonymized institution or public repository.
\emph{Cohort} denotes a prespecified set of patients, examinations, or CT volumes included in a particular study phase or analysis.
\emph{Task} denotes a specific classification, retrieval, or generation objective, and \emph{Evaluation setting} denotes one evaluation of a task on a cohort.
\emph{Internal validation} refers to retrospective evaluation on test partitions from pretraining-source domains or downstream benchmark cohorts.
\emph{External validation} refers to retrospective evaluation on cohorts reserved exclusively for evaluation.
For both internal and external validation, evaluation cases were excluded from pretraining, task adaptation and model selection. Threshold selection followed the task-specific procedures described in Section~\nameref{sec:evaluation_metrics_statistical_analysis}.
\emph{Prospective validation} refers to evaluation on patients enrolled across Centers H1, H9, H10 and H11 after retrospective model development, without model retraining or parameter adjustment.
In Extended Data Table~\ref{tab:ed_retrospective_downstream_source_mapping}, N/A in the \emph{Time Range} column indicates that collection dates were unavailable for that source.

\paragraph{Large-scale pretraining data.}
The pretraining data were large-scale and anatomically diverse across five major body regions,  supporting generalizable representation learning for CT interpretation~(Fig.~\ref{fig:overview0}a).
Stage~1 used all \pretrainCTVolumesTotal{} CT volumes from eight data sources, comprising three medical centers and five public datasets.
The medical centers were Center-H1, Center-H2 and Center-H3, and the public datasets were CT-RATE~\cite{ctclip}, INSPECT~\cite{inspect}, AbdomenAtlas 3.0~\cite{radgpt}, BIMCV-R~\cite{bimcvr} and TotalSegmentator~\cite{totalsegmentator}.
Stage~2 used 674,372 CT volumes paired with 318,965 radiology reports. Stage~3 additionally used 1,228 TotalSegmentator CT volumes paired with anatomy-based textual prompts, giving \pretrainLinkedVolumesTotal{} paired volumes and \pretrainReportsTotal{} reports and textual annotations across Stages~2 and~3.
Each radiology report could involve multiple CT volumes.
Volumes without corresponding reports or textual annotations were used only in Stage~1.
The distribution of CT volumes and radiology reports or anatomy-based textual annotations across sources is shown in Fig.~\ref{fig:overview0}a and Extended Data Table~\ref{tab:ed_pretraining_data_sources}.

\paragraph{Retrospective evaluation cohorts.}
Retrospective downstream evaluation drew on 186,758 CT volumes from 33 data sources, comprising 14 medical centers and 19 public datasets.
These data sources contributed to 58 unique evaluation cohorts, including 26 internal and 32 external cohorts; the external cohorts were drawn from 10 medical centers and five public datasets.
Across these cohorts, we evaluated CARE in 106 settings, comprising 52 internal and 54 external evaluation settings.
Cohort definitions, source mappings, and task-level assignments are provided in Extended Data Tables~\ref{tab:ed_retrospective_downstream_source_mapping} and~\ref{tab:ed_evaluation_scope}.

\paragraph{Prospective study cohorts.}
We conducted a registered prospective observational study to evaluate CARE in 3,840 patients across four centers: Center-H1 (n=3,189, April--July 2026), Center-H9 (n=176, June 2026), Center-H10 (n=382, June 2026) and Center-H11 (n=93, May 2026).
The study was approved by the institutional ethics committee (approval no. 2025-ER-141), covering all four centers, and registered at ClinicalTrials.gov (NCT07555002).
Inclusion criteria were: (1) adult patients ($\geq18$ years), (2) availability of diagnostic-quality head, chest or abdomen CT examinations, and (3) availability of a final clinical diagnosis or imaging follow-up for ground-truth adjudication.
Exclusion criteria were:
(1) failure to meet general eligibility criteria (e.g., age or availability of a reference diagnosis),
(2) diagnoses outside the prespecified diagnostic scope, and
(3) CT series not meeting prespecified eligibility criteria.
Patient flow and exclusion counts at Center-H1 are shown in Extended Data Fig.~\ref{fig:ed_prospective_cases}.
Model predictions were generated automatically, stored separately from the clinical information system, and withheld from both the diagnosing radiologists and those adjudicating the reference standards.
Additional enrollment procedures, blinding methods and ground-truth procedures are described in
Section~\nameref{sec:multicentre_clinical_validation}.

\paragraph{Reader-study cohort.}
To evaluate human--AI interaction, we constructed a diagnostic reader-study subset from the prospective cohort at Center-H1.
It comprised 310 cases, each represented by one CT volume, across diagnostic tasks for head, chest, and abdomen CT.
Twelve board-certified radiologists from Center-H1 participated: 8 junior radiologists and 4 senior radiologists.
Each radiologist reviewed the same case set under both AI-assisted and unassisted conditions.
This yielded 7{,}440 scheduled reader--case--period observations (12 radiologists $\times$ 310 cases $\times$ 2 periods) and 3{,}720 matched case--reader comparisons.
Case composition and trial flow are provided in Extended Data Table~\ref{tab:ed_reader_case_characteristics} and Extended Data Fig.~\ref{fig:ed_rct_cases}.
The randomized crossover design is described in Section~\nameref{sec:crossover_randomized_controlled_trial}.

\subsection{Model development}
\label{sec:model_development}

\paragraph{CT volume and report preprocessing.}
All CT data were processed with a unified MONAI-based pipeline~\cite{monai} before pretraining and downstream evaluation.
DICOM series were converted to NIfTI format.
Volumes were then resampled to $(3,1,1)$\,mm spacing, cropped or padded to the encoder input size, and windowed by anatomical region (head, chest, abdomen, spine, and joint CT), unless a dataset-specific protocol required otherwise.
Quality control excluded series with conversion failures, invalid voxels, insufficient slice counts, or failed orientation and spacing checks.
Radiology reports were standardized to retain findings and impression sections where available.
Chinese reports were translated into English using MedGemma~\cite{medgemma}, with quality control performed by Qwen3~\cite{qwen3}. Both models were deployed through vLLM~\cite{vllm}.
Translation quality was assessed using forward translation, back-translation, and model-based quality scoring, following established translation-validation and automated quality-assessment practices~\cite{bullinger1998iqola,meddeb2024radiologytranslation,kocmi2023gemba}.
Reports with a model-based quality score below $0.8$ were re-translated.
Eligible CT series were associated with examination-level reports using source-specific examination identifiers.

\paragraph{Model architecture.}
CARE uses a three-dimensional Vision Transformer~\cite{vit} as the visual encoder.
The main model adopts ViT-Huge~\cite{vit}, implemented in the OpenCLIP codebase~\cite{openclip}, with an input size of $112 \times 336 \times 336$ voxels.
A three-dimensional patch-embedding convolution with kernel size and stride $7 \times 21 \times 21$ partitions each volume into a $16 \times 16 \times 16$ grid, yielding 4,096 patch tokens and one class token.
The encoder comprises 32 transformer blocks with an embedding width of 1,280, 16 attention heads, an MLP hidden dimension of 5,120, and a projection dimension of 1,024.
The class token serves as the global volume representation, while patch tokens retain spatial information for fine-grained and dense downstream tasks.
Patch dropout with a ratio of 0.8 was used during vision--language pretraining (random in Stage~2 and anatomy-guided in Stage~3)~\cite{patchdropout}, and stochastic depth was set to 0.2~\cite{stochasticdepth}.
For the model-size ablation, a ViT-Base~\cite{vit} variant was used.
It employs a patch size of $8 \times 24 \times 24$, yielding 2,744 patch tokens.
The encoder has an embedding width of 768, 12 transformer blocks, 12 attention heads, and a projection dimension of 512.
The text encoder was initialized from a biomedical--clinical BERT encoder with additional radiology-specific pretraining~\cite{cxrbert}.
The text encoder remained trainable throughout vision--language pretraining, allowing its representations to adapt jointly with the visual encoder to the CT--report corpus.
The same text encoder processed long reports, short reports, and anatomy- or disease-specific prompts (Extended Data Fig.~\ref{fig:ed_pretraining_examples}).
Visual and text class-token embeddings were mapped into a shared embedding space using modality-specific projection heads.

\paragraph{Three-stage CT vision--language pretraining.}
Robust and generalized CT representations require encoding three-dimensional anatomy, aligning imaging features with clinical language, and resolving fine-grained anatomical and disease-related distinctions.
CARE was therefore trained through a progressive three-stage curriculum, with each stage initialized from the preceding checkpoint (Fig.~\ref{fig:overview0}b; Extended Data Algorithm~\ref{algs:ed_pretrain}).

\textbf{Stage 1: Masked volumetric autoencoding.}
The visual encoder was first trained as a masked autoencoder~\cite{mae,mim,glmae} on 965,974 volumes, including those without paired reports, to establish volumetric structural representations.
A random 60\% of the $7 \times 21 \times 21$-voxel patch tokens were masked, and a lightweight decoder reconstructed the masked patches by minimizing the mean squared error over masked positions~\cite{mae,mim,glmae}:
\[
  \mathcal{L}_{\mathrm{MAE}}
  = \frac{1}{|\Omega|}\sum_{i \in \Omega}
    \bigl\| \hat{\mathbf{p}}_i - \mathbf{p}_i \bigr\|_2^2,
\]
where $\Omega$ is the masked index set and $\mathbf{p}_i$ and $\hat{\mathbf{p}}_i$ denote the normalized target and reconstructed patches, respectively.

\textbf{Stage 2: Global volume--report alignment.}
The visual and text encoders were then jointly trained on 674,372 CT volumes paired with 318,965 radiology reports.
For each report, a \emph{long} report preserved the full report and its global clinical context, while a rule-based \emph{short} report retained clinically relevant sentences to provide focused supervision on imaging findings~\cite{ko2025clipclinic}.
As in FLIP, 80\% of the patch tokens were randomly dropped before visual encoding (patch dropout)~\cite{flip}.
The encoders were optimized with a bidirectional InfoNCE objective~\cite{contrastive_prediction}.
For a batch of $B$ pairs with $L_2$-normalized visual and text embeddings $\mathbf{U}=\{\mathbf{u}_i\}_{i=1}^{B}$ and $\mathbf{W}=\{\mathbf{w}_i\}_{i=1}^{B}$, let $z_{ij}=\mathbf{u}_i^{\top}\mathbf{w}_j/\tau$.
The loss is defined as
\[
  \mathrm{InfoNCE}(\mathbf{U},\mathbf{W})
  = -\tfrac{1}{2B}\sum_{i=1}^{B}
  \left[
    \log \frac{\exp(z_{ii})}{\sum_{j=1}^{B}\exp(z_{ij})}
    +
    \log \frac{\exp(z_{ii})}{\sum_{j=1}^{B}\exp(z_{ji})}
  \right],
\]
where $\tau$ is a learnable temperature and unmatched samples within the batch serve as negatives.
The global objective was applied to both long- and short-report representations:
\[
  \mathcal{L}_{\mathrm{global}}
  =
  \mathrm{InfoNCE}\bigl(\mathbf{E}_{V}, \mathbf{E}_{T}^{\mathrm{long}}\bigr)
  +
  \mathrm{InfoNCE}\bigl(\mathbf{E}_{V}, \mathbf{E}_{T}^{\mathrm{short}}\bigr),
\]
where $\mathbf{E}_{V}$ denotes the batch of volume embeddings and $\mathbf{E}_{T}^{\mathrm{long}}$ and $\mathbf{E}_{T}^{\mathrm{short}}$ denote the corresponding long- and short-report embeddings.

\textbf{Stage 3: Fine-grained anatomy- and disease-aware alignment.}
Stage~3 used the report-paired data from Stage~2 together with 1,228 TotalSegmentator CT volumes paired with anatomy-based textual prompts to refine anatomical and disease-related distinctions.
First, anatomy-guided token selection replaced the random patch dropout used in Stage~2 (Extended Data Algorithm~\ref{algs:ed_anatomy_masking}).
Using TotalSegmentator~\cite{totalsegmentator} region masks, each of the $N$ patch tokens ($N=4{,}096$ for ViT-Huge), indexed by $n$, was assigned a keep score
\[
  s_n = \epsilon_n + \beta m_n,
\]
where $\epsilon_n \sim \mathcal{N}(0,1)$, $m_n \in \{0,1\}$ indicates overlap with the union of a few organs randomly sampled from the segmented structures at each iteration, and $\beta=3$ controls the preference for tokens overlapping this region.
The visible set retained the top-scoring $K = \lfloor N(1-p)\rfloor$ tokens under masking ratio $p=0.8$ (the same ratio as the Stage~2 patch dropout), increasing the retention of region-relevant features.
The resulting region-focused volume embedding $\mathbf{F}_{i}$ for paired sample $i$ was used by all Stage~3 objectives; for TotalSegmentator volumes, it was aligned with the anatomy prompt listing the sampled organs (\textit{e.g.,} ``The CT scan contains the liver.'') using the same bidirectional contrastive objective as Stage~2:
\[
  \mathcal{L}_{\mathrm{region}}
  =
  \mathrm{InfoNCE}\bigl(\mathbf{F}^{\mathrm{anat}},\mathbf{E}_{T}^{\mathrm{anat}}\bigr),
\]
where $\mathbf{F}^{\mathrm{anat}}$ and $\mathbf{E}_{T}^{\mathrm{anat}}$ denote the region-focused volume embeddings and anatomy-prompt embeddings of the TotalSegmentator volumes in the batch.
Second, disease-aware hard negatives (Extended Data Algorithm~\ref{algs:ed_hard_negative}) were introduced to sharpen clinically decisive distinctions.
For each paired text of sample $i$, a set $\mathcal{N}_{i}^{-}$ of rule-based edits was generated, each altering a single clinically relevant attribute, such as presence (``observed'' $\to$ ``not observed''), laterality (``left'' $\leftrightarrow$ ``right''), or anatomical location. These negatives were lexically similar to the positive text but clinically contradictory.
Their embeddings were added as per-anchor negatives to the contrastive denominator.
For a batch of $B$ pairs, the disease-level loss, computed only along the volume-to-text direction, is
\[
  \mathcal{L}_{\mathrm{disease}}
  =
  -\frac{1}{B}\sum_{i=1}^{B}
  \log
  \frac{\exp\!\bigl(c_{ii}/\tau\bigr)}
       {\displaystyle
        \sum_{j=1}^{B}\exp\!\bigl(c_{ij}/\tau\bigr)
        +
        \sum_{\mathbf{e}^{-} \in \mathcal{E}_{i}^{-}}
        \exp\!\bigl(\mathbf{F}_{i}^{\top}\mathbf{e}^{-}/\tau\bigr)},
\]
where $c_{ij}=\mathbf{F}_{i}^{\top}\mathbf{E}_{T,j}$ is the cosine similarity between the region-focused volume embedding of paired sample $i$ and the text embedding of paired sample $j$, both $L_2$-normalized, $\mathcal{E}_{i}^{-}$ is the set of $L_2$-normalized text embeddings of the hard negatives in $\mathcal{N}_{i}^{-}$, and $\tau$ is the learnable temperature; the loss is computed separately for each paired text type (long and short reports, or anatomy prompts) over the samples carrying that type, and summed.
Penalizing these near-duplicate negatives encourages the model to separate texts that differ only in diagnostically important attributes.
Stage~3 retained the global alignment objective from Stage~2, computed on the anatomy-guided visible tokens of report-paired volumes (i.e., with $\mathbf{E}_{V}$ replaced by $\mathbf{F}$), and incorporated the region- and disease-aware objectives:
\[
  \mathcal{L}_{\mathrm{stage3}}
  =
  \mathcal{L}_{\mathrm{global}}
  +
  \mathcal{L}_{\mathrm{region}}
  +
  \mathcal{L}_{\mathrm{disease}}.
\]

\paragraph{Pretraining implementation.}
All three stages used the same optimization framework but differed in training schedules and parallel configurations.
We used AdamW~\cite{adamw} ($\beta_1 = 0.9$, $\beta_2 = 0.95$, $\epsilon = 10^{-8}$, weight decay $0.05$) with a base learning rate of $1 \times 10^{-4}$, linearly scaled by effective batch size~\cite{goyal2017largebatch}, followed by linear warm-up and cosine decay~\cite{sgdr}.
Pretraining used DeepSpeed ZeRO-2~\cite{deepspeed} with FP16 mixed precision on NVIDIA H800 80\,GB GPUs.
Stage~1 was trained for up to 20 epochs on three GPUs, with a per-GPU batch size of 60 and four gradient-accumulation steps, yielding an effective batch size of 720.
Stage~2 was trained for up to 10 epochs on four GPUs, with a per-GPU batch size of 16 and eight gradient-accumulation steps, yielding an effective batch size of 512.
Stage~3 was trained for up to 10 epochs on three GPUs, with a per-GPU batch size of 50 and six gradient-accumulation steps, yielding an effective batch size of 900.
Each stage used early stopping based on held-out pretraining validation loss. Training required approximately 504, 672, and 504 GPU-hours for Stages~1, 2, and~3, respectively.

\paragraph{Downstream adaptation.}
After pretraining, CARE was adapted to downstream tasks spanning volume-, region-, and pixel-level recognition, as well as zero-shot cross-modal retrieval and report generation.
For volume-level recognition, we evaluated abnormality classification under two supervised adaptation settings: full fine-tuning and linear probing.
Under full fine-tuning, the pretrained visual encoder and a task-specific classification head were jointly optimized for each classification task.
Under linear probing, the pretrained visual encoder was frozen and only a lightweight classification head was optimized, providing a direct assessment of the linear separability and transferability of the pretrained representations.
For region-level recognition, region-level sub-volumes were encoded with the pretrained visual encoder and classified using lightweight prediction heads.
For pixel-level recognition, a UNETR-style~\cite{unetr} decoder was connected to skip features from selected layers of the 32-block visual encoder, with the visual encoder adapted via LoRA~\cite{hu2022lora}.
For zero-shot cross-modal retrieval, we used the frozen visual and text encoders without task-specific fine-tuning.
For report generation, frozen visual class-token and patch-token features were provided as cross-attention context to a Qwen3-VL decoder~\cite{qwen3vl}, and only the multimodal adapter and decoder were updated.

\subsection{Downstream Tasks}
\label{sec:downstream_eval}

CT plays a central role in clinical decision-making, informing diagnosis and treatment planning across a broad spectrum of clinical conditions~\cite{radfm,lctfound}.
A CT foundation model intended for clinical practice should therefore learn robust and generalizable representations across these diverse clinically important settings~\cite{paschali2025foundationradiology,moor2023gmai}.
To rigorously evaluate CARE, we organized the retrospective downstream evaluation into volume-level recognition, region-level recognition, pixel-level recognition, and vision--language tasks.
These tasks included broad abnormality classification, lesion classification, tumor staging and invasion subtyping, segmentation, zero-shot cross-modal retrieval, and report generation, spanning head, chest, abdomen, spine, and joint CT.
All tasks used volumetric CT as input and were evaluated on task-specific cohorts, with reference labels derived from clinical radiology reports, expert annotations, pathology, laboratory results, or imaging and clinical follow-up where applicable.
Because cohorts were constructed separately for each diagnostic objective, a CT volume could contribute to more than one task when the corresponding reference label was available.
Detailed cohort composition and data partitions are reported in Extended Data Tables~\ref{tab:ed_fig2_tab_disease_cohort_composition}, \ref{tab:ed_fig2_LN_cohort_composition}, \ref{tab:ed_fig3_tab_roi_cohort_composition}, \ref{tab:ed_fig4_tab_retr_cohort_composition}, and \ref{tab:ed_fig4_tab_rg_cohort_composition}.

\paragraph{Volume-level recognition.}
At the volume level, we evaluated abnormality classification under two complementary supervised adaptation settings: full fine-tuning and linear probing.
Full fine-tuning assessed task-specific diagnostic performance when the pretrained visual encoder was jointly optimized with a classification head, whereas linear probing assessed the transferability of the pretrained representation with the visual encoder held fixed.

\textbf{Abnormality classification under full fine-tuning.}
Abnormality classification under full fine-tuning focused on a smaller set of clinically relevant diagnoses encountered in routine practice.
Accurate abnormality-specific predictions could therefore help direct patients toward appropriate abnormality-specific pathways, ranging from neurological and anti-infective management to oncological evaluation and surgical assessment~\cite{titano2018cranialct,abdomennet}.
These diagnostic needs vary across anatomical regions.
In head CT, evaluated abnormalities included neurological conditions such as intracerebral hemorrhage and hydrocephalus.
In chest CT, they included infectious and oncological abnormalities such as pulmonary tuberculosis and lung cancer.
In abdomen CT, they included acute, inflammatory, obstructive, and oncological abnormalities such as pancreatitis, appendicitis, intestinal obstruction, and hepatic malignancy.
Accurate diagnosis can guide subsequent management, including neurological treatment, anti-infective therapy, oncological evaluation, or surgical referral.
Recent work on abdomen CT has shown that AI can identify multiple clinically important abdominal abnormalities and improve radiologist diagnostic performance, potentially supporting more accurate and efficient assessment in urgent-care situations~\cite{abdomennet}.
We rigorously evaluated CARE across 19 abnormality classification tasks in head, chest and abdomen CT.
The 19 diagnostic tasks comprised 16 abnormality classification tasks and one normal-control task for each anatomical region, with the cohort composition and complete task list provided in Extended Data Tables~\ref{tab:ed_fig2_tab_disease_cohort_composition} and \ref{tab:ed_fig2_finetune_disease}, respectively.
Each target abnormality was independently classified as present or absent.
Reference standards were based on final clinical radiology reports and senior-radiologist review, supplemented where available by pathology, laboratory results, or imaging follow-up.
Annotations were multilabel and therefore not mutually exclusive.
The primary discrimination metric was AUC.

\textbf{Abnormality classification under linear probing.}
Linear probing was used to evaluate a broader range of abnormalities, including incidental findings and structural, degenerative, and traumatic abnormalities across anatomical regions, with minimal task-specific adaptation.
We performed linear probing across multiple abnormalities spanning head, chest, abdomen, spine, and joint CT.
We therefore evaluated abnormality classification across head, chest, abdomen, spine, and joint CT, comprising 81 report-derived abnormalities reviewed and confirmed by radiologists (Extended Data Table~\ref{tab:ed_fig2_LN_cohort_composition}).
The primary evaluation metric was AUC.

\paragraph{Region-level recognition.}
A more specific assessment may be required to determine the involved anatomical structure, characterize a lesion, or establish clinically relevant tumor stage or invasion pattern.
These distinctions go beyond abnormality classification and can directly affect treatment selection and preoperative planning, particularly in oncological imaging~\cite{herts2018renalmass,zheng2026gastrictstage}.
For example, identifying and characterizing renal tumors can guide subsequent clinical evaluation, and assessing local stage and invasion informs surgical extent and strategy~\cite{herts2018renalmass}.
Similarly, accurate AI-driven CT-based tumor staging provides non-invasive information to guide treatment decisions~\cite{zheng2026gastrictstage}.
To rigorously evaluate CARE, we grouped the region-level recognition tasks into three clinical categories: anatomical structure classification, lesion classification, and tumor staging and invasion subtyping.
The evaluation spanned head, chest, abdomen, spine, and joint CT.
Representative settings included intracranial hemorrhage subtyping, pulmonary lesion classification, anatomical structure recognition, tumor detection, and renal tumor staging and renal cell carcinoma (RCC) invasion-pattern classification across head, chest, abdomen, spine, and joint CT (Extended Data Table~\ref{tab:ed_fig3_tab_roi_cohort_composition}).
Region-level sub-volumes were extracted using benchmark-provided masks where available or anatomical masks generated by TotalSegmentator~\cite{totalsegmentator} when needed; for tumor-centered cohorts with lesion masks, the tumor masks were dilated to define the input ROI.
The primary metric was macro-averaged AUC, with accuracy, sensitivity and specificity evaluated as secondary metrics.

A pan-cancer detection task spanning head, chest, and abdomen CT was established to further assess cancer recognition across institutions and cancer types~\cite{glancefocus}.
Routine and screening CT examinations may reveal previously unsuspected malignancies, and overlooked cancers can delay diagnosis and subsequent staging.
Previous studies have shown that AI can detect cancers missed during routine interpretation, creating an opportunity for earlier diagnosis~\cite{ardila2019lungct,grape}.
A robust representation capable of recognizing cancers across anatomical regions could further help reduce overlooked malignancies and trigger earlier diagnostic work-up and staging.
The classifier was developed using the H1 training and validation cohorts and subsequently evaluated on the held-out H1 test cohort and independent cohorts from six unseen medical centers.
For each anatomical region, anatomical masks derived from TotalSegmentator~\cite{totalsegmentator} were used to remove background outside the relevant organ regions while retaining multiple organs and surrounding anatomy.
No cancer mask or lesion-specific location was provided.
Rare cancers were defined according to the National Cancer Institute as cancers with an annual incidence of fewer than 15 cases per 100,000 people~\cite{nci_rare_cancer}.
Reference standards were based on final clinical radiology reports and senior-radiologist review, supplemented where available by pathology, laboratory results, or imaging follow-up.
To evaluate cancer sensitivity at a fixed high-specificity operating point, thresholds were selected on the H1 validation cohort to achieve 90\% specificity and were fixed before evaluation on the positive-only H12 cohorts.
A cancer-positive CT volume was considered missed when its predicted score fell below the corresponding fixed threshold.
Missed-cancer performance was reported as the number and proportion of missed cancer-positive volumes in each cohort.

\paragraph{Pixel-level segmentation.}
Classification identifies what is present, whereas many clinical applications also require accurate delineation of its spatial extent.
Segmentation is therefore essential for quantitative assessment of anatomical structures and lesions, and is widely used to support treatment planning and other image-guided interventions~\cite{medsam}.
AI-driven segmentation could reduce the burden of manual delineation while providing reproducible measurements of anatomical involvement, lesion or tumor burden, and disease extent~\cite{voco-v2,glmae,nnunet}.
Segmentation tasks covered cardiac anatomy, abdominal organs, renal anatomy and tumors, COVID-19 lung lesions, and pelvic fractures (Extended Data Table~\ref{tab:seg_datasets}).
For public datasets, reference masks followed the original benchmark annotations.
For private datasets, reference masks were firstly generated using TotalSegmentator and confirmed by the radiologist.
The primary evaluation metric was DSC.

\paragraph{Vision--language tasks.}
Clinical use of CT also depends on efficient access to prior imaging information and accurate documentation of imaging results.
We therefore evaluated whether the representations learned from paired CT volumes and reports could support two practical uses: zero-shot cross-modal retrieval and report generation~\cite{ctclip,braingpt}.

\textbf{Zero-shot cross-modal retrieval.}
Radiologists frequently need to search for prior or comparable examinations when reviewing difficult or unfamiliar cases~\cite{bimcvr}.
Zero-shot cross-modal retrieval provides a mechanism for retrieving CT examinations from text descriptions or retrieving associated reports from CT volumes.
Previous 3D CT foundation models have demonstrated case retrieval as a
potential application of pretrained image--text representations
~\cite{ctclip,merlin}.
Reliable retrieval could therefore reduce manual search burden and facilitate comparison with relevant prior or similar cases during interpretation.
We evaluated zero-shot cross-modal retrieval spanning head, chest, abdomen, spine, and joint CT  (Extended Data Table~\ref{tab:ed_fig4_tab_retr_cohort_composition}).
No task-specific fine-tuning was performed, and each CT volume and its paired radiology report constituted a matched volume--report pair.
For patients with multiple volumes, these volumes were aggregated before cross-modal similarity computation.
Retrieval was evaluated in both volume-to-report and report-to-volume directions, with performance quantified using Recall@$K$.

\textbf{Report generation.}
Radiology reporting is a central and time-consuming component of CT interpretation.
A complete report must summarize multiple abnormalities, their anatomical location and distribution, and relevant negative findings, rather than a single diagnostic label.
Prior work has demonstrated the feasibility of automated report generation from CT~\cite{braingpt,hamamci2024ct2rep}.
Reliable report drafting could reduce reporting burden by providing an editable first draft while preserving radiologist review and final diagnostic authority.
We evaluated CARE on report generation across three cohorts spanning head, chest, and abdomen CT, including two internal cohorts and one external cohort (Extended Data Table~\ref{tab:ed_fig4_tab_rg_cohort_composition}).
The corresponding clinical radiology report served as the reference text for each CT examination.
The primary evaluation metrics were BLEU-1 and BLEU-4~\cite{bleu}, ROUGE-L~\cite{rouge}, METEOR~\cite{meteor}, and GREEN~\cite{green}.

\textbf{Exploratory CARE-assisted report drafting.}
We conducted a two-period crossover reader study on 20 CT examinations from FLARE25~\cite{flare25}, in which four radiologists (two junior and two senior) drafted reports under conventional and CARE-assisted conditions separated by a 2-week washout.
Report quality was assessed using GREEN~\cite{green}, ROUGE-L~\cite{rouge}, METEOR~\cite{meteor}, BLEU-1 and BLEU-4~\cite{bleu}, and drafting time was recorded for each report.
Three additional senior radiologists, each with more than 10 years of experience and blinded to drafting condition, independently evaluated 80 matched report pairs, with pair-level preference determined by majority vote.

\subsection{Prospective validation}
\label{sec:multicentre_clinical_validation}

\paragraph{Prospective evaluation workflow.}
The registered prospective observational study included 3,840 patients across four medical centers: Center-H11 (n=93, May 2026), Center-H10 (n=382, June 2026), Center-H9 (n=176, June 2026) and Center-H1 (n=3,189, April--July 2026).
Prospective evaluation was independent of routine clinical interpretation, and model predictions did not influence clinical decision-making.
Predictions were generated automatically and withheld from diagnosing radiologists and reference-standard adjudicators until the corresponding reference labels had been finalized.
The inference pipeline was finalized before prospective evaluation and applied unchanged across all four centers. Prespecified worklist operating points were applied exclusively at Center-H1.

\paragraph{Reference standard establishment.}

Reference-standard labels were established through routine clinical workflows according to institutional standards.
Attending radiologists rendered the initial diagnosis based on CT findings together with available clinical history and, where applicable, pathological results.
Diagnostically challenging or ambiguous cases were independently reviewed by two senior radiologists, each with more than 10 years of subspecialty experience.
If the initial diagnoses differed, a third senior radiologist adjudicated the case, and the final reference label was determined by consensus based on all available clinical information.

\paragraph{Diagnostic tasks.}
The prospective evaluation comprised 17 diagnostic tasks across head, chest, and abdomen CT.
Head CT tasks included normal control, intracerebral hemorrhage, hydrocephalus, brain tumor, and chronic cerebral infarction.
Chest CT tasks included normal control, pneumothorax, pneumonia, lung cancer, pulmonary tuberculosis, and pleural effusion.
Abdomen CT tasks included normal control, hepatic malignancy, intestinal obstruction, renal neoplasm, pancreatitis, and diffuse liver disease.
Task-specific class distributions at Center-H1 are provided in Extended Data Table~\ref{tab:ed_prospective_patient_characteristics}.

\paragraph{Worklist prioritization simulation.}

To assess the potential of CARE to support CT worklist prioritization, we performed a prespecified three-tier simulation at Center-H1 using operating thresholds derived exclusively from internal development data.
The prioritization targets were intracerebral hemorrhage for head CT, pneumothorax for chest CT, and intestinal obstruction for abdomen CT.
For each anatomical region, patients were assigned to low-risk routine-review, standard-review, or high-priority categories based on the corresponding locked thresholds.
We quantified the proportion of patients in each tier, the NPV and positive-case prevalence within the low-risk group, and the enrichment of positive patients in the high-priority group.
To evaluate earlier identification of positive cases, patients were ranked by predicted risk, and we measured the proportion of positive patients captured within the first 20\% of the worklist.
Chronological ordering was evaluated using acquisition timestamps.
Random-ordering results represent the mean of 300 permutations.
This analysis was performed as a workflow simulation and did not affect clinical interpretation, reporting, or patient management.

\paragraph{Model inference and runtime.}

Runtime was additionally evaluated in a subset of prospective CT volumes from Center-H1.
Runtime was then measured from NIfTI loading to final model prediction on one NVIDIA GeForce RTX 3090 Ti GPU, excluding image acquisition, PACS transfer, and DICOM-to-NIfTI conversion.
Detailed runtime measurements are provided in Extended Data Tables~\ref{tab:ed_inference_total_runtime} and \ref{tab:ed_inference_component_breakdown}.

\subsection{Crossover RCT}
\label{sec:crossover_randomized_controlled_trial}

\paragraph{Study design and rationale}
This crossover RCT (ClinicalTrials.gov ID: NCT07555002) evaluated whether CARE assistance improves radiologist diagnostic performance in CT interpretation.
Each radiologist interpreted cases with and without AI assistance.
This within-subject design controlled for individual expertise and case difficulty, informed by prior evaluations of AI and radiologist performance~\cite{rajpurkar2018chexnext,bien2018mrnet,rodriguezruiz2019standalone,mckinney2020international,lang2023masai}.
This allowed each radiologist to serve as their own control and improved statistical efficiency.
Case selection and the randomized crossover design are detailed in Extended Data Figs.~\ref{fig:ed_rct_cases} and~\ref{fig:ed_reader_study_design}, respectively.

\paragraph{Participating radiologists}
Twelve board-certified radiologists from Center-H1 participated in the reader study.
Among these, four were senior radiologists with more than 5 years of CT interpretation experience, and eight were junior radiologists with 3--5 years of experience.
All radiologists provided informed consent.
They were blinded to the study hypotheses and to the sequence assignments of other participants.

\paragraph{Case selection and task definitions}
The diagnostic evaluation spanned head, chest and abdomen CT.
The head CT ($n=108$) comprised normal control, intracerebral hemorrhage, hydrocephalus, and brain tumor.
The chest CT ($n=102$) comprised normal control, pneumothorax, pneumonia, lung cancer, pulmonary tuberculosis and pleural effusion.
The abdomen CT ($n=100$) comprised normal control, hepatic malignancy, intestinal obstruction, pancreatitis, and diffuse liver disease.
In total, 310 unique cases from 310 patients were included, each represented by a single CT volume.
Diagnostic correctness was defined at the case level, and comparisons between AI-assisted and unaided reading were based on matched radiologist--case pairs.
Radiologists reviewed the complete CT volume by scrolling through all axial slices before rendering a single case-level diagnosis.
Cases with more than one prespecified target diagnosis were excluded from the RCT.
Each case was assigned one mutually exclusive reference diagnosis from the prespecified disease categories for the corresponding anatomical region.
Radiologists selected one diagnostic category per case, and a diagnosis was considered correct only if it matched the reference diagnosis.
Detailed case composition is provided in Extended Data Table~\ref{tab:ed_reader_case_characteristics}, and the case-selection flow is shown in Extended Data Fig.~\ref{fig:ed_rct_cases}.

\paragraph{Reference standard}
The reference standard was a case-level diagnosis established by consensus
review by senior radiologists, supplemented where applicable by pathologic
confirmation, laboratory results, or imaging follow-up.
Cases not meeting the prespecified reference-standard criteria were excluded.

\paragraph{Sequence allocation}
Sequence allocation was stratified by radiologist experience level using computer-generated random assignment.
Radiologists were assigned to Group A (P1--P6), which completed AI-assisted reading in Period 1 followed by unassisted reading in Period 2, or to Group B (P7--P12), with the reverse sequence.
Each group included two senior and four junior radiologists.

\paragraph{Washout and case-order randomization}
A mandatory 4-week washout period separated Period 1 and Period 2 to minimize recall and carryover effects.
During this period, radiologists were instructed not to review study cases or discuss study content with other participants.
Each radiologist reviewed the same case set in both periods.
The presentation order was independently randomized within each period to minimize order effects.

\paragraph{Reading conditions and AI assistance}

Radiologists interpreted the same CT examinations under two conditions: unassisted and AI-assisted.
In the unassisted condition, they reviewed the examinations without computational support.
In the AI-assisted condition, they reviewed the same examinations with \modelname{}'s task-specific diagnostic prediction scores and visual evidence maps displayed as decision-support information.
In both conditions, radiologists had access to standard image-viewing tools, including scrolling, zooming, panning, and window-level adjustment.
No per-case time limit was imposed, although each evaluation period was completed within 1~week.
Radiologists were instructed to interpret the examinations as they would in routine clinical practice.
They remained blinded to model-development details, training-data composition, and the overall study hypotheses.
Reference diagnoses were withheld until completion of both reading periods.
For each case, radiologists selected one final diagnosis from the predefined task-specific categories on a web-based reader-study platform.
The platform automatically recorded reading time from case presentation to diagnosis submission.

\paragraph{Outcome measures}
The primary outcome was case-level diagnostic accuracy, defined as the proportion of observations in which the selected diagnosis matched the reference diagnosis.
Secondary outcomes included reading time per case in seconds and inter-reader agreement, measured by Fleiss' $\kappa$.

\paragraph{Human--AI interaction analysis}
Human--AI interaction was characterized in a post-hoc analysis of paired diagnostic changes between unassisted and AI-assisted readings.
For each case-reader pair, we compared the unassisted diagnosis, the displayed AI prediction, and the final AI-assisted diagnosis against the reference diagnosis.
Each paired crossover observation was assigned to one of four mutually exclusive diagnostic patterns:
(1)~\emph{Incorrect-to-correct}, defined as an initially incorrect unassisted diagnosis becoming correct after AI assistance;
(2)~\emph{Correct with AI agreement}, defined as a correct final assisted
diagnosis when both the unassisted diagnosis and the displayed AI prediction
agreed with the reference diagnosis;
(3)~\emph{Correct despite AI error}, defined as a correct final assisted
diagnosis despite an incorrect displayed AI prediction, with the unassisted
diagnosis also correct; and
(4)~\emph{Incorrect after AI}, defined as an incorrect final assisted diagnosis, regardless of whether the unassisted diagnosis or the displayed AI prediction was correct.

Incorrect-after-AI observations were further characterized as
(1)~\emph{Correct suggestion not adopted}, defined as an initially incorrect unassisted diagnosis remaining incorrect despite a correct displayed AI prediction;
(2)~\emph{Correct-to-incorrect}, defined as an initially correct unassisted diagnosis becoming incorrect after AI assistance;
(3)~\emph{both incorrect},  defined as the radiologist remaining incorrect when the displayed AI prediction was also incorrect. Among correct-to-incorrect observations, we further identified cases in which the displayed AI prediction was incorrect and the final assisted diagnosis matched that prediction.
These cases were defined as \emph{Incorrect AI followed}.
Final diagnosis--AI agreement was defined as exact agreement between the final AI-assisted diagnosis and the displayed AI prediction, regardless of correctness or the unaided diagnosis; visual evidence maps were not included in this calculation.

\paragraph{Model-error and stratified analyses}
We examined two questions: how radiologists responded to incorrect AI predictions, and whether the effect of AI assistance differed across model-confidence and case-difficulty strata.
To address the first question, we calculated the frequency of incorrect AI predictions across all AI-assisted observations and then restricted the behavioral analysis to observations with an incorrect displayed prediction.
Within this subset, final radiologist responses were classified according to whether the final diagnosis was correct, matched the incorrect displayed AI prediction, or remained incorrect without matching the AI prediction.
Correct final diagnoses were further separated into cases in which the unassisted diagnosis was already correct and cases that changed from an incorrect unassisted diagnosis to a correct assisted diagnosis.
For the second question, model confidence was defined as the maximum predicted class probability, and confidence strata were assigned within each anatomical task using ranked tertiles, limited to observations where the displayed prediction corresponded to the highest-probability class.
Case difficulty was estimated post hoc as $1-\bar{a}_{i}^{\mathrm{unassisted}}$, where $\bar{a}_{i}^{\mathrm{unassisted}}$ denotes the mean unassisted diagnostic accuracy across the 12 radiologists for case~$i$.
Cases were then grouped into task-specific tertiles of this difficulty proxy.
Because this proxy was derived from the same unaided readings used in the outcome analysis, the case-difficulty analysis was considered exploratory.

\subsection{Evaluation metrics and statistical analysis}
\label{sec:evaluation_metrics_statistical_analysis}

\noindent\paragraph{Performance metrics.}

For classification tasks, discrimination was summarized using macro-averaged area under the receiver operating characteristic curve (AUC)~\cite{hanley1982meaning}.
For each class~$c$, the predicted probability $p_{ic}$ was evaluated in a one-versus-rest setting against all other classes.
The class-specific AUC represented the probability that a randomly selected case from class~$c$ received a higher class-$c$ score than a randomly selected case not from class~$c$, with ties assigned half credit:
\[
    \mathrm{AUC}_c
    =
    P\bigl(p_{ic} > p_{jc} \mid y_i=c,\,y_j\neq c\bigr)
    +
    \tfrac{1}{2}
    P\bigl(p_{ic}=p_{jc} \mid y_i=c,\,y_j\neq c\bigr).
\]
Macro AUC was computed as the equal-weight mean of the one-versus-rest AUC values:
\[
    \mathrm{Macro\ AUC}
    =
    \frac{1}{K}\sum_{c=1}^{K}\mathrm{AUC}_c .
\]
For mutually exclusive multiclass tasks, $c$ indexed the classes.
For binary and multilabel disease classification tasks, each disease label was evaluated independently, and $c$ indexed these labels.
Sensitivity, specificity, positive predictive value (PPV), and negative predictive value (NPV) were calculated from the true-positive (TP), false-positive (FP), true-negative (TN), and false-negative (FN) counts~\cite{sounderajah2025stardai}:
\[
    \mathrm{Sensitivity}_c
    =
    \frac{\mathrm{TP}_c}{\mathrm{TP}_c+\mathrm{FN}_c},
    \qquad
    \mathrm{Specificity}_c
    =
    \frac{\mathrm{TN}_c}{\mathrm{TN}_c+\mathrm{FP}_c},
\]
\[
    \mathrm{PPV}_c
    =
    \frac{\mathrm{TP}_c}{\mathrm{TP}_c+\mathrm{FP}_c},
    \qquad
    \mathrm{NPV}_c
    =
    \frac{\mathrm{TN}_c}{\mathrm{TN}_c+\mathrm{FN}_c}.
\]
When macro-averaged operating-point metrics were reported, they were computed by equal-weight averaging across classes:
\[
    \mathrm{Macro}\ M
    =
    \frac{1}{K}\sum_{c=1}^{K}M_c,
    \qquad
    M\in
    \{\mathrm{Sensitivity},\mathrm{Specificity},\mathrm{PPV},\mathrm{NPV}\}.
\]

For segmentation tasks, the Dice similarity coefficient (DSC)~\cite{dice1945ecologicassociation} was used as the primary metric. It quantifies the spatial overlap between the predicted segmentation $S$ and the ground-truth mask $G$. The coefficient is defined as
\[
    \mathrm{DSC}(G,S)
    =
    \frac{2|G\cap S|}{|G|+|S|}.
\]

For zero-shot cross-modal retrieval, retrieval was evaluated in both V2R and R2V directions using non-overlapping candidate pools of 16 matched volume--report pairs.
Recall@$K$ was defined as the fraction of queries for which the correct paired counterpart was ranked among the top $K$ candidates~\cite{bimcvr}.
Recall@$K$ was reported at $K\in\{1,5,10\}$ separately for each retrieval direction.
Recall@5 was the primary retrieval metric.
For the per-cohort comparison in Fig.~\ref{fig:figure4}b, bidirectional Recall@5 was calculated as the arithmetic mean of V2R and R2V Recall@5:
\[
    \mathrm{R@5}_{\mathrm{bi}}
    =
    \frac{
        \mathrm{R@5}_{\mathrm{V2R}}
        +
        \mathrm{R@5}_{\mathrm{R2V}}
    }{2}.
\]
Here, $N_q$ denotes the number of queries and $r_q$ the rank of the correct paired counterpart for query $q$. The metric is computed as
\[
    \mathrm{Recall@}K
    =
    \frac{1}{N_q}
    \sum_{q=1}^{N_q}
    \mathbb{I}(r_q \leq K).
\]

For report generation, BLEU-1 and BLEU-4~\cite{bleu} quantified $n$-gram precision-based overlap with the reference report, ROUGE-L~\cite{rouge} measured longest-common-subsequence overlap, METEOR~\cite{meteor} assessed unigram alignment with stemming and synonym matching, and GREEN~\cite{green} identified clinically significant factual discrepancies between generated and reference reports.
Unless otherwise specified, 95\% confidence intervals for model-performance
metrics were estimated using 1{,}000 non-parametric bootstrap resamples at
the case level.

\noindent\paragraph{Operating-point metrics.}
For retrospective analyses, class-specific operating points were selected within each evaluation cohort by maximizing Youden's statistic~\cite{youden1950index}.
Thresholds for prospective worklist prioritization and the positive-only H12 evaluation were selected using development data and fixed before evaluation.
For each class or disease label~$c$, the predicted probability was used as a continuous score against all other cases.
Sensitivity was then computed at the Youden-optimal threshold.
The threshold for class~$c$ was defined as
\[
    t_c
    =
    \arg\max_t
    \left\{
        \mathrm{Sensitivity}_c(t)
        +
        \mathrm{Specificity}_c(t)
        -1
    \right\}.
\]

\noindent\paragraph{Decision curve analysis.}
Following established methodology~\cite{vickers2006decisioncurve,vickers2019stepbystep}, we performed decision curve analysis for key retrospective diagnostic tasks to quantify net benefit across threshold probabilities.
At each threshold, model-guided decisions were compared with the treat-all and treat-none reference strategies~\cite{vickers2019stepbystep}.
Net benefit was defined as
\[
    \mathrm{Net\ Benefit}
    =
    \frac{\mathrm{TP}}{N}
    -
    \frac{\mathrm{FP}}{N}
    \times
    \frac{p_t}{1-p_t},
\]
where TP and FP denote the corresponding case counts, $N$ is the sample size, and $p_t$ is the threshold probability at which clinical action would be considered~\cite{vickers2019stepbystep}.
The odds term $p_t/(1-p_t)$ weights the harm of a false-positive decision relative to the benefit of a true-positive decision~\cite{vickers2006decisioncurve}.
Within clinically relevant threshold ranges, a model was considered to provide clinical net benefit when its decision curve exceeded both reference strategies.

\noindent\paragraph{Statistical comparison of model performance.}
Pairwise statistical comparisons depended on the evaluation setting.
For comparisons of AUC between \modelname{} and baseline models within the same cohort, two-sided DeLong tests~\cite{delong} were used to account for paired predictions on the same cases.
For comparisons across multiple cohorts, two-sided paired Wilcoxon signed-rank tests~\cite{wilcoxon1945ranking} were applied to the paired cohort-level performance values.
For within-cohort comparisons of non-AUC metrics, including retrieval and report-generation metrics, two-sided paired permutation tests were used on matched cases or queries.
Statistical significance was defined as $P<0.05$.

For diagnostic tasks evaluated across internal and external or prospective cohorts, generalization was quantified as the difference in cohort-level macro AUC.
In each comparison, macro AUC was calculated over the same prespecified disease set evaluable in both cohorts.
The performance difference was defined as
\[
    \Delta\mathrm{AUC}
    =
    \mathrm{AUC}_{\mathrm{test}}
    -
    \mathrm{AUC}_{\mathrm{internal}}.
\]
The corresponding 95\% CI was obtained by paired-replicate non-parametric bootstrap on the underlying predictions.
Specifically, the internal and test cohorts were independently resampled 1{,}000 times under a synchronized replicate index, and the AUC difference was calculated within each replicate.
The 2.5th and 97.5th percentiles of the resulting delta distribution defined the 95\% CI.
Because the compared cohorts contained disjoint patients, this pairing reflected bootstrap-replicate alignment rather than case-level pairing.

\noindent\paragraph{Statistical analysis for prospective cohorts.}
For prospective diagnostic tasks, task-specific operating points were selected by maximizing Youden's statistic within the prospective cohort; threshold-dependent metrics were therefore considered exploratory.
Operating points for worklist prioritization were selected in the internal development cohort according to prespecified safety criteria.
The low-risk cutoff was defined as the highest threshold that maintained an NPV of at least 95\% while assigning no more than 5\% of positive patients to the low-risk queue in the internal development cohort.
The high-priority cutoff was defined as the 80th percentile of risk scores in the internal development cohort.
Together, these locked thresholds defined the low-risk routine-review, standard-review, and high-priority urgent-review queues.

\paragraph{Statistical analysis for reader studies.}
For the exploratory CARE-assisted report-drafting study, report quality was summarized using the report-generation metrics described above, and drafting time using the median with 95\% CIs from order statistics.
In blinded pairwise assessment, assessment-level preference was the proportion of evaluator choices favoring the CARE-assisted report, whereas report-pair preference was determined by majority vote across three evaluators; unanimous and split decisions denoted 3/3 and 2/3 agreement, respectively.

For the crossover RCT, the primary analysis set comprised matched radiologist--case pairs with both an AI-assisted and an unaided read.
Diagnostic accuracy was analyzed using generalized estimating equations (GEE) with a binomial family, logit link, and exchangeable working correlation structure~\cite{liang1986gee}:
\[
    \mathrm{logit}\{\Pr(Y_{gr}=1)\}
    =
    \beta_0
    +
    \beta_1\,\mathrm{AI}_{gr}
    +
    \beta_2\,\mathrm{Period}_{gr}
    +
    \beta_3\,\mathrm{Experience}_{g}
    +
    \beta_4^{\top}Task_{g}.
\]
Here, $Y_{gr}$ indicates whether read~$r$ within radiologist--case pair~$g$ was correct, and $Task_{g}$ denotes task indicator variables.
The coefficient $\beta_1$ quantified the AI effect and was reported as an odds ratio with a 95\% CI calculated using robust sandwich variance estimators.
The model accounted for paired AI-assisted and unaided reads of the same case by the same radiologist.
To address the crossed reader-by-case structure, we additionally re-estimated the AI effect using two-way cluster-robust variance by radiologist and case.
As a sensitivity analysis for potential within-trial memory effects, we repeated the primary analysis using only Period~1 observations.
Paired diagnostic changes were additionally assessed using McNemar's test, comparing incorrect-to-correct with correct-to-incorrect observations overall and within each anatomical region.

Reading time was analyzed using GEE with a Gaussian family on log-transformed values, using radiologist--case pair as the clustering unit for the overall analysis and radiologist as the clustering unit for region-specific analyses (Extended Data Table~\ref{tab:ed_reader_study_diagnostic_time}).
The exponentiated AI coefficient was reported as the time ratio.
Inter-rater agreement was quantified separately under AI-assisted and unaided conditions using Fleiss' $\kappa$~\cite{fleiss1971kappa}.
Case-level bootstrap resampling with 1,000 iterations estimated 95\% CIs for each $\kappa$, and a paired permutation test with 2,000 permutations assessed whether $\Delta\kappa$ differed from zero.

\subsection{Software}
Experiments were conducted using Python~3.10.17 with PyTorch~\cite{pytorch}~2.6.0 and CUDA~12.4.
CT volume preprocessing, including volume loading, resampling, intensity normalization, cropping, padding, and data augmentation, was performed with MONAI~1.5.0 (\url{https://github.com/Project-MONAI/MONAI}) and nnU-Net~2.6.2 (\url{https://github.com/MIC-DKFZ/nnUNet}).
Vision--language pretraining used OpenCLIP~2.32.0 (\url{https://github.com/mlfoundations/open_clip}), and text tokenization and language-model components were implemented with Hugging Face Transformers~\cite{wolf2020transformers}~4.57.3.
Radiology-report translation was performed with MedGemma~\cite{medgemma} and Qwen3~\cite{qwen3}, served through vLLM~0.8.5.post1 (\url{https://github.com/vllm-project/vllm}).
Qwen3-VL was used in the report generation task (\url{https://huggingface.co/Qwen/Qwen3-VL-8B-Instruct}).
Statistical analyses were performed using scikit-learn~1.5.1 (\url{https://scikit-learn.org/stable/}), SciPy~1.14.1, and statsmodels~0.14.6 (\url{https://www.statsmodels.org/stable/}), with generalized estimating equation (GEE) analyses conducted using statsmodels.

\section*{Data availability}
Publicly available datasets used in this study are available from their original repositories under the corresponding data-use terms, with source links in Extended Data Table~\ref{tab:ed_data_links}.
Data splits and benchmark metadata for reproducing public-dataset evaluations are publicly available through the project repository.
For public datasets used in both pretraining and evaluation, evaluation cases came from predefined held-out partitions described in Methods.
Clinical data, including the retrospective internal and external validation cohorts, the prospective validation cohorts, and the crossover-RCT reader-study data, are not publicly released due to patient privacy and institutional data-protection requirements.
De-identified clinical data could be available for non-commercial academic research upon reasonable request to the corresponding authors, subject to institutional data-access policies and an appropriate data-use agreement.
The held-out clinical evaluation cases were not used for pretraining, downstream adaptation, model selection or hyperparameter tuning. Threshold selection followed the task-specific procedures described in Methods. Aggregated data supporting the study conclusions are provided in the manuscript, figures, and Extended Data tables.

\section*{Competing interests}
The authors declare no competing interests.

\section*{Author contributions}
J.X.Z., T.L. and L.S.W. contributed equally to this work.
J.X.Z., T.L., Y.H.Z. and H.C. conceived and designed the study.
T.L., M.X.W., X.H.D. and Y.H.Z. collected data for the pretraining corpus, while J.X.Z. and L.S.W. curated the pretraining corpus.
T.L., Y.T.C., X.M.Z., X.P.Z., L.W., Z.L.Z., W.H.H., Z.R.Z., Y.Z., Y.K.L. and L.H.Z. provided and curated external clinical data for validation.
L.H.Z. provided clinical data for validation.
J.X.Z. preprocessed the data used for pretraining and validation.
J.X.Z. developed the CARE framework and conducted computational experiments for retrospective and prospective validation.
J.X.Z. performed the statistical analyses and prepared the figures and tables.
T.L. coordinated the prospective study and enrolled patients.
T.L. and Y.H.Z. organized the reader studies.
Q.Y., Q.M.Y., Z.M.F., Y.P.L., H.F.S., W.D.Z., Y.H., Y.B.S., Z.P.H., Y.G., and K.R.Y. participated as radiologists in the crossover RCT and provided clinical annotations.
K.W.H.C., N.R.M., L.W. and V.V. provided senior radiological expertise.
L.S.W. and X.W. contributed to discussions on experimental design and manuscript development.
J.X.Z. wrote the original manuscript draft, while L.S.W. and X.W. critically revised the manuscript for important intellectual content.
T.L., Z.X.C., H.B.J., X.F.N., Z.R.G., Z.L.Q., K.W.H.C., N.R.M., L.W., H.M.C., Q.W. and Y.Hu provided feedback and critically revised the manuscript.
Y.C.C., M.X.W., X.H.D., Y.H.Z. and H.C. oversaw data collection and quality-control processes and supervised the study.
H.C. acquired funding.

\section*{Acknowledgments}
We thank the radiologists who assisted with data collection and the reader study but are not individually named here, and N.J.Z. for developing the web-based reading platform.
This work was supported by the Hong Kong Innovation and Technology Commission (Project No. GHP/006/22GD and ITC-SKLNSD26SC01),
the Pneumoconiosis Compensation Fund Board, HKSAR (Project No. PCFB22EG01),
the Research Grants Council of the Hong Kong Special Administrative Region, China (Project No. T45-401/22-N and JLFS/M-604/24),
HKUST-JD.com Joint Lab,
the Health and Medical Research Fund (Ref:20211021),
the Health Bureau,
the Government of the Hong Kong Special Administrative Region,
HKUST-HKUST(GZ) Cross-Campus Collaborative Research Scheme (Project No. C036)
and Guangdong Provincial Department of Science and Technology's Joint Funding Program for Guangdong-Hong Kong Universities.

\bibliography{sn-bibliography}

@string{ECCV = "European Conference on Computer Vision"}

@string{MICCAI = "Medical Image Computing and Computer Assisted Intervention"}

@string{ICLR = "International Conference on Learning Representations"}

@string{CVPR = "Conference on Computer Vision and Pattern Recognition"}

@string{NIPS = "Advances in Neural Information Processing Systems"}

@string{arXiv = "arXiv"}

@string{ICCV = "International Conference on Computer Vision"}

@string{TPAMI = "IEEE Trans. Pattern Anal. Mach. Intell."}

@string{TMI = "IEEE Trans. Med. Imaging"}

@string{NBME = "Nat. Biomed. Eng."}

@string{NM = "Nat. Med."}

@string{NC = "Nat. Commun."}

@string{NATURE = "Nature"}

@string{SCIENCE = "Science"}

@string{NMETHODS = "Nat. Methods"}

@string{COMM_MED = "Commun. Med."}

@string{LANCET = "Lancet"}

@string{LANCETONC = "Lancet Oncol."}

@string{PLOSMED = "PLOS Med."}

@string{JNCI = "J. Natl. Cancer Inst."}

@string{RAI = "Radiol. Artif. Intell."}

@string{BIOMETRICS = "Biometrics"}

@string{CELL = "Cell"}

@string{SOSP = "ACM Symposium on Operating Systems Principles"}

@string{EMNLPFINDINGS = "Findings of the Association for Computational Linguistics: EMNLP"}

@string{QIMS = "Quant. Imaging Med. Surg."}

@string{FLARE25 = "MICCAI 2025 FLARE Challenge"}

@string{ZENODO = "Zenodo"}

@string{TSB = "Text Summarization Branches Out"}

@string{RCR = "{The Royal College of Radiologists}"}

@string{BMJ = "BMJ"}

@string{RADIOLOGY = "Radiology"}

@string{NEJMAI = "{NEJM AI}"}

@string{JAMIA = "J. Am. Med. Inform. Assoc."}

@string{JAMA = "JAMA"}

@string{NPJDM = "npj Digit. Med."}

@string{JACR = "J. Am. Coll. Radiol."}

@string{MDM = "Medical Decision Making"}

@string{BIOMETRIKA = "Biometrika"}

@string{PSYCHBULL = "Psychol. Bull."}

@string{BIOMETRICSB = "Biom. Bull."}

@string{JMIR = "J. Med. Internet Res."}

@string{AJR = "AJR Am. J. Roentgenol."}

@string{AAAI_MH = "Proceedings of The Second AAAI Bridge Program on AI for Medicine and Healthcare"}

@string{BMCMI = "BMC Med. Imaging"}

@string{DPR = "Diagn. Progn. Res."}

@string{ECOLOGY = "Ecology"}

@string{CANCER = "Cancer"}

@string{JDI = "J. Digit. Imaging"}

@article{inspect,
  title         = {{INSPECT}: A Multimodal Dataset for Pulmonary Embolism Diagnosis and Prognosis},
  author        = {Huang, Shih-Cheng and Huo, Zepeng and Steinberg, Ethan and Chiang, Chia-Chun and Lungren, Matthew P. and Langlotz, Curtis P. and Yeung, Serena and Shah, Nigam H. and Fries, Jason A.},
  journal       = arXiv,
  year          = {2023},
  eprint        = {2311.10798},
  archiveprefix = {arXiv},
  doi           = {10.48550/arXiv.2311.10798}
}

@inproceedings{bimcvr,
  title     = {{BIMCV-R}: A Landmark Dataset for {3D} {CT} Text-Image Retrieval},
  author    = {Chen, Yinda and Liu, Che and Liu, Xiaoyu and Arcucci, Rossella and Xiong, Zhiwei},
  booktitle = MICCAI,
  series    = {Lecture Notes in Computer Science},
  volume    = {15011},
  pages     = {124--134},
  publisher = {Springer Nature Switzerland},
  year      = {2024},
  doi       = {10.1007/978-3-031-72120-5_12}
}

@article{3dmir,
  title   = {Benchmarks and methods for {3D} medical image retrieval},
  author  = {Ben Abacha, Asma and Santamar{\'i}a-Pang, Alberto and Lee, Ho Hin and Merkow, Jameson and Cai, Qin and Devarakonda, Surya Teja and Islam, Abdullah and Gong, Julia and Lungren, Matthew P. and Forghani, Reza and Jindal, Ankush and Lin, Thomas and Codella, Noel C. F. and Tarapov, Ivan},
  journal = {Sci. Rep.},
  volume  = {16},
  pages   = {21016},
  year    = {2026},
  doi     = {10.1038/s41598-026-38473-z}
}

@article{haubold2023aicopilot,
  title   = {{AI} co-pilot: content-based image retrieval for the reading of rare diseases in chest {CT}},
  author  = {Haubold, Johannes and Zeng, Ke and Farhand, Sepehr and Stalke, Sarah and Steinberg, Hannah and Bos, Denise and Meetschen, Mathias and Kureishi, Anisa and Zensen, Sebastian and Goeser, Tim and Maier, Sandra and Forsting, Michael and Nensa, Felix},
  journal = {Sci. Rep.},
  volume  = {13},
  pages   = {4336},
  year    = {2023},
  doi     = {10.1038/s41598-023-29949-3}
}

@misc{flare25,
  title     = {Fast, Low-resource, Accurate, Robust, and Effectual Medical Image Analysis ({FLARE}) 2025},
  author    = {Ma, Jun and Gu, Song and Wang, Bo},
  year      = {2025},
  publisher = ZENODO,
  doi       = {10.5281/zenodo.15094799}
}

@article{totalsegmentator,
  title     = {{TotalSegmentator}: robust segmentation of 104 anatomic structures in {CT} images},
  author    = {Wasserthal, Jakob and Breit, Hanns-Christian and Meyer, Manfred T and Pradella, Maurice and Hinck, Daniel and Sauter, Alexander W and Heye, Tobias and Boll, Daniel T and Cyriac, Joshy and Yang, Shan and others},
  journal   = RAI,
  volume    = {5},
  number    = {5},
  pages     = {e230024},
  year      = {2023},
  publisher = {Radiological Society of North America},
  doi       = {10.1148/ryai.230024}
}

@inproceedings{fvlm,
  title     = {Large-scale and fine-grained vision-language pretraining for enhanced {CT} image understanding},
  author    = {Zhongyi Shui and Jianpeng Zhang and Weiwei Cao and Sinuo Wang and Ruizhe Guo and Le Lu and Lin Yang and Xianghua Ye and Tingbo Liang and Qi Zhang and Ling Zhang},
  booktitle = ICLR,
  year      = {2025}
}

@article{m3d,
  title         = {{M3D}: Advancing {3D} Medical Image Analysis with Multi-Modal Large Language Models},
  author        = {Bai, Fan and Du, Yuxin and Huang, Tiejun and Meng, Max Q-H and Zhao, Bo},
  journal       = arXiv,
  year          = {2024},
  eprint        = {2404.00578},
  archiveprefix = {arXiv},
  doi           = {10.48550/arXiv.2404.00578}
}

@inproceedings{hamamci2024ct2rep,
  title     = {{CT2Rep}: Automated Radiology Report Generation for {3D} Medical Imaging},
  author    = {Hamamci, Ibrahim Ethem and Er, Sezgin and Menze, Bjoern},
  booktitle = MICCAI,
  series    = {Lecture Notes in Computer Science},
  volume    = {15012},
  pages     = {476--486},
  publisher = {Springer Nature Switzerland},
  year      = {2024},
  doi       = {10.1007/978-3-031-72390-2_45}
}

@article{merlin,
  title   = {{Merlin}: a computed tomography vision--language foundation model and dataset},
  author  = {Blankemeier, Louis and Kumar, Ashwin and Cohen, Joseph Paul and Liu, Jiaming and Liu, Longchao and Van Veen, Dave and Gardezi, Syed Jamal Safdar and Yu, Hongkun and Paschali, Magdalini and Chen, Zhihong and Delbrouck, Jean-Benoit and Reis, Eduardo and Holland, Robbie and Truyts, Cesar and Bluethgen, Christian and Wu, Yufu and Lian, Long and Jensen, Malte Engmann Kjeldskov and Ostmeier, Sophie and Varma, Maya and Valanarasu, Jeya Maria Jose and Fang, Zhongnan and Huo, Zepeng and Nabulsi, Zaid and Ardila, Diego and Weng, Wei-Hung and Junior, Edson Amaro and Ahuja, Neera and Fries, Jason and Shah, Nigam H. and Zaharchuk, Greg and Willis, Marc and Yala, Adam and Johnston, Andrew and Boutin, Robert D. and Wentland, Andrew and Langlotz, Curtis P. and Hom, Jason and Gatidis, Sergios and Chaudhari, Akshay S.},
  journal = NATURE,
  volume  = {652},
  number  = {8112},
  pages   = {1318--1328},
  year    = {2026},
  doi     = {10.1038/s41586-026-10181-8}
}

@article{ctclip,
  title   = {Generalist foundation models from a multimodal dataset for {3D} computed tomography},
  author  = {Hamamci, Ibrahim Ethem and Er, Sezgin and Wang, Chenyu and Almas, Furkan and Simsek, Ayse Gulnihan and Esirgun, Sevval Nil and Dogan, Irem and Durugol, Omer Faruk and Hou, Benjamin and Shit, Suprosanna and Dai, Weicheng and Xu, Murong and Reynaud, Hadrien and Dasdelen, Muhammed Furkan and Wittmann, Bastian and Amiranashvili, Tamaz and Simsar, Enis and Simsar, Mehmet and Erdemir, Emine Bensu and Alanbay, Abdullah and Sekuboyina, Anjany and Lafci, Berkan and Kaplan, Ahmet and Lu, Zhiyong and Polacin, Malgorzata and Kainz, Bernhard and Bluethgen, Christian and Batmanghelich, Kayhan and Ozdemir, Mehmet Kemal and Menze, Bjoern},
  journal = NBME,
  volume  = {10},
  number  = {8},
  pages   = {1610--1628},
  year    = {2026},
  doi     = {10.1038/s41551-025-01599-y}
}

@article{radfm,
  title   = {Towards generalist foundation model for radiology by leveraging web-scale {2D}\&{3D} medical data},
  author  = {Wu, Chaoyi and Zhang, Xiaoman and Zhang, Ya and Hui, Hui and Wang, Yanfeng and Xie, Weidi},
  journal = NC,
  volume  = {16},
  number  = {1},
  pages   = {7866},
  year    = {2025},
  doi     = {10.1038/s41467-025-62385-7}
}

@misc{openclip,
  title     = {{OpenCLIP}},
  author    = {Ilharco, Gabriel and Wortsman, Mitchell and Carlini, Nicholas and Taori, Rohan and Dave, Achal and Shankar, Vaishaal and Namkoong, Hongseok and Miller, John and Hajishirzi, Hannaneh and Farhadi, Ali and Schmidt, Ludwig},
  publisher = ZENODO,
  version   = {0.1},
  year      = {2021},
  doi       = {10.5281/zenodo.5143773}
}

@article{hlip,
  title         = {Towards Scalable Language-Image Pretraining for {3D} Medical Imaging},
  author        = {Zhao, Chenhui and Lyu, Yiwei and Chowdury, Asadur and Harake, Edward and Kondepudi, Akhil and Rao, Akshay and Hou, Xinhai and Lee, Honglak and Hollon, Todd},
  journal       = arXiv,
  year          = {2025},
  eprint        = {2505.21862},
  archiveprefix = {arXiv}
}

@article{voco-v2,
  title   = {Large-Scale {3D} Medical Image Pretraining With Geometric Context Priors},
  author  = {Wu, Linshan and Zhuang, Jiaxin and Chen, Hao},
  journal = TPAMI,
  volume  = {48},
  number  = {3},
  pages   = {3801--3818},
  year    = {2026},
  doi     = {10.1109/tpami.2025.3639593}
}

@inproceedings{unetr,
  title     = {{UNETR}: Transformers for {3D} Medical Image Segmentation},
  author    = {Hatamizadeh, Ali and Tang, Yucheng and Nath, Vishwesh and Yang, Dong and Myronenko, Andriy and Landman, Bennett and Roth, Holger R. and Xu, Daguang},
  booktitle = {Proceedings of the IEEE/CVF Winter Conference on Applications of Computer Vision},
  pages     = {574--584},
  year      = {2022},
  doi       = {10.1109/WACV51458.2022.00181}
}

@article{fm-headct,
  title   = {{3D} foundation model for generalizable disease detection in head computed tomography},
  author  = {Zhu, Weicheng and Huang, Haoxu and Tang, Huanze and Musthyala, Rushabh and Yu, Boyang and Chen, Long and Vega, Emilio and O'Donnell, Thomas and Hayek, Reya and Kuohn, Lindsey and Dehkharghani, Seena and Frontera, Jennifer A. and Masurkar, Arjun V. and Melmed, Kara and Razavian, Narges},
  journal = NBME,
  year    = {2026},
  doi     = {10.1038/s41551-026-01668-w}
}

@article{glmae,
  title   = {Advancing Volumetric Medical Image Segmentation via Global-Local Masked Autoencoders},
  author  = {Zhuang, Jiaxin and Luo, Luyang and Wang, Qiong and Wu, Mingxiang and Luo, Lin and Chen, Hao},
  journal = TMI,
  volume  = {44},
  number  = {11},
  pages   = {4226--4238},
  year    = {2025},
  doi     = {10.1109/tmi.2025.3569782}
}

@article{qwen3,
  title         = {{Qwen3} Technical Report},
  author        = {An Yang and Anfeng Li and Baosong Yang and Beichen Zhang and Binyuan Hui and Bo Zheng and Bowen Yu and Chang Gao and Chengen Huang and Chenxu Lv and Chujie Zheng and Dayiheng Liu and Fan Zhou and Fei Huang and Feng Hu and Hao Ge and Haoran Wei and Huan Lin and Jialong Tang and Jian Yang and Jianhong Tu and Jianwei Zhang and Jianxin Yang and Jiaxi Yang and Jing Zhou and Jingren Zhou and Junyang Lin and Kai Dang and Keqin Bao and Kexin Yang and Le Yu and Lianghao Deng and Mei Li and Mingfeng Xue and Mingze Li and Pei Zhang and Peng Wang and Qin Zhu and Rui Men and Ruize Gao and Shixuan Liu and Shuang Luo and Tianhao Li and Tianyi Tang and Wenbiao Yin and Xingzhang Ren and Xinyu Wang and Xinyu Zhang and Xuancheng Ren and Yang Fan and Yang Su and Yichang Zhang and Yinger Zhang and Yu Wan and Yuqiong Liu and Zekun Wang and Zeyu Cui and Zhenru Zhang and Zhipeng Zhou and Zihan Qiu},
  journal       = arXiv,
  year          = {2025},
  eprint        = {2505.09388},
  archiveprefix = {arXiv},
  doi           = {10.48550/arXiv.2505.09388}
}

@article{qwen3vl,
  title   = {{Qwen3-VL} Technical Report},
  author  = {Bai, Shuai and Cai, Yuxuan and Chen, Ruizhe and Chen, Keqin and Chen, Xionghui and Cheng, Zesen and Deng, Lianghao and Ding, Wei and Gao, Chang and Ge, Chunjiang and Ge, Wenbin and Guo, Zhifang and Huang, Qidong and Huang, Jie and Huang, Fei and Hui, Binyuan and Jiang, Shutong and Li, Zhaohai and Li, Mingsheng and Li, Mei and Li, Kaixin and Lin, Zicheng and Lin, Junyang and Liu, Xuejing and Liu, Jiawei and Liu, Chenglong and Liu, Yang and Liu, Dayiheng and Liu, Shixuan and Lu, Dunjie and Luo, Ruilin and Lv, Chenxu and Men, Rui and Meng, Lingchen and Ren, Xuancheng and Ren, Xingzhang and Song, Sibo and Sun, Yuchong and Tang, Jun and Tu, Jianhong and Wan, Jianqiang and Wang, Peng and Wang, Pengfei and Wang, Qiuyue and Wang, Yuxuan and Xie, Tianbao and Xu, Yiheng and Xu, Haiyang and Xu, Jin and Yang, Zhibo and Yang, Mingkun and Yang, Jianxin and Yang, An and Yu, Bowen and Zhang, Fei and Zhang, Hang and Zhang, Xi and Zheng, Bo and Zhong, Humen and Zhou, Jingren and Zhou, Fan and Zhou, Jing and Zhu, Yuanzhi and Zhu, Ke},
  journal = {arXiv},
  year    = {2025},
  eprint = {2511.21631},
  archivePrefix = {arXiv},
}

@inproceedings{mae,
  title     = {Masked autoencoders are scalable vision learners},
  author    = {He, Kaiming and Chen, Xinlei and Xie, Saining and Li, Yanghao and Doll{\'a}r, Piotr and Girshick, Ross},
  booktitle = {Proceedings of the IEEE/CVF Conference on Computer Vision and Pattern Recognition},
  pages     = {16000--16009},
  year      = {2022}
}

@inproceedings{vit,
  title     = {An image is worth 16x16 words: Transformers for image recognition at scale},
  author    = {Dosovitskiy, Alexey and Beyer, Lucas and Kolesnikov, Alexander and Weissenborn, Dirk and Zhai, Xiaohua and Unterthiner, Thomas and Dehghani, Mostafa and Minderer, Matthias and Heigold, Georg and Gelly, Sylvain and Uszkoreit, Jakob and Houlsby, Neil},
  booktitle = ICLR,
  year      = {2021}
}

@inproceedings{patchdropout,
  title     = {{PatchDropout}: Economizing Vision Transformers Using Patch Dropout},
  author    = {Liu, Yue and Matsoukas, Christos and Strand, Fredrik and Azizpour, Hossein and Smith, Kevin},
  booktitle = {Proceedings of the IEEE/CVF Winter Conference on Applications of Computer Vision},
  pages     = {3953--3962},
  year      = {2023},
  doi       = {10.1109/WACV56688.2023.00394}
}

@inproceedings{stochasticdepth,
  title     = {Deep Networks with Stochastic Depth},
  author    = {Huang, Gao and Sun, Yu and Liu, Zhuang and Sedra, Daniel and Weinberger, Kilian Q.},
  booktitle = ECCV,
  pages     = {646--661},
  year      = {2016},
  doi       = {10.1007/978-3-319-46493-0_39}
}

@article{braingpt,
  title     = {Towards a holistic framework for multimodal {LLM} in {3D} brain {CT} radiology report generation},
  author    = {Li, Cheng-Yi and Chang, Kao-Jung and Yang, Cheng-Fu and Wu, Hsin-Yu and Chen, Wenting and Bansal, Hritik and Chen, Ling and Yang, Yi-Ping and Chen, Yu-Chun and Chen, Shih-Pin and others},
  journal   = NC,
  volume    = {16},
  number    = {1},
  pages     = {2258},
  year      = {2025},
  doi       = {10.1038/s41467-025-57426-0},
  publisher = {Nature Publishing Group UK London}
}

@article{grape,
  title     = {{AI}-based large-scale screening of gastric cancer from noncontrast {CT} imaging},
  author    = {Hu, Can and Xia, Yingda and Zheng, Zhilin and Cao, Mengxuan and Zheng, Guoliang and Chen, Shangqi and Sun, Jiancheng and Chen, Wujie and Zheng, Qi and Pan, Siwei and others},
  journal   = NM,
  volume    = {31},
  number    = {9},
  pages     = {3011--3019},
  year      = {2025},
  doi       = {10.1038/s41591-025-03785-6},
  publisher = {Nature Publishing Group US New York}
}

@article{mim,
  title     = {{MiM}: Mask in Mask Self-Supervised Pretraining for {3D} Medical Image Analysis},
  author    = {Zhuang, Jiaxin and Wu, Linshan and Wang, Qiong and Fei, Peng and Vardhanabhuti, Varut and Luo, Lin and Chen, Hao},
  journal   = TMI,
  volume    = {44},
  number    = {9},
  pages     = {3727--3740},
  year      = {2025},
  doi       = {10.1109/tmi.2025.3564382},
  publisher = {IEEE}
}

@inproceedings{touchstone,
  title     = {{Touchstone} benchmark: Are we on the right way for evaluating {AI} algorithms for medical segmentation?},
  author    = {Bassi, Pedro RAS and Li, Wenxuan and Tang, Yucheng and Isensee, Fabian and Wang, Zifu and Chen, Jieneng and Chou, Yu-Cheng and Roy, Saikat and Kirchhoff, Yannick and Rokuss, Maximilian R and Huang, Ziyan and others},
  booktitle = NIPS,
  volume    = {37},
  pages     = {15184--15201},
  year      = {2024},
  doi       = {10.52202/079017-0485}
}

@inproceedings{pytorch,
  title     = {{PyTorch}: An Imperative Style, High-Performance Deep Learning Library},
  author    = {Paszke, Adam and Gross, Sam and Massa, Francisco and Lerer, Adam and Bradbury, James and Chanan, Gregory and Killeen, Trevor and Lin, Zeming and Gimelshein, Natalia and Antiga, Luca and Desmaison, Alban and K{\"o}pf, Andreas and Yang, Edward and DeVito, Zachary and Raison, Martin and Tejani, Alykhan and Chilamkurthy, Sasank and Steiner, Benoit and Fang, Lu and Bai, Junjie and Chintala, Soumith},
  booktitle = NIPS,
  pages     = {8024--8035},
  year      = {2019}
}

@article{monai,
  title         = {{MONAI}: An open-source framework for deep learning in healthcare},
  author        = {Cardoso, M Jorge and Li, Wenqi and Brown, Richard and Ma, Nic and Kerfoot, Eric and Wang, Yiheng and Murrey, Benjamin and Myronenko, Andriy and Zhao, Can and Yang, Dong and others},
  journal       = arXiv,
  year          = {2022},
  eprint        = {2211.02701},
  archiveprefix = {arXiv}
}

@inproceedings{vllm,
  title     = {Efficient Memory Management for Large Language Model Serving with {PagedAttention}},
  author    = {Woosuk Kwon and Zhuohan Li and Siyuan Zhuang and Ying Sheng and Lianmin Zheng and Cody Hao Yu and Joseph E. Gonzalez and Hao Zhang and Ion Stoica},
  booktitle = SOSP,
  pages     = {611--626},
  year      = {2023},
  doi       = {10.1145/3600006.3613165}
}

@inproceedings{adamw,
  title     = {Decoupled Weight Decay Regularization},
  author    = {Loshchilov, Ilya and Hutter, Frank},
  booktitle = ICLR,
  year      = {2019}
}

@inproceedings{sgdr,
  title     = {{SGDR}: Stochastic Gradient Descent with Warm Restarts},
  author    = {Loshchilov, Ilya and Hutter, Frank},
  booktitle = ICLR,
  year      = {2017}
}

@article{goyal2017largebatch,
  title         = {Accurate, Large Minibatch {SGD}: Training {ImageNet} in 1 Hour},
  author        = {Goyal, Priya and Doll{\'a}r, Piotr and Girshick, Ross and Noordhuis, Pieter and Wesolowski, Lukasz and Kyrola, Aapo and Tulloch, Andrew and Jia, Yangqing and He, Kaiming},
  journal       = arXiv,
  year          = {2017},
  eprint        = {1706.02677},
  archiveprefix = {arXiv}
}

@inproceedings{wolf2020transformers,
  title     = {{Transformers}: State-of-the-Art Natural Language Processing},
  author    = {Wolf, Thomas and Debut, Lysandre and Sanh, Victor and Chaumond, Julien and Delangue, Clement and Moi, Anthony and Cistac, Pierric and Rault, Tim and Louf, Remi and Funtowicz, Morgan and Davison, Joe and Shleifer, Sam and von Platen, Patrick and Ma, Clara and Jernite, Yacine and Plu, Julien and Xu, Canwen and Le Scao, Teven and Gugger, Sylvain and Drame, Mariama and Lhoest, Quentin and Rush, Alexander},
  booktitle = {Proceedings of the 2020 Conference on Empirical Methods in Natural Language Processing: System Demonstrations},
  pages     = {38--45},
  publisher = {Association for Computational Linguistics},
  year      = {2020},
  doi       = {10.18653/v1/2020.emnlp-demos.6}
}

@article{medgemma,
  title         = {{MedGemma} Technical Report},
  author        = {Sellergren, Andrew and Kazemzadeh, Sahar and Jaroensri, Tiam and Kiraly, Atilla and Traverse, Madeleine and Kohlberger, Timo and Xu, Shawn and Jamil, Fayaz and Hughes, C{\'\i}an and Lau, Charles and others},
  journal       = arXiv,
  year          = {2025},
  eprint        = {2507.05201},
  archiveprefix = {arXiv}
}

@inproceedings{bleu,
  title     = {{Bleu}: a method for automatic evaluation of machine translation},
  author    = {Papineni, Kishore and Roukos, Salim and Ward, Todd and Zhu, Wei-Jing},
  booktitle = {Proceedings of the 40th Annual Meeting of the Association for Computational Linguistics},
  pages     = {311--318},
  publisher = {Association for Computational Linguistics},
  year      = {2002},
  doi       = {10.3115/1073083.1073135}
}

@inproceedings{meteor,
  title     = {{Meteor} 1.3: Automatic metric for reliable optimization and evaluation of machine translation systems},
  author    = {Denkowski, Michael and Lavie, Alon},
  booktitle = {Proceedings of the Sixth Workshop on Statistical Machine Translation},
  pages     = {85--91},
  year      = {2011},
  url       = {https://aclanthology.org/W11-2107/}
}

@inproceedings{rouge,
  title     = {{ROUGE}: A Package for Automatic Evaluation of Summaries},
  author    = {Lin, Chin-Yew},
  booktitle = TSB,
  pages     = {74--81},
  year      = {2004}
}

@inproceedings{green,
  title     = {{GREEN}: Generative Radiology Report Evaluation and Error Notation},
  author    = {Ostmeier, Sophie and Xu, Justin and Chen, Zhihong and Varma, Maya and Blankemeier, Louis and Bluethgen, Christian and Michalson, Arne Edward and Moseley, Michael and Langlotz, Curtis and Chaudhari, Akshay S and others},
  booktitle = EMNLPFINDINGS,
  pages     = {374--390},
  year      = {2024},
  doi       = {10.18653/v1/2024.findings-emnlp.21}
}

@article{delong,
  title   = {Comparing the Areas under Two or More Correlated Receiver Operating Characteristic Curves: A Nonparametric Approach},
  author  = {DeLong, Elizabeth R. and DeLong, David M. and Clarke-Pearson, Daniel L.},
  journal = BIOMETRICS,
  volume  = {44},
  number  = {3},
  pages   = {837--845},
  year    = {1988},
  doi     = {10.2307/2531595}
}

@article{hanley1982meaning,
  title   = {The Meaning and Use of the Area under a Receiver Operating Characteristic ({ROC}) Curve},
  author  = {Hanley, James A. and McNeil, Barbara J.},
  journal = RADIOLOGY,
  volume  = {143},
  number  = {1},
  pages   = {29--36},
  year    = {1982},
  doi     = {10.1148/radiology.143.1.7063747}
}

@article{nnunet,
  title   = {{nnU-Net}: a self-configuring method for deep learning-based biomedical image segmentation},
  author  = {Isensee, Fabian and Jaeger, Paul F and Kohl, Simon AA and Petersen, Jens and Maier-Hein, Klaus H},
  journal = NMETHODS,
  volume  = {18},
  number  = {2},
  pages   = {203--211},
  year    = {2021},
  doi     = {10.1038/s41592-020-01008-z}
}

@inproceedings{cxrbert,
  title     = {Making the Most of Text Semantics to Improve Biomedical Vision-Language Processing},
  author    = {Boecking, Benedikt and Usuyama, Naoto and Bannur, Shruthi and Castro, Daniel C. and Schwaighofer, Anton and Hyland, Stephanie and Wetscherek, Maria and Naumann, Tristan and Nori, Aditya and Alvarez-Valle, Javier and Poon, Hoifung and Oktay, Ozan},
  booktitle = ECCV,
  pages     = {1--21},
  year      = {2022},
  doi       = {10.1007/978-3-031-20059-5_1}
}

@article{contrastive_prediction,
  title         = {Representation Learning with Contrastive Predictive Coding},
  author        = {van den Oord, Aaron and Li, Yazhe and Vinyals, Oriol},
  journal       = arXiv,
  year          = {2018},
  eprint        = {1807.03748},
  archiveprefix = {arXiv},
  doi           = {10.48550/arXiv.1807.03748}
}

@article{tangerine,
  title   = {A computationally frugal, open-source chest {CT} foundation model for thoracic disease detection in lung cancer screening programmes},
  author  = {McConnell, Niccol{\`o} and Vasudev, Pardeep and Yamada, Daisuke and Cheng, Daryl and Azimbagirad, Mehran and others},
  journal = COMM_MED,
  volume  = {6},
  number  = {1},
  pages   = {83},
  year    = {2026},
  doi     = {10.1038/s43856-025-01328-1}
}

@article{medicalfmreview,
  title         = {Foundation Models in Medical Imaging: A Review and Outlook},
  author        = {van Veldhuizen, Vivien and Botha, Vanessa and Lu, Chunyao and Cesur, Melis Erdal and Lipman, Kevin Groot and others},
  journal       = arXiv,
  year          = {2025},
  eprint        = {2506.09095},
  archiveprefix = {arXiv}
}

@article{medsam,
  title   = {Segment Anything in Medical Images},
  author  = {Ma, Jun and He, Yuting and Li, Feifei and Han, Lin and You, Chenyu and Wang, Bo},
  journal = NC,
  volume  = {15},
  pages   = {654},
  year    = {2024},
  doi     = {10.1038/s41467-024-44824-z}
}

@article{headctcritical,
  title     = {Deep learning algorithms for detection of critical findings in head {CT} scans: a retrospective study},
  author    = {Chilamkurthy, Sasank and Ghosh, Rohit and Tanamala, Swetha and Biviji, Mustafa and Campeau, Norbert G and Venugopal, Vasantha Kumar and Mahajan, Vidur and Rao, Pooja and Warier, Prashant},
  journal   = LANCET,
  volume    = {392},
  number    = {10162},
  pages     = {2388--2396},
  year      = {2018},
  publisher = {Elsevier},
  doi       = {10.1016/S0140-6736(18)31645-3}
}

@article{lungnodule,
  title   = {Detection-guided deep learning-based model with spatial regularization for lung nodule segmentation},
  author  = {Zhang, Jiasen and Yang, Mingrui and Guo, Weihong and Xavier, Brian A. and Bolen, Michael and Li, Xiaojuan},
  journal = QIMS,
  volume  = {15},
  number  = {5},
  pages   = {4204--4216},
  year    = {2025},
  doi     = {10.21037/qims-2024-2511}
}

@article{imagingx,
  title         = {Project {Imaging-X}: A Survey of 1000+ Open-Access Medical Imaging Datasets for Foundation Model Development},
  author        = {Deng, Zhongying and Tang, Cheng and Huang, Ziyan and Lin, Jiashi and Chen, Ying and others},
  journal       = arXiv,
  year          = {2026},
  eprint        = {2603.27460},
  archiveprefix = {arXiv}
}

@inproceedings{glancefocus,
  title     = {Glance and Focus Reinforcement for Pan-cancer Screening},
  author    = {Wu, Linshan and Zhuang, Jiaxin and Chen, Hao},
  booktitle = ICLR,
  year      = {2026},
  url       = {https://proceedings.iclr.cc/paper_files/paper/2026/hash/04374009a4b2f0fdb105b524608106ee-Abstract-Conference.html}
}

@article{rajpurkar2018chexnext,
  title   = {Deep learning for chest radiograph diagnosis: A retrospective comparison of the {CheXNeXt} algorithm to practicing radiologists},
  author  = {Rajpurkar, Pranav and Irvin, Jeremy and Ball, Robyn L. and Zhu, Kaylie and Yang, Brandon and Mehta, Hershel and Duan, Tony and Ding, Daisy and Bagul, Aarti and Langlotz, Curtis P. and Patel, Bhavik N. and Yeom, Kristen W. and Shpanskaya, Katie and Blankenberg, Francis G. and Seekins, Jayne and Amrhein, Timothy J. and Mong, David A. and Halabi, Safwan S. and Zucker, Evan J. and Ng, Andrew Y. and Lungren, Matthew P.},
  journal = PLOSMED,
  volume  = {15},
  number  = {11},
  pages   = {e1002686},
  year    = {2018},
  doi     = {10.1371/journal.pmed.1002686}
}

@article{bien2018mrnet,
  title   = {Deep-learning-assisted diagnosis for knee magnetic resonance imaging: Development and retrospective validation of {MRNet}},
  author  = {Bien, Nicholas and Rajpurkar, Pranav and Ball, Robyn L. and Irvin, Jeremy and Park, Allison and Jones, Erik and Bereket, Michael and Patel, Bhavik N. and Yeom, Kristen W. and Shpanskaya, Katie and Halabi, Safwan S. and Zucker, Evan and Fanton, Gary and Amanatullah, Derek F. and Beaulieu, Christopher F. and Riley, Geoffrey M. and Stewart, Russell J. and Blankenberg, Francis G. and Larson, David B. and Jones, Ricky H. and Langlotz, Curtis P. and Ng, Andrew Y. and Lungren, Matthew P.},
  journal = PLOSMED,
  volume  = {15},
  number  = {11},
  pages   = {e1002699},
  year    = {2018},
  doi     = {10.1371/journal.pmed.1002699}
}

@article{rodriguezruiz2019standalone,
  title   = {Stand-Alone Artificial Intelligence for Breast Cancer Detection in Mammography: Comparison With 101 Radiologists},
  author  = {Rodriguez-Ruiz, Alejandro and L{\aa}ng, Kristina and Gubern-Merida, Albert and Broeders, Mireille and Gennaro, Gisella and Clauser, Paola and Helbich, Thomas H. and Chevalier, Margarita and Tan, Tao and Mertelmeier, Thomas and Wallis, Matthew G. and Andersson, Ingvar and Zackrisson, Sophia and Mann, Ritse M. and Sechopoulos, Ioannis},
  journal = JNCI,
  volume  = {111},
  number  = {9},
  pages   = {916--922},
  year    = {2019},
  doi     = {10.1093/jnci/djy222}
}

@article{mckinney2020international,
  title   = {International evaluation of an {AI} system for breast cancer screening},
  author  = {McKinney, Scott Mayer and Sieniek, Marcin and Godbole, Varun and Godwin, Jonathan and Antropova, Natasha and Ashrafian, Hutan and Back, Trevor and Chesus, Mary and Corrado, Greg S. and Darzi, Ara and others},
  journal = NATURE,
  volume  = {577},
  number  = {7788},
  pages   = {89--94},
  year    = {2020},
  doi     = {10.1038/s41586-019-1799-6}
}

@article{smithbindman2009radiation,
  title   = {Radiation Dose Associated With Common Computed Tomography Examinations and the Associated Lifetime Attributable Risk of Cancer},
  author  = {Smith-Bindman, Rebecca and Lipson, Jafi and Marcus, Ralph and Kim, Kwang-Pyo and Mahesh, Mahadevappa and Gould, Robert and {Berrington de Gonz{\'a}lez}, Amy and Miglioretti, Diana L.},
  journal = {Arch. Intern. Med.},
  volume  = {169},
  number  = {22},
  pages   = {2078--2086},
  year    = {2009},
  doi     = {10.1001/archinternmed.2009.427}
}

@article{kempter2024trends,
  title   = {Trends in {CT} examination utilization in the emergency department during and after the {COVID-19} pandemic},
  author  = {Kempter, Felix and Heye, Tobias and Vosshenrich, Jan and Ceresa, Benjamin and J{\"a}schke, Dominik},
  journal = BMCMI,
  volume  = {24},
  pages   = {283},
  year    = {2024},
  doi     = {10.1186/s12880-024-01457-4}
}

@book{unscear2022medicalexposure,
  title     = {Sources, Effects and Risks of Ionizing Radiation: {UNSCEAR} 2020/2021 Report, Volume {I}: Report to the General Assembly, with Scientific Annex {A}: Evaluation of Medical Exposure to Ionizing Radiation},
  author    = {{United Nations Scientific Committee on the Effects of Atomic Radiation}},
  publisher = {United Nations},
  address   = {New York},
  year      = {2022},
  doi       = {10.18356/9789210010030},
  isbn      = {978-92-1-139206-7},
  note      = {Scientific Annex A, Table 8},
  url       = {https://www.unscear.org/docs/publications/2020/UNSCEAR_2020_21_Annex-A.pdf}
}

@misc{rcrcensus2024,
  title        = {Clinical Radiology 2024 Workforce Census},
  author       = RCR,
  year         = {2025},
  howpublished = {\url{https://www.rcr.ac.uk/news-policy/latest-updates/2024-workforce-census-reports-lay-bare-the-challenges-facing-radiology-and-clinical-oncology/}},
  note         = {London, United Kingdom}
}

@article{yu2024aiassistheterogeneity,
  title   = {Heterogeneity and predictors of the effects of {AI} assistance on radiologists},
  author  = {Yu, Feiyang and Moehring, Alex and Banerjee, Oishi and Salz, Tobias and Agarwal, Nikhil and Rajpurkar, Pranav},
  journal = NM,
  volume  = {30},
  number  = {3},
  pages   = {837--849},
  year    = {2024},
  doi     = {10.1038/s41591-024-02850-w}
}

@article{lang2023masai,
  title   = {Artificial intelligence-supported screen reading versus standard double reading in the {Mammography Screening with Artificial Intelligence} trial ({MASAI}): a clinical safety analysis of a randomised, controlled, non-inferiority, single-blinded, screening accuracy study},
  author  = {L{\aa}ng, Kristina and Josefsson, Viktoria and Larsson, Anna-Maria and Larsson, Stefan and H{\"o}gberg, Charlotte and Sartor, Hanna and Hofvind, Solveig and Andersson, Ingvar and Rosso, Aldana},
  journal = LANCETONC,
  volume  = {24},
  number  = {8},
  pages   = {936--944},
  year    = {2023},
  doi     = {10.1016/S1470-2045(23)00298-X}
}

@article{collins2024tripodai,
  title   = {{TRIPOD+AI} statement: updated guidance for reporting clinical prediction models that use regression or machine learning methods},
  author  = {Collins, Gary S. and Moons, Karel G. M. and Dhiman, Paula and Riley, Richard D. and Beam, Andrew L. and Van Calster, Ben and Ghassemi, Marzyeh and Liu, Xiaoxuan and Reitsma, Johannes B. and Van Smeden, Maarten and Boulesteix, Anne-Laure and Camaradou, Jennifer Catherine and Celi, Leo Anthony and Denaxas, Spiros and Denniston, Alastair K. and Glocker, Ben and Golub, Robert M. and Harvey, Hugh and Heinze, Georg and others},
  journal = BMJ,
  volume  = {385},
  pages   = {e078378},
  year    = {2024},
  doi     = {10.1136/bmj-2023-078378}
}

@article{sounderajah2025stardai,
  title   = {The {STARD-AI} reporting guideline for diagnostic accuracy studies using artificial intelligence},
  author  = {Sounderajah, Viknesh and Guni, Ahmad and Liu, Xiaoxuan and Collins, Gary S. and Karthikesalingam, Alan and Markar, Sheraz R. and Golub, Robert M. and Denniston, Alastair K. and Shetty, Shravya and Moher, David and Bossuyt, Patrick M. and Darzi, Ara and Ashrafian, Hutan and {STARD-AI Steering Committee}},
  journal = NM,
  volume  = {31},
  number  = {10},
  pages   = {3283--3289},
  year    = {2025},
  doi     = {10.1038/s41591-025-03953-8}
}

@article{moor2023gmai,
  title   = {Foundation models for generalist medical artificial intelligence},
  author  = {Moor, Michael and Banerjee, Oishi and Abad, Zahra Shakeri Hossein and Krumholz, Harlan M. and Leskovec, Jure and Topol, Eric J. and Rajpurkar, Pranav},
  journal = NATURE,
  volume  = {616},
  number  = {7956},
  pages   = {259--265},
  year    = {2023},
  doi     = {10.1038/s41586-023-05881-4}
}

@article{tu2024generalistbiomedicalai,
  title   = {Towards Generalist Biomedical {AI}},
  author  = {Tu, Tao and Azizi, Shekoofeh and Driess, Danny and Schaekermann, Mike and Amin, Mohamed and Chang, Pi-Chuan and Carroll, Andrew and Lau, Chuck and Tanno, Ryutaro and Ktena, Ira and Palepu, Anil and Mustafa, Basil and Chowdhery, Aakanksha and Liu, Yun and Kornblith, Simon and Fleet, David and Mansfield, Philip and Prakash, Sushant and Wong, Renee and Virmani, Sunny and Semturs, Christopher and Mahdavi, S. Sara and Green, Bradley and Dominowska, Ewa and {Ag{\"u}era y Arcas}, Blaise and Barral, Joelle and Webster, Dale and Corrado, Greg S. and Matias, Yossi and Singhal, Karan and Florence, Pete and Karthikesalingam, Alan and Natarajan, Vivek},
  journal = NEJMAI,
  year    = {2024},
  doi     = {10.1056/AIoa2300138},
  volume = {1},
  number = {3},
  pages = {AIoa2300138},
}

@article{seah2025reportgeneration,
  title   = {Drafting the Future: The Dawn of {AI} Report Generation in Radiology},
  author  = {Seah, Jarrel C. Y. and Tang, Jennifer S. N. and Tran, Aengus},
  journal = RADIOLOGY,
  volume  = {316},
  number  = {1},
  pages   = {e243378},
  year    = {2025},
  doi     = {10.1148/radiol.243378}
}

@article{liu2020consortai,
  title   = {Reporting guidelines for clinical trial reports for interventions involving artificial intelligence: the {CONSORT-AI} extension},
  author  = {Liu, Xiaoxuan and Cruz Rivera, Samantha and Moher, David and Calvert, Melanie J. and Denniston, Alastair K. and {SPIRIT-AI and CONSORT-AI Working Group}},
  journal = NM,
  volume  = {26},
  pages   = {1364--1374},
  year    = {2020},
  doi     = {10.1038/s41591-020-1034-x}
}

@article{cruzrivera2020spiritai,
  title   = {Guidelines for clinical trial protocols for interventions involving artificial intelligence: the {SPIRIT-AI} extension},
  author  = {Cruz Rivera, Samantha and Liu, Xiaoxuan and Chan, An-Wen and Denniston, Alastair K. and Calvert, Melanie J. and {SPIRIT-AI and CONSORT-AI Working Group}},
  journal = NM,
  volume  = {26},
  pages   = {1351--1363},
  year    = {2020},
  doi     = {10.1038/s41591-020-1037-7}
}

@article{topol2019highperformance,
  title   = {High-performance medicine: the convergence of human and artificial intelligence},
  author  = {Topol, Eric J.},
  journal = NM,
  volume  = {25},
  number  = {1},
  pages   = {44--56},
  year    = {2019},
  doi     = {10.1038/s41591-018-0300-7}
}

@article{rajpurkar2022aihealth,
  title   = {{AI} in health and medicine},
  author  = {Rajpurkar, Pranav and Chen, Emma and Banerjee, Oishi and Topol, Eric J.},
  journal = NM,
  volume  = {28},
  number  = {1},
  pages   = {31--38},
  year    = {2022},
  doi     = {10.1038/s41591-021-01614-0}
}

@article{nagendran2020aiversusclinicians,
  title   = {Artificial intelligence versus clinicians: systematic review of design, reporting standards, and claims of deep learning studies},
  author  = {Nagendran, Myura and Chen, Yang and Lovejoy, Christopher A. and Gordon, Anthony C. and Komorowski, Matthieu and Harvey, Hugh and Topol, Eric J. and Ioannidis, John P. A. and Collins, Gary S. and Maruthappu, Mahiben},
  journal = BMJ,
  volume  = {368},
  pages   = {m689},
  year    = {2020},
  doi     = {10.1136/bmj.m689}
}

@article{titano2018cranialct,
  title   = {Automated deep-neural-network surveillance of cranial images for acute neurologic events},
  author  = {Titano, Joseph J. and Badgeley, Marcus and Schefflein, Javin and Pain, Margaret and Su, Andres and Cai, Michael and Swinburne, Nathaniel and Zech, John and Kim, Jun and Bederson, Joshua and Mocco, J. and Drayer, Burton and Lehar, Joseph and Cho, Samuel and Costa, Anthony and Oermann, Eric K.},
  journal = NM,
  volume  = {24},
  number  = {9},
  pages   = {1337--1341},
  year    = {2018},
  doi     = {10.1038/s41591-018-0147-y}
}

@article{ardila2019lungct,
  title   = {End-to-end lung cancer screening with three-dimensional deep learning on low-dose chest computed tomography},
  author  = {Ardila, Diego and Kiraly, Atilla P. and Bharadwaj, Sujeeth and Choi, Bokyung and Reicher, Joshua J. and Peng, Lily and Tse, Daniel and Etemadi, Mozziyar and Ye, Wenxing and Corrado, Greg and Naidich, David P. and Shetty, Shravya},
  journal = NM,
  volume  = {25},
  pages   = {954--961},
  year    = {2019},
  doi     = {10.1038/s41591-019-0447-x}
}

@article{annarumma2019triagecxr,
  title   = {Automated triaging of adult chest radiographs with deep artificial neural networks},
  author  = {Annarumma, Mauro and Withey, Samuel J. and Bakewell, Robert J. and Pesce, Emanuele and Goh, Vicky and Montana, Giovanni},
  journal = RADIOLOGY,
  volume  = {291},
  number  = {1},
  pages   = {196--202},
  year    = {2019},
  doi     = {10.1148/radiol.2018180921}
}

@article{paschali2025foundationradiology,
  title   = {Foundation models in radiology: what, how, why, and why not},
  author  = {Paschali, Magdalini and Chen, Zhihong and Blankemeier, Louis and Varma, Maya and Youssef, Alaa and Bluethgen, Christian and Langlotz, Curtis and Gatidis, Sergios and Chaudhari, Akshay},
  journal = RADIOLOGY,
  volume  = {314},
  number  = {2},
  pages   = {e240597},
  year    = {2025},
  doi     = {10.1148/radiol.240597}
}

@article{goddard2012automation,
  title   = {Automation bias: a systematic review of frequency, effect mediators, and mitigators},
  author  = {Goddard, Kate and Roudsari, Abdul and Wyatt, Jeremy C.},
  journal = JAMIA,
  volume  = {19},
  number  = {1},
  pages   = {121--127},
  year    = {2012},
  doi     = {10.1136/amiajnl-2011-000089},
  pmid    = {21685142},
  pmcid   = {PMC3240751}
}

@article{dratsch2023automation,
  title   = {{Automation Bias in Mammography}: The Impact of Artificial Intelligence {BI-RADS} Suggestions on Reader Performance},
  author  = {Dratsch, Thomas and Chen, Xue and Rezazade Mehrizi, Mohammad and Kloeckner, Roman and M{\"a}hringer-Kunz, Aline and P{\"u}sken, Michael and Bae{\ss}ler, Bettina and Sauer, Stephanie and Maintz, David and Pinto dos Santos, Daniel},
  journal = RADIOLOGY,
  volume  = {307},
  number  = {4},
  pages   = {e222176},
  year    = {2023},
  doi     = {10.1148/radiol.222176},
  pmid    = {37129490}
}

@article{khera2023automation,
  title   = {Automation Bias and Assistive {AI}: Risk of Harm From {AI}-Driven Clinical Decision Support},
  author  = {Khera, Rohan and Simon, Melissa A. and Ross, Joseph S.},
  journal = JAMA,
  volume  = {330},
  number  = {23},
  pages   = {2255--2257},
  year    = {2023},
  doi     = {10.1001/jama.2023.22557},
  pmid    = {38112824}
}

@article{vickers2006decisioncurve,
  title   = {Decision curve analysis: a novel method for evaluating prediction models},
  author  = {Vickers, Andrew J. and Elkin, Elena B.},
  journal = MDM,
  volume  = {26},
  number  = {6},
  pages   = {565--574},
  year    = {2006},
  doi     = {10.1177/0272989X06295361}
}

@article{vickers2019stepbystep,
  title   = {A simple, step-by-step guide to interpreting decision curve analysis},
  author  = {Vickers, Andrew J. and van Calster, Ben and Steyerberg, Ewout W.},
  journal = DPR,
  volume  = {3},
  pages   = {18},
  year    = {2019},
  doi     = {10.1186/s41512-019-0064-7}
}

@article{macmahon2017fleischner,
  title   = {Guidelines for management of incidental pulmonary nodules detected on {CT} images: from the {Fleischner Society} 2017},
  author  = {MacMahon, Heber and Naidich, David P. and Goo, Jin Mo and Lee, Kyung Soo and Leung, Ann N. C. and Mayo, John R. and Mehta, Atul C. and Ohno, Yoshiharu and Powell, Charles A. and Prokop, Mathias and Rubin, Geoffrey D. and Schaefer-Prokop, Cornelia M. and Travis, William D. and Van Schil, Paul E. and Bankier, Alexander A.},
  journal = RADIOLOGY,
  volume  = {284},
  number  = {1},
  pages   = {228--243},
  year    = {2017},
  doi     = {10.1148/radiol.2017161659}
}

@article{gore2017liverlesions,
  title   = {Management of incidental liver lesions on {CT}: a white paper of the {ACR Incidental Findings Committee}},
  author  = {Gore, Richard M. and Pickhardt, Perry J. and Mortele, Koenraad J. and Fishman, Elliot K. and Horowitz, Jeanne M. and Fimmel, Claus J. and Talamonti, Mark S. and Berland, Lincoln L. and Pandharipande, Pari V.},
  journal = JACR,
  volume  = {14},
  number  = {11},
  pages   = {1429--1437},
  year    = {2017},
  doi     = {10.1016/j.jacr.2017.07.018}
}

@article{herts2018renalmass,
  title   = {Management of the incidental renal mass on {CT}: a white paper of the {ACR Incidental Findings Committee}},
  author  = {Herts, Brian R. and Silverman, Stuart G. and Hindman, Nicole M. and Uzzo, Robert G. and Hartman, Robert P. and Israel, Gary M. and Baumgarten, Deborah A. and Berland, Lincoln L. and Pandharipande, Pari V.},
  journal = JACR,
  volume  = {15},
  number  = {2},
  pages   = {264--273},
  year    = {2018},
  doi     = {10.1016/j.jacr.2017.04.028}
}

@article{liang1986gee,
  title   = {Longitudinal data analysis using generalized linear models},
  author  = {Liang, Kung-Yee and Zeger, Scott L.},
  journal = BIOMETRIKA,
  volume  = {73},
  number  = {1},
  pages   = {13--22},
  year    = {1986},
  doi     = {10.1093/biomet/73.1.13}
}

@article{fleiss1971kappa,
  title   = {Measuring nominal scale agreement among many raters},
  author  = {Fleiss, Joseph L.},
  journal = PSYCHBULL,
  volume  = {76},
  number  = {5},
  pages   = {378--382},
  year    = {1971},
  doi     = {10.1037/h0031619}
}

@article{wilcoxon1945ranking,
  title   = {Individual comparisons by ranking methods},
  author  = {Wilcoxon, Frank},
  journal = BIOMETRICSB,
  volume  = {1},
  number  = {6},
  pages   = {80--83},
  year    = {1945},
  doi     = {10.2307/3001968}
}

@article{dice1945ecologicassociation,
  title   = {Measures of the amount of ecologic association between species},
  author  = {Dice, Lee R.},
  journal = ECOLOGY,
  volume  = {26},
  number  = {3},
  pages   = {297--302},
  year    = {1945},
  doi     = {10.2307/1932409}
}

@article{youden1950index,
  title   = {Index for rating diagnostic tests},
  author  = {Youden, William J.},
  journal = CANCER,
  volume  = {3},
  number  = {1},
  pages   = {32--35},
  year    = {1950},
  doi     = {10.1002/1097-0142(1950)3:1<32::AID-CNCR2820030106>3.0.CO;2-3},
  pmid    = {15405679}
}

@article{udare2022radiologist,
  title   = {Radiologist Productivity Analytics: Factors Impacting Abdominal Pelvic {CT} Exam Reporting Times},
  author  = {Udare, Amar and Agarwal, Minu and Dhindsa, Kiret and Alaref, Amer and Patlas, Michael and Alabousi, Abdullah and Kagoma, Yoan K. and van der Pol, Christian B.},
  journal = JDI,
  volume  = {35},
  number  = {2},
  pages   = {87--97},
  year    = {2022},
  doi     = {10.1007/s10278-021-00548-w}
}

@inproceedings{hu2022lora,
  title     = {{LoRA}: Low-Rank Adaptation of Large Language Models},
  author    = {Hu, Edward J. and Shen, Yelong and Wallis, Phillip and Allen-Zhu, Zeyuan and Li, Yuanzhi and Wang, Shean and Wang, Lu and Chen, Weizhu},
  booktitle = ICLR,
  year      = {2022},
  url       = {https://openreview.net/forum?id=nZeVKeeFYf9}
}

@article{zheng2026gastrictstage,
  title   = {Interpretable deep learning for multicenter gastric cancer {T} staging from {CT} images},
  author  = {Zheng, Guoliang and Wang, Huan and Chai, Xiaomiao and Xin, Xin and Li, Fuze and Li, Hongfei and Ban, Yaoyang and Wang, Jinshi and Qi, Xinhui and Li, Yingjie and Yan, Zishuo and Guo, Fangning and Jiang, Zhixue and Zhu, Dantong and Zhang, Yanqiang and Zheng, Zhendong and Zhang, Xin and Zhang, Jing and Zhao, Yan},
  journal = NPJDM,
  volume  = {9},
  pages   = {2},
  year    = {2026},
  doi     = {10.1038/s41746-025-02002-5}
}

@article{abdomennet,
  title   = {A foundation model for acute abdomen diagnosis stratification and triage on noncontrast computed tomography},
  author  = {Zhu, Chao and Zhang, Ruipeng and Song, Xinyu and Shang, Kai and Lu, Yu and Wu, Wenjuan and Ma, Jian and Tang, Yixiao and Cao, Zhongzheng and Shen, Li and Wei, Jianyong and Dai, Lisong and Wang, Ping and Wang, Dan and Wei, Xiaoer and Lu, Qing and Zhang, Lei and Wang, Tianle and Li, Yuehua},
  journal = NC,
  volume  = {17},
  pages   = {9669},
  year    = {2026},
  doi     = {10.1038/s41467-026-76634-w}
}

@article{panda2023,
  title   = {Large-scale pancreatic cancer detection via non-contrast {CT} and deep learning},
  author  = {Cao, Kai and Xia, Yingda and Yao, Jiawen and Han, Xu and Lambert, Lukas and Zhang, Tingting and Tang, Wei and Jin, Gang and Jiang, Hui and Fang, Xu and Nogues, Isabella and Li, Xuezhou and Guo, Wenchao and Wang, Yu and Fang, Wei and Qiu, Mingyan and Hou, Yang and Kovarnik, Tomas and Vocka, Michal and Lu, Yimei and Chen, Yingli and Chen, Xin and Liu, Zaiyi and Zhou, Jian and Xie, Chuanmiao and Zhang, Rong and Lu, Hong and Hager, Gregory D. and Yuille, Alan L. and Lu, Le and Shao, Chengwei and Shi, Yu and Zhang, Qi and Liang, Tingbo and Zhang, Ling and Lu, Jianping},
  journal = NM,
  volume  = {29},
  pages   = {3033--3043},
  year    = {2023},
  doi     = {10.1038/s41591-023-02640-w}
}

@article{yuan2025rccstaging,
  title   = {Enhanced staging of renal cell carcinoma using tumor morphology features: model development and multi-source validation},
  author  = {Yuan, Enyu and Chen, Yuntian and Ye, Lei and He, Ben and He, ChunLei and Ma, Junchao and Yang, Ting and Zeng, Hao and Yang, Ling and Yao, Jin and Song, Bin},
  journal = NPJDM,
  volume  = {8},
  pages   = {305},
  year    = {2025},
  doi     = {10.1038/s41746-025-01723-x}
}

@article{lctfound,
  title   = {A lung {CT} vision foundation model facilitating disease diagnosis and medical imaging},
  author  = {Gao, Zebin and Zhang, Guoxun and Liang, Hengrui and Liu, Jiaxin and Ma, Liangdi and Wang, Tianyun and Guo, Yanchen and Chen, YuJia and Yan, Zeping and Chen, Xiangru and He, Jianxing and Xu, Feng and Wong, Tien Yin and Guo, Yuchen and Dai, Qionghai},
  journal = NC,
  volume  = {17},
  pages   = {35},
  year    = {2026},
  doi     = {10.1038/s41467-025-66620-z}
}

@inproceedings{deepspeed,
  title     = {{DeepSpeed}: System optimizations enable training deep learning models with over 100 billion parameters},
  author    = {Rasley, Jeff and Rajbhandari, Samyam and Ruwase, Olatunji and He, Yuxiong},
  booktitle = {Proceedings of the 26th ACM SIGKDD International Conference on Knowledge Discovery \& Data Mining},
  pages     = {3505--3506},
  year      = {2020},
  doi       = {10.1145/3394486.3406703}
}

@article{sridharan2026aitriage,
  title   = {Impact of {AI}-Triaged Worklists and {AI}-Assisted Report Generation on Radiology Turnaround Times: Prospective Real-World Study},
  author  = {Sridharan, Srinath and Png, Nicholas and Seah, Alicia X H and Venkataraman, Narayan and Sng, Kelvin S H and Lim, Wee Kiong and Goh, Han Leong and Goh, Yan Xian and Ta, Andy and Wong, Kang Min and Chow, Weien and Ng, Kee Chong and Liew, Charlene},
  journal = JMIR,
  volume  = {28},
  pages   = {e92181},
  year    = {2026},
  doi     = {10.2196/92181}
}

@inproceedings{baruah2026worklist,
  title     = {Translating Classifier Scores into Clinical Impact: Calibrated Risk and Queueing Simulation for {AI}-Assisted Radiology Worklist Triage},
  author    = {Baruah, Tirthajit and Rathore, Punit},
  booktitle = AAAI_MH,
  editor    = {Wu, Junde and Pan, Jiazhen and Zhu, Jiayuan and Luo, Luyang and Li, Yitong and Xu, Min and Jin, Yueming and Rueckert, Daniel},
  volume    = {317},
  series    = {Proceedings of Machine Learning Research},
  pages     = {60--66},
  year      = {2026},
  publisher = {PMLR},
  url       = {https://proceedings.mlr.press/v317/baruah26a.html}
}

@article{batra2023reprioritization,
  title   = {Radiologist Worklist Reprioritization Using Artificial Intelligence: Impact on Report Turnaround Times for {CTPA} Examinations Positive for Acute Pulmonary Embolism},
  author  = {Batra, Kiran and Xi, Yin and Bhagwat, Siddharth and Espino, Adriana and Peshock, Ronald M},
  journal = AJR,
  volume  = {221},
  number  = {3},
  pages   = {324--333},
  year    = {2023},
  doi     = {10.2214/AJR.22.28949}
}

@article{kim2022braintriage,
  title   = {Emergency triage of brain computed tomography via anomaly detection with a deep generative model},
  author  = {Lee, Seungjun and Jeong, Boryeong and Kim, Minjee and Jang, Ryoungwoo and Paik, Wooyul and Kang, Jiseon and Chung, Won Jung and Hong, Gil-Sun and Kim, Namkug},
  journal = NC,
  volume  = {13},
  pages   = {4251},
  year    = {2022},
  doi     = {10.1038/s41467-022-31808-0}
}

@article{arbabshirani2018ich,
  title   = {Advanced machine learning in action: identification of intracranial hemorrhage on computed tomography scans of the head with clinical workflow integration},
  author  = {Arbabshirani, Mohammad R and Fornwalt, Brandon K and Mongelluzzo, Gino J and Suever, Jonathan D and Geise, Brandon D and Patel, Aalpen A and Moore, Gregory J},
  journal = NPJDM,
  volume  = {1},
  pages   = {9},
  year    = {2018},
  doi     = {10.1038/s41746-017-0015-z}
}

@article{xiong2025renalmass,
  title   = {Artificial intelligence links {CT} images to pathologic features and survival outcomes of renal masses},
  author  = {Xiong, Ying and Yao, Linpeng and Lin, Jinglai and Yao, Jiaxi and Bai, Qi and Huang, Yuan and Zhang, Xue and Huang, Risheng and Wang, Run and Wang, Kang and Qi, Yu and Zhu, Pingyi and Wang, Haoran and Liu, Li and Zhou, Jianjun and Guo, Jianming and Chen, Feng and Dai, Chenchen and Wang, Shuo},
  journal = NC,
  volume  = {16},
  pages   = {1425},
  year    = {2025},
  doi     = {10.1038/s41467-025-56784-z}
}

@article{suzuki2025sbo,
  title   = {Computed tomography value ascites and mesenteric fluid predict intestinal necrosis in strangulated small bowel obstruction},
  author  = {Suzuki, Toshiyuki and Matsumoto, Akiyo and Sugiki, Daisuke and Akao, Takahiko and Matsumoto, Hiroshi},
  journal = {Sci. Rep.},
  volume  = {15},
  pages   = {26859},
  year    = {2025},
  doi     = {10.1038/s41598-025-13186-x}
}

@misc{nci_rare_cancer,
  author       = {{National Cancer Institute}},
  title        = {Definition of rare cancer},
  howpublished = {NCI Dictionary of Cancer Terms},
  url          = {https://www.cancer.gov/publications/dictionaries/cancer-terms/def/rare-cancer}
}

@inproceedings{radgpt,
  title     = {{RadGPT}: Constructing {3D} Image-Text Tumor Datasets},
  author    = {Bassi, Pedro R. A. S. and Yavuz, Mehmet Can and Hamamci, Ibrahim Ethem and Er, Sezgin and Chen, Xiaoxi and Li, Wenxuan and Menze, Bjoern and Decherchi, Sergio and Cavalli, Andrea and Wang, Kang and Yang, Yang and Yuille, Alan and Zhou, Zongwei},
  booktitle = ICCV,
  year      = {2025},
  pages     = {23720--23730},
  doi       = {10.1109/ICCV51701.2025.02202},
  url       = {https://openaccess.thecvf.com/content/ICCV2025/html/Bassi_RadGPT_Constructing_3D_Image-Text_Tumor_Datasets_ICCV_2025_paper.html}
}

@article{iaorta,
  title   = {{AI}-based diagnosis of acute aortic syndrome from noncontrast {CT}},
  author  = {Hu, Yujian and Xiang, Yilang and Zhou, Yan-Jie and He, Yangyan and Lang, Dehai and Yang, Shifeng and Du, Xiaolong and Den, Chunlan and Xu, Youyao and Wang, Gaofeng and Ding, Zhengyao and Huang, Jingyong and Zhao, Wenjun and Wu, Xuejun and Li, Donglin and Zhu, Qianqian and Li, Zhenjiang and Qiu, Chenyang and Wu, Ziheng and He, Yunjun and Tian, Chen and Qiu, Yihui and Lin, Zuodong and Zhang, Xiaolong and Hu, Lin and He, Yuan and Yuan, Zhenpeng and Zhou, Xiaoxiang and Fan, Rong and Chen, Ruihan and Guo, Wenchao and Xu, Jing and Zhang, Jianpeng and Mok, Tony C. W. and Li, Zi and Kalra, Mannudeep K. and Lu, Le and Xiao, Wenbo and Li, Xiaoqiang and Bian, Yun and Shao, Chengwei and Wang, Guofu and Lu, Wei and Huang, Zhengxing and Xu, Minfeng and Zhang, Hongkun},
  journal = NM,
  volume  = {31},
  pages   = {3832--3844},
  year    = {2025},
  doi     = {10.1038/s41591-025-03916-z}
}

@article{eagle,
  title   = {Large-scale esophageal cancer screening through noncontrast computed tomography and artificial intelligence},
  author  = {Zhou, Jian and Guo, Guangyu and Yao, Jiawen and Yu, Qinji and Zheng, Chunpeng and Feng, Xiaochen and Ye, Xianghua and Zhou, Yongjin and Yang, Pei and Lambert, Lukas and Zheng, Shaojun and Li, Qiong and Xia, Yingda and Guo, Wenchao and Chen, Yi and Zhang, Mengdi and Jiang, Yu and Zheng, Dandan and Ge, Jia and Qing, Haomiao and Liu, Wusong and Zhou, Peng and Lan, Mei and Wu, Lei and Li, Yong and Wang, Haifeng and Zhou, Yong and Chen, Junqiang and Xu, Liyan and Lu, Chenying and Chen, Lin and Han, Junwei and Shao, Chengwei and Wei, Wenqiang and Zhang, Kai and Zhang, Jianfeng and Zhang, Dingwen and Ji, Jiansong and Li, Na and Xie, Chuanmiao and Cao, Kai and Zhao, Yuqian and Zhang, Ling and Wang, Qifeng},
  journal = NM,
  year    = {2026},
  doi     = {10.1038/s41591-026-04656-4}
}

@article{blds,
  title   = {A clinically applicable {AI} system for detection and diagnosis of bone metastases using {CT} scans},
  author  = {Zhang, Yun and Li, Jiao and Yang, Qiuxia and Yin, Shaohan and Hou, Jing and Cao, Xiaohuan and Ma, Shanshan and Wang, Bin and Luo, Ma and Zhou, Fan and Xu, Jiahui and Wang, Shiyuan and Wu, Yi and Zhang, Jian and Luo, Xiao and Yang, Zehong and Ma, Weimei and Lin, Daiying and Zhan, Yiqiang and Zhou, Xiang Sean and Yu, Xiaoping and Shen, Dinggang and Zhang, Rong and Xie, Chuanmiao},
  journal = NC,
  volume  = {16},
  pages   = {4444},
  year    = {2025},
  doi     = {10.1038/s41467-025-59433-7}
}

@article{meddeb2024radiologytranslation,
  title   = {Large Language Model Ability to Translate {CT} and {MRI} Free-Text Radiology Reports Into Multiple Languages},
  author  = {Meddeb, Aymen and L{\"u}ken, Sophia and Busch, Felix and Adams, Lisa and Ugga, Lorenzo and Koltsakis, Emmanouil and Tzortzakakis, Antonios and others},
  journal = {Radiology},
  volume  = {313},
  number  = {3},
  pages   = {e241736},
  year    = {2024},
  doi     = {10.1148/radiol.241736},
  url     = {https://pubs.rsna.org/doi/10.1148/radiol.241736}
}

@inproceedings{kocmi2023gemba,
  title     = {Large Language Models Are State-of-the-Art Evaluators of Translation Quality},
  author    = {Kocmi, Tom and Federmann, Christian},
  booktitle = {Proceedings of the 24th Annual Conference of the European Association for Machine Translation},
  pages     = {193--203},
  year      = {2023},
  publisher = {European Association for Machine Translation},
  url       = {https://aclanthology.org/2023.eamt-1.19/}
}

@article{bullinger1998iqola,
  title   = {Translating Health Status Questionnaires and Evaluating Their Quality: The {IQOLA} Project Approach},
  author  = {Bullinger, M. and Alonso, J. and Apolone, G. and Lepl{\`e}ge, A. and Sullivan, M. and Wood-Dauphinee, S. and Gandek, B. and Wagner, A. and Aaronson, N. and Bech, P. and Fukuhara, S. and Kaasa, S. and Ware, Jr., J. E.},
  journal = {Journal of Clinical Epidemiology},
  volume  = {51},
  number  = {11},
  pages   = {913--923},
  year    = {1998},
  doi     = {10.1016/S0895-4356(98)00082-1},
  url     = {https://pubmed.ncbi.nlm.nih.gov/9817108/}
}

@inproceedings{ko2025clipclinic,
  title     = {Bringing {CLIP} to the Clinic: Dynamic Soft Labels and Negation-Aware Learning for Medical Analysis},
  author    = {Ko, Hanbin and Park, Chang-Min},
  booktitle = CVPR,
  year      = {2025},
  pages     = {25897--25906},
  doi       = {10.1109/CVPR52734.2025.02412},
  url       = {https://openaccess.thecvf.com/content/CVPR2025/html/Ko_Bringing_CLIP_to_the_Clinic_Dynamic_Soft_Labels_and_Negation-Aware_CVPR_2025_paper.html}
}

@inproceedings{flip,
  title     = {Scaling Language-Image Pre-Training via Masking},
  author    = {Li, Yanghao and Fan, Haoqi and Hu, Ronghang and Feichtenhofer, Christoph and He, Kaiming},
  booktitle = {Proceedings of the IEEE/CVF Conference on Computer Vision and Pattern Recognition},
  pages     = {23390--23400},
  year      = {2023},
  url       = {https://openaccess.thecvf.com/content/CVPR2023/html/Li_Scaling_Language-Image_Pre-Training_via_Masking_CVPR_2023_paper.html}
}
\ifincludeextendeddata
  \clearpage
  \input{contents/Appendix}
\fi

\end{document}